\documentclass{article}

\usepackage[letterpaper,margin=1in]{geometry}
\usepackage[round]{natbib}

\usepackage[utf8]{inputenc}
\usepackage[T1]{fontenc}
\usepackage{hyperref}
\usepackage{url}
\usepackage{booktabs}
\usepackage{siunitx}
\usepackage{braket}
\usepackage{amsfonts}
\usepackage{bm}
\usepackage{nicefrac}
\usepackage{microtype}
\usepackage{xcolor}
\usepackage{graphicx}
\usepackage{amsmath}
\usepackage{mathrsfs}
\usepackage{amsthm}
\usepackage{enumitem}
\usepackage{mathtools}
\usepackage[noabbrev]{cleveref}
\usepackage{microtype}
\usepackage{algorithm}
\usepackage[indLines=false,noEnd=true,spaceRequire=false]{algpseudocodex}

\usepackage{multirow}
\hypersetup{
    colorlinks=true,
    linkcolor = {blue},
    citecolor = {teal},
    urlcolor = {magenta}
}

\newcommand{\N}{\mathbb{N}}

\newcommand{\R}{\mathbb{R}}
\newcommand{\Z}{\mathbb{Z}}

\newcommand{\abs}[1]{\left\lvert#1\right\rvert}

\newcommand{\ceil}[1]{\left\lceil #1 \right\rceil}
\newcommand{\diff}{\mathop{}\!\mathrm{d}}

\newcommand{\floor}[1]{\left\lfloor #1 \right\rfloor}

\newcommand{\norm}[1]{\left\lVert#1\right\rVert}
\newcommand{\one}{\mathbf{1}}

\newcommand{\powerset}{{\mathscr{P}}}

\newcommand{\zero}{\mathbf{0}}

\DeclareMathOperator*{\argmax}{arg\,max}
\DeclareMathOperator*{\argmin}{arg\,min}

\DeclareMathOperator{\diam}{diam}

\DeclareMathOperator{\E}{\mathbb{E}}

\DeclarePairedDelimiterX{\infdivx}[2]{(}{)}{#1\;\delimsize\|\;#2}

\DeclarePairedDelimiterX{\inner}[2]{\langle}{\rangle}{#1,\, #2}

\DeclareMathOperator{\Gaussian}{\mathcal{N}}

\newcommand{\Acal}{\mathcal{A}}

\newcommand{\Kcal}{\mathcal{K}}
\newcommand{\Lcal}{\mathcal{L}}

\newcommand{\Tcal}{\mathcal{T}}

\newcommand{\Xcal}{\mathcal{X}}
\newcommand{\Ycal}{\mathcal{Y}}

\newcommand{\Regret}{\operatorname{Regret}}
\newcommand{\CSL}{\operatorname{CSL}}
\newcommand{\CCV}{\operatorname{CCV}}
\DeclareMathOperator{\CVaR}{CVaR}

\DeclareMathOperator{\OCE}{OCE}
\newcommand{\safe}{\mathrm{safe}}

\newcommand{\BufOGD}{\textsf{Buffered OGD}}
\newcommand{\BufOGDv}{\textsf{Buffered OGD-V}}
\newcommand{\CC}{\textsf{CC}}
\newcommand{\RUCC}{\textsf{RUCC}}
\newcommand{\COCO}{\textsf{COCO}}
\newcommand{\AnyCOCO}{\textsf{A-COCO}}
\newcommand{\OCEACOCO}{\textsf{OCE A-COCO}}
\newcommand{\TightAnyCOCO}{\textsf{Tightened A-COCO}}
\newcommand{\CostOGD}{\textsf{Cost-only OGD}}
\newcommand{\FixedLambda}{\textsf{Fixed-$\mathsf{\hat\lambda}$}}

\newtheorem{theorem}{Theorem}[section]
\newtheorem{lemma}[theorem]{Lemma}
\newtheorem{proposition}[theorem]{Proposition}
\newtheorem{corollary}[theorem]{Corollary}
\newtheorem{assumption}[theorem]{Assumption}
\newtheorem{definition}[theorem]{Definition}
\theoremstyle{remark}
\newtheorem{example}[theorem]{Example}
\theoremstyle{plain}
\AddToHook{env/lemma/begin}{\crefalias{theorem}{lemma}}
\AddToHook{env/proposition/begin}{\crefalias{theorem}{proposition}}
\AddToHook{env/corollary/begin}{\crefalias{theorem}{corollary}}
\AddToHook{env/assumption/begin}{\crefalias{theorem}{assumption}}
\AddToHook{env/definition/begin}{\crefalias{theorem}{definition}}
\AddToHook{env/example/begin}{\crefalias{theorem}{example}}
\Crefname{algorithm}{Algorithm}{Algorithms}
\Crefname{assumption}{Assumption}{Assumptions}
\newcounter{panel}[figure]

\Crefname{panel}{Figure}{Figures}

\numberwithin{equation}{section}

\title{Online Conformal Risk Control with Regret Guarantees via Constrained Online Optimization}

\author{
    Christopher Yeh$^{1}$\thanks{Equal contribution. Emails: \texttt{cyeh@fas.harvard.edu}, \texttt{szhang9@caltech.edu}.}
    \quad
    Natalia Zhang$^{2}$\footnotemark[1]
    \quad
    Yisong Yue$^{2}$
    \quad
    Adam Wierman$^{2}$
    \\[0.5em]
    $^{1}$Harvard University
    \quad
    $^{2}$California Institute of Technology
}

\date{December 21, 2026\footnote{This work was submitted to a conference for review on October 6, 2026.}}

\begin{document}

\maketitle

\begin{abstract}
We study online decision-making under conformal risk constraints, where decisions must remain safe despite potentially adversarial distribution shift. Existing online conformal prediction and online conformal risk control methods provide long-run guarantees on miscoverage or a safety loss, but generally do not account for the quality of the decisions used to achieve them. We introduce an explicit objective for decision quality and characterize performance by regret on this objective, which we call \emph{decision regret}. Our key perspective is to optimize decision quality while treating risk control as a constraint, connecting online conformal risk control to constrained online optimization and yielding simultaneous sublinear decision regret and long-run safety guarantees for convex decision and safety losses. We further develop algorithms for monotone, potentially discontinuous safety losses, including indicator-type losses common in conformal prediction, and show that the resulting decision-regret and safety guarantees extend to optimized certainty equivalent risk measures such as conditional value-at-risk (CVaR). Experiments across several online decision-making tasks show that explicitly optimizing decision quality can substantially reduce cost while maintaining long-run risk control.

\end{abstract}

\section{Introduction}

We study online decision-making under uncertainty, where decisions must remain safe even as the distribution of uncertain parameters changes in unknown, potentially adversarial ways. Such problems arise across high-stakes settings including energy grid operations \citep{wu_online_2026} and LLM safety \citep{chen_adversarially_2026}.

Online conformal risk control (CRC) provides one approach to this problem by adapting decisions over time while controlling the long-run risk of a task-specific safety loss
\citep{angelopoulos_conformalpid_2023,lekeufack_conformal_2024,chen_adversarially_2026}.
CRC generalizes conformal prediction (CP), where the safety loss is the 0-1 miscoverage loss, to more general mean and tail-risk objectives
\citep{vovk2005,bates_distribution-free_2021,angelopoulos_crc_2023,yeh_conformal_2025}.
These guarantees control the safety of a sequence of decisions, but do not address the quality of the decisions used to achieve that safety. An online controller that adapts only to safety feedback can therefore incur unnecessary decision cost.

Prior works have incorporated efficiency or downstream decision cost in batch conformal methods \citep{stutz_learning_2022,einbinder_training_2022,correia_information_2024,yeh_conformal_2025,yeh_end--end_2025,noorani_conformal_2026}, and more recently in online CP \citep{srinivas_online_2026,vaze_simultaneous_2026}, but they do not provide general decision-regret guarantees for online CRC with independent decision and safety losses.

We therefore study online CRC with an explicit objective for decision quality. At each round, the learner incurs both a decision cost and a safety loss. We seek sublinear \emph{decision regret} relative to a safe fixed decision in hindsight, together with an asymptotically vanishing \emph{safety gap}, under adversarial decision costs and safety losses. Our key perspective is to view online CRC as online optimization of decision quality subject to a long-run risk constraint. When the safety loss is convex, we adapt results from constrained online convex optimization \citep[see, e.g.,][]{sarkar_optimal_2026}. Many conformal safety losses, however, are only monotone and may be discontinuous, placing them outside this convex framework. We therefore develop new algorithms and guarantees for this regime as well. Our contributions are as follows:

\begin{enumerate}[nosep]
    \item We show that existing online CP and online CRC algorithms that ignore decision cost can incur linear decision regret even when every decision is safe (\Cref{sec:background:crc-linear-regret}).

    \item To our knowledge, we give the first online CRC algorithm that guarantees both sublinear decision regret and long-run risk control under adversarial decision costs and monotone, potentially discontinuous safety losses, including indicator-type losses common in conformal prediction (\Cref{sec:main-results:monotone}). Our algorithm achieves $O(\sqrt{T(v(T)+1)})$ decision regret and $O(\sqrt{(v(T)+1)/T})$ safety gap.

    \item For online CRC with convex, Lipschitz safety losses, we establish a reduction to constrained online convex optimization (COCO) with adversarial constraints (\Cref{sec:main-results:coco-correspondence}). This connection allows us to build on recent COCO algorithms and extend their guarantees to comparators that may violate the safety constraint on up to $v(T)$ rounds, achieving $O(\sqrt{T}(1+v(T)))$ decision regret with $\widetilde{O}(T^{-1/2})$ safety gap. We further develop a meta-algorithm that enables online CRC algorithms to achieve \emph{zero} safety gap while preserving sublinear decision regret (\Cref{sec:main-results:convex}) under a stricter feasibility assumption.

    \item We extend our safety guarantees from average risk to optimized certainty equivalent (OCE) risk measures, including conditional value-at-risk (CVaR), which are especially relevant to safety-critical decision-making settings. We further develop a meta-algorithm that learns the OCE variational threshold online to improve empirical performance (\Cref{sec:main-results:oce}).

    \item Across three sequential decision-making tasks, our decision-cost-aware methods substantially reduce decision cost relative to safety-only baselines while maintaining long-run risk control (\Cref{sec:experiments}).
\end{enumerate}

\paragraph{Notation.} Throughout the paper, we use the following standard notation. $\N := \{1, 2, \dotsc \}$ denotes the natural numbers. $\Z_+ := \{0, 1, 2, \dotsc\}$ denotes the nonnegative integers. For $n \in \N$, define $[n] := \{1,\dotsc,n\}$. For $x \in \R$, define $[x]_+ := \max\{0,x\}$. $\norm{\cdot}$ denotes the Euclidean norm. $\powerset(A)$ denotes the powerset of a set $A$. $\Pi_C(x)$ denotes the projection of a point $x$ onto a closed convex set $C$. $\partial f(x)$ denotes the subdifferential of a convex function $f$ at $x$. We may sometimes also abuse notation and write $\partial f(x)$ to denote an arbitrary element selected from the subdifferential of $f$ at $x$. For a function $a: \N \to \R$, we write $a(T) \leq o(T)$ to mean $\limsup_{T \to \infty} a(T)/T \leq 0$, or equivalently, $\lim_{T \to \infty} [a(T)]_+/T = 0$.
\section{Related Works}
\label{sec:related-works}

This section highlights the most relevant related works. A more complete discussion is deferred to \Cref{app:related-works}.

\textbf{Online conformal prediction with efficiency guarantees.}\quad
A few recent works on online CP have paired long-run coverage guarantees (also called ``validity'') with a guarantee on prediction-set \emph{efficiency}. \citet{srinivas_online_2026} establishes a competitive ratio bound for 1-dimensional prediction intervals, but this is not readily translated into the regret bounds that we consider in our work. The result also does not apply to multi-dimensional prediction sets or the more general decision costs and safety losses that we study. \cite{vaze_simultaneous_2026} designs an online CP algorithm with long-run coverage guarantees, along with dynamic regret bounds specifically for monotone objectives with opposing monotonicity to miscoverage. This opposing monotonicity assumption may sometimes be appropriate in online CP settings with the 0-1 miscoverage loss (see \Cref{sec:background:crc-too-strict}), but it is not appropriate for the more general decision problems and more general safety losses we study.

\textbf{Online optimization for online conformal prediction.}\quad
Several recent works have explored connections between online convex optimization (OCO) and online CP \citep{areces_online_2025,angelopoulos_gradient_2025,ramalingam_relationship_2025,rivera_online_2026,liu_online_2026}. For example, \cite{liu_online_2026} show that linearized regret bounds against a pinball safety loss are readily translated into coverage guarantees. However, their regret bounds concern coverage-related objectives rather than decision cost.

\textbf{Online conformal risk control.}\quad Online CRC \citep{feldman_achieving_2023,angelopoulos_conformalpid_2023,zecchin_localized_2024,lekeufack_conformal_2024,binucci_conformal_2025} generalizes online CP to the risk control setting which is more relevant for decision-making contexts. \cite{chen_adversarially_2026} further extended the \cite{lekeufack_conformal_2024} result to control the empirical CVaR of safety losses. While these methods establish long-run safety risk control, we show in \Cref{ex:linear-regret} that they can suffer linear decision regret. In contrast, we develop algorithms with not only long-run safety risk control but also sublinear decision regret guarantees, for both convex and monotone safety losses. Our algorithms also provide bounds for all OCE risk measures, which include average safety loss and CVaR as special cases.

\section{Preliminaries}
\label{sec:background}

We begin by formalizing the online decision-making problem (\Cref{sec:background:problem-setting}). Then, we highlight two limitations of existing online CP and CRC methods: ignoring decision cost can lead to large decision costs (\Cref{sec:background:crc-linear-regret}), and targeting safety loss exactly at $\alpha$ can prevent lower-cost, safer decisions (\Cref{sec:background:crc-too-strict}).

\subsection{Problem Setting}
\label{sec:background:problem-setting}

We study an online decision-making problem where at each round $t \in [T]$, the learner selects a decision $\lambda_t \in \Lambda$, where the decision domain $\Lambda$ is a convex, compact subset of $\R^d$. After the learner selects $\lambda_t$, the environment reveals a decision (efficiency) cost $\ell_t: \Lambda \to \R$ and a safety loss $L_t: \Lambda \to \R$. The goal of the learner is to minimize its decision costs while keeping its long-run safety losses below a predetermined, fixed target level $\alpha \in \R$. The time-varying decision cost $\ell_t$ and safety loss $L_t$ functions may change adversarially from round to round; we do not make any distributional or exchangeability assumptions.

Following the existing online CRC literature, our safety goal is to achieve long-run safety risk control. Let $R$ denote a risk measure, such as the expected value $R = \E$. (\Cref{sec:main-results:oce} considers other risk measures beyond $\E$, such as CVaR.) We want the learner to pick $\lambda_{1:T} := (\lambda_1, \dotsc, \lambda_T)$ such that the empirical safety risk $\hat{R}_T$ over the horizon $T$ is asymptotically controlled at level $\alpha$:
\begin{equation}
\label{eq:risk-control-guarantee}
    \hat{R}_T := R(L_1(\lambda_1), \dotsc, L_T(\lambda_T)) \leq \alpha + o(1).
\end{equation}
We call $\hat{R}_T - \alpha$ the \emph{safety gap}.

Note that online CP is a special case of this setting. Let $C_t(\lambda)$ be a family of prediction sets parameterized by $\lambda$, and let $y_t$ be the revealed label. Online CP aims to control the miscoverage loss $L_t(\lambda) := \one[y_t \not\in C_t(\lambda)]$ at a long-run target miscoverage rate $\alpha \in [0,1]$.

Whereas standard online CP and CRC formulations only evaluate long-run safety risk, we further measure the learner's \emph{decision quality} in terms of static regret against a fixed baseline $\lambda \in \Lambda$:
\[
    \Regret_T(\lambda)
    := \sum_{t=1}^T \ell_t(\lambda_t) - \sum_{t=1}^T \ell_t(\lambda).
\]
It is standard to restrict the baseline $\lambda$ to be chosen from some comparator class $\tilde\Lambda \subseteq \Lambda$, and aim to achieve sublinear decision regret with respect to $\tilde\Lambda$, i.e., $\sup_{\lambda \in \tilde\Lambda} \Regret_T(\lambda) \leq o(T)$. For average safety risk ($R = \E$), the natural choice for the comparator class is the ``matched'' comparator class which applies the same average safety criterion as \eqref{eq:risk-control-guarantee} to the comparator:
\[
    \Lambda_\mathrm{matched} := \Set{\lambda \in \Lambda | \frac{1}{T} \sum_{t=1}^T L_t(\lambda) \leq \alpha}.
\]
However, we show in \Cref{app:impossible} that no learner can guarantee both sublinear regret with respect to $\Lambda_\mathrm{matched}$ and long-run average safety risk control on arbitrary sequences of convex decision costs and either monotone or convex safety losses; this impossibility holds even for the online CP setting with nested prediction sets.

Given this impossibility, we start from the more conservative ``always-safe'' comparator class commonly used in COCO \citep[e.g.,][]{sun_safety-aware_2017}, which consists of fixed decisions that satisfy the safety constraint on every round:
\[
    \Lambda_\safe := \set{\lambda \in \Lambda | \forall t \in [T]:\ L_t(\lambda) \leq \alpha}.
\]
As \Cref{ex:linear-regret} shows, algorithms that ignore decision cost can suffer linear decision regret even against $\Lambda_\safe$. As a benchmark for online CRC, however, $\Lambda_\safe$ is very conservative because it excludes any decision with a single violation, even when its average safety loss is below $\alpha$.

To allow occasional violations while retaining the possibility of simultaneous sublinear decision regret and risk control, we introduce the ``mistake-budget'' comparator which is allowed a budget of $v(T)$ violations, where $v: \N \to \Z_+$ is a nondecreasing function:
\begin{equation}
\label{eq:Lambda-safe-v}
    \Lambda_\safe^v := \Set{\lambda \in \Lambda | \sum_{t=1}^T \one[L_t(\lambda) > \alpha] \leq v(T)}.
\end{equation}
We then define $\Regret_T^v := \sup_{\lambda \in \Lambda_\safe^v} \Regret_T(\lambda)$ as the regret against this comparator set.

To the best of our knowledge, we are the first to introduce this particular notion of $\Regret_T^v$ with respect to a mistake-budget comparator. We note that this is a \emph{stronger} notion of regret, compared to the usual notion $\Regret_T = \Regret_T^0$, which is a special case of our definition by setting $v(t) \equiv 0$. Since $\Lambda_\safe \subseteq \Lambda_\safe^v$, we have $\Regret_T \leq \Regret_T^v$, so a bound on $\Regret_T^v$ is also a bound on $\Regret_T$.

Our choice of the mistake-budget comparator is motivated by the observation that when $L_t$ are binary miscoverage losses and $\alpha \in [0,1)$, we have $\one[L_t(\lambda)>\alpha] = [L_t(\lambda)-\alpha]_+ / (1-\alpha)$, so the number of violations is equivalent to the cumulative safety violation up to a constant factor. For general safety losses, counting violations provides a common comparator benchmark across our convex and monotone settings.

\subsection{Ignoring decision cost yields linear regret}
\label{sec:background:crc-linear-regret}

In the following example, we illustrate how controllers that ignore decision cost, including most existing online CP and online CRC algorithms, cannot guarantee sublinear regret for convex decision costs, even when every decision is safe. In contrast, we propose new controllers in \Cref{sec:main-results} that achieve both risk control and sublinear regret.

\begin{example}
\label{ex:linear-regret}
Let $\Lambda = [0,1]$ and $L_t(\lambda) = \alpha$ for every $t \in [T]$ and $\lambda \in \Lambda$, so every decision is safe. Consider two instances with $\ell_t^{(A)}(\lambda)=\lambda$ and $\ell_t^{(B)}(\lambda)=1-\lambda$ for all $t$.
A deterministic controller that ignores decision cost generates the same decisions in both instances. Its regrets satisfy
\[
    \Regret_T^{(A)} = \sum_{t=1}^T \lambda_t, \qquad
    \Regret_T^{(B)} = \sum_{t=1}^T (1 - \lambda_t).
\]
Since $\Regret_T^{(A)} + \Regret_T^{(B)} = T$, we must have
\[
    \max_{i \in \{A,B\}} \Regret_T^{(i)} \geq T/2,
\]
so at least one instance incurs linear regret. For a randomized controller, the same argument applied in expectation gives $\max_{i \in \{A,B\}} \E[\Regret_T^{(i)}] \geq T/2$.
\end{example}

\vspace{-4pt}
\begin{table*}[t]
\centering
\small
\setlength{\tabcolsep}{4pt}
\vspace{-1em}
\caption{Summary of bounds on decision regret and safety gap for our algorithms.
The zero-gap and OCE rows require strict feasibility; OCE rows also require the OCE disutility assumption and a margin $\gamma \in (0,\bar\gamma]$ with $S_\gamma \neq \emptyset$ (\Cref{sec:main-results:oce}). For the convex OCE result, if $T$ is known, choosing $\gamma = \bar\gamma/\sqrt{T}$ yields $O(\sqrt{T}(1 + v(T)))$ regret.
For the monotone OCE result, $\Delta_T(\gamma)$ is the margin gap defined in \Cref{sec:oce-transfer}, and choosing $\gamma$ such that $\Delta_T(\gamma) = o(1)$ yields sublinear regret.}
\label{tab:main-results}
\begin{tabular}{@{}llllll@{}}
\toprule
Risk measure & Safety loss $L_t$ & Domain & $\Regret_T^v$ & Safety gap & Result \\
\midrule
$\E$ & convex, Lipschitz & $\R^d$
    & $O(\sqrt{T}(1 + v(T)))$
    & $\tilde{O}(T^{-1/2})$
    & \Cref{thm:convex-convex-sublinear-conformal} \\
$\E$ & convex, Lipschitz & $\R^d$
    & $O(\sqrt{T}v(T)) + \tilde{O}(\sqrt{T})$
    & $0$
    & \Cref{thm:main-convex-no-violation} \\
$\E$ & monotone & $\R$
    & $O(\sqrt{T(v(T)+1)})$
    & $O(T^{-1/2}\sqrt{v(T)+1})$
    & \Cref{thm:main-scalar-violation} \\
\midrule
$\OCE_\phi$ & convex, Lipschitz & $\R^d$
    & $O(\sqrt{T}(1 + v(T)))$
    & $\tilde{O}(T^{-1/2})$
    & \Cref{thm:main-oce-convex} \\
$\OCE_\phi$ & monotone & $\R$
    & $O(\sqrt{T(v(T)+1)} + T\Delta_T(\gamma))$
    & $O(T^{-1/2}\sqrt{v(T)+1})$ & \Cref{cor:oce-buffered-monotone} \\
\bottomrule
\end{tabular}
\end{table*}
\vspace{-4pt}

\subsection{Exact calibration can prevent lower-cost, safer decisions}
\label{sec:background:crc-too-strict}

Ignoring decision cost can be reasonable when safety loss and decision cost are known (or assumed) to be anti-correlated: accepting greater risk allows lower-cost decisions. For online CP with nested prediction sets, larger sets reduce miscoverage but increase the usual decision cost, prediction-set size. Exploiting the opposing monotonicity between miscoverage and a monotone decision cost is how \citet{vaze_simultaneous_2026} establishes dynamic regret bounds for ACI \citep{gibbs_adaptive_2021}.

For general decision costs, however, there is no reason to assume this relationship. Decision cost and safety loss may be correlated in any way, including being monotone in the same direction. In this case, a safer decision can also have lower cost. A controller that targets safety loss exactly at $\alpha$ cannot exploit such opportunities to sustain risk below $\alpha$.

This limitation appears in the two-sided calibration guarantees of several existing online CP and online CRC methods, including adaptive conformal inference (ACI, \citealp{gibbs_adaptive_2021}), its variant with decaying step sizes \citep{angelopoulos_online_2024}, and Conformal PID Control \citep{angelopoulos_conformalpid_2023}. Under their respective assumptions, these methods give both an upper bound $\hat{R}_T \leq \alpha + o(1)$ and a lower bound $\hat{R}_T \geq \alpha - o(1)$ on empirical average safety loss (with $R = \E$). This is stronger than the one-sided safety requirement in \eqref{eq:risk-control-guarantee}, but prevents these controllers from sustaining lower safety loss even when doing so would reduce decision cost. (We note that conformal decision theory (CDT, \citealp{lekeufack_conformal_2024}) only gives a one-sided bound and does not force this convergence, although its update still does not account for decision cost.) We provide an extended discussion on the two-sided risk bounds of existing online CP and online CRC algorithms in \Cref{app:existing-crc-guarantee}.

\section{Main Results}
\label{sec:main-results}

Our main results establish sublinear decision regret guarantees for the online CRC problem with either convex or monotone safety losses while simultaneously controlling long-run safety risk. Our key insight is to connect online CRC with constrained online convex optimization (COCO), allowing us to adapt existing regret and safety guarantees to mistake-budget comparators for convex, Lipschitz safety losses (\Cref{sec:main-results:convex}), including an extension to achieve zero safety gap. We then consider monotone safety losses that need not be convex or Lipschitz, including indicator losses used in online CP (\Cref{sec:main-results:monotone}). Finally, we extend risk control from empirical means to OCE risk measures (\Cref{sec:main-results:oce}). \Cref{tab:main-results} summarizes the regret and safety guarantees. All proofs are deferred to the \hyperref[app:proofs-intro]{Appendix}.

We make the following assumptions throughout all results.

\begin{assumption}[Standing assumptions]
\label{as:general}\hfill
\begin{enumerate}[nosep]
\item $\Lambda \subset \R^d$ is a nonempty, closed, convex set with diameter bounded by $D \in (0,\infty)$.
\item For all $t \in \N$, the decision cost $\ell_t: \Lambda \to \R$ is convex.
\item There is a constant $G_\ell < \infty$ such that, for all $t \in \N$ and $\lambda \in \Lambda$, every subgradient $s \in \partial\ell_t(\lambda)$ satisfies $\norm{s} \leq G_\ell$.
\item There is a constant $B_L < \infty$ such that $\abs{L_t(\lambda)} \leq B_L$ for every $t \in \N$, $\lambda \in \Lambda$.
\item The always-safe set is nonempty: $\Lambda_\safe \neq \emptyset$.
\item The comparator's mistake budget $v: \N \to \Z_+$ is nondecreasing, known, and sublinear ($v(T) = o(T)$).
\end{enumerate}
\end{assumption}

\subsection{Correspondence between Online CRC and COCO}
\label{sec:main-results:coco-correspondence}

When safety losses $L_t$ are convex, the online CRC risk control guarantee \eqref{eq:risk-control-guarantee} is equivalent to the sublinear long-run safety guarantee studied in the COCO problem. To see this, define $g_t(\lambda) := L_t(\lambda) - \alpha$, which inherits convexity from $L_t$. Then, we have
\[
    \frac{1}{T} \sum_{t=1}^T L_t(\lambda_t) \leq \alpha + o(1)
    \quad\iff\quad
    \sum_{t=1}^T g_t(\lambda_t) \leq o(T).
\]
For convex, Lipschitz decision costs and safety losses, existing COCO algorithms therefore provide simultaneous sublinear decision-regret and risk-control guarantees \citep{sun_safety-aware_2017,guo_online_2022,sinha_optimal_2024,sarkar_optimal_2026}. We explicitly describe the correspondence in commonly used notation between the online CRC setting and the COCO setting in \Cref{tab:notation-correspondence}.

Our results address two additional challenges. First, we extend the COCO analysis from always-safe comparators to the stronger mistake-budget class $\Lambda_\safe^v$ from \eqref{eq:Lambda-safe-v}. Second, monotone safety losses, including discontinuous miscoverage indicators such as $L_t(\lambda) := \one[y_t \not\in C_t(\lambda)]$, need not satisfy the convexity and Lipschitz assumptions of these COCO guarantees. We develop sublinear decision regret bounds for this monotone setting with a separate, novel algorithm in \Cref{sec:main-results:monotone}.

\begin{table}[t]
\centering
\small
\setlength{\tabcolsep}{4pt}
\vspace{-1em}
\caption{COCO / online CRC correspondence}
\label{tab:notation-correspondence}
\begin{tabular}{@{}lll@{}}
\toprule
& COCO notation & Online CRC notation \\
\midrule
decision variable
    & $x_t \in \Kcal$
    & $\lambda_t \in \Lambda$ \\
decision cost
    & $f_t(x)$
    & $\ell_t(\lambda)$ \\
safety constraint
    & $g_t(x)$
    & $L_t(\lambda) - \alpha$ \\
comparator
    & $\Kcal_\safe^v$
    & $\Lambda_\safe^v$ \\
safety guarantee
    & $\displaystyle \sum_{t=1}^T g_t(x_t) \leq o(T)$
    & $\displaystyle \frac{1}{T} \sum_{t=1}^T L_t(\lambda_t) \leq \alpha + o(1)$ \\
\bottomrule
\end{tabular}
\end{table}
\vspace{-4pt}

\subsection{Convex Lipschitz Safety Loss}
\label{sec:main-results:convex}

In this section, we present \AnyCOCO{} (\Cref{alg:anytime-coco-conformal}) and show that it achieves our desired risk control guarantee and sublinear decision regret for the setting of convex, Lipschitz safety losses defined on $\Lambda$. Our algorithm is adapted from the Anytime COCO algorithm of \citet{sarkar_optimal_2026}.

\begin{assumption}[Convex safety loss]
\label{as:convex-safety}
For every $t \in \N$, the safety loss $L_t: \Lambda \to \R$ is convex and $G_L$-Lipschitz for some constant $G_L < \infty$. Specifically, for every $t \in \N$ and $\lambda \in \Lambda$, every subgradient $r \in \partial L_t(\lambda)$ satisfies $\norm{r} \leq G_L$.
\end{assumption}
Set $G := \max\{G_\ell,G_L\} > 0$, and define the scaled decision and safety losses
\[
    \tilde\ell_t(\lambda) := \frac{\ell_t(\lambda)}{2DG},
    \qquad
    \tilde{g}_t(\lambda) := \frac{[L_t(\lambda) - \alpha]_+}{2DG}
\]
and define, for all $t \in \N$,
\[
    \kappa_t := 4\sqrt{t} \sqrt{\ln(t) + 1} \cdot (\ln(\ln(t)+1) + 1)
    = \tilde{O}(\sqrt{t}).
\]
The algorithm maintains an inflated queue $Q_t$ of positive safety gaps and applies AdaGrad \citep{duchi_adaptive_2011} to the surrogate $\hat\ell_t(\lambda) := \tilde\ell_t(\lambda) + w_t\tilde{g}_t(\lambda)$, holding $w_t$ fixed as a function of $\lambda$. Its parameters do not depend on the horizon or the comparator's violation budget.

\begin{algorithm}[t]
\caption{\AnyCOCO{} for online CRC}
\label{alg:anytime-coco-conformal}
\begin{algorithmic}[1]
\State \textbf{Input:} decision set $\Lambda$ with $\diam(\Lambda) \leq D$, target safety level $\alpha$, Lipschitz bounds $G_\ell,G_L \geq 0$
\State \textbf{Parameters:} $G = \max\{G_\ell,G_L\}$, $\mu_t = 1/\kappa_t$ for $t \geq 1$, and $\mu_0 = \mu_1$
\State \textbf{Initialize:} fix any $\lambda_1 \in \Lambda$ and set $Q_0 = 0$
\For{$t = 1,2,\dotsc$}
    \State Submit $\lambda_t$
    \State Observe $L_t(\lambda_t)$ and choose $s_t \in \partial\ell_t(\lambda_t)$ and $r_t \in \partial L_t(\lambda_t)$
    \State Set $r_t^+ = r_t$ if $L_t(\lambda_t) > \alpha$, and $r_t^+ = \zero$ otherwise
    \State Update $Q_t = \frac{\mu_{t-1}}{\mu_t} Q_{t-1} + \tilde{g}_t(\lambda_t)$, set $w_t = \mu_t e^{\mu_t Q_t}$
    \State Set $\hat{s}_t = \frac{s_t + w_t r_t^+}{2DG} \in \partial\hat\ell_t(\lambda_t)$
    \State Set $\eta_t = \frac{D}{\sqrt{2\sum_{\tau=1}^t \norm{\hat{s}_\tau}^2}}$ if the denominator is positive, and $\eta_t = 0$ otherwise
    \State Update $\lambda_{t+1} = \Pi_\Lambda\left[\lambda_t - \eta_t\hat{s}_t\right]$
\EndFor
\end{algorithmic}
\end{algorithm}

\begin{theorem}
\label{thm:convex-convex-sublinear-conformal}
Suppose \Cref{as:general,as:convex-safety} hold with $G := \max\{G_\ell,G_L\} > 0$. Set $B_\alpha := B_L + \abs{\alpha}$. Then \Cref{alg:anytime-coco-conformal} satisfies, for every $T \in \N$,
\begin{align*}
    \Regret_T^v
    &\leq 2DG(\sqrt{T} + 1) + \frac{5}{2} B_\alpha \sqrt{T} v(T) \\
    &= O\left(\sqrt{T}(1 + v(T))\right), \\
    \frac{1}{T} \sum_{t=1}^T L_t(\lambda_t)
    &\leq \alpha + \frac{2DG}{T} \kappa_T \ln(5T) \\
    &= \alpha + \tilde{O}(T^{-1/2}),
\end{align*}
with constants independent of $T$ and $v$. The decision regret bound is sublinear whenever $v(T) = o(\sqrt{T})$.
\end{theorem}

Furthermore, if some decision is strictly feasible with margin at least $\gamma > 0$, running \AnyCOCO{} at the tightened target $\alpha - \gamma$ lowers its safety gap bound by $\gamma$ at the expense of an additional term in its regret bound against $\Lambda_\safe^v$. The margin $\gamma$ controls this tradeoff between safety gap and decision regret. In particular, \Cref{thm:main-convex-no-violation} below specializes the choice of $\gamma$ to achieve, to the best of our knowledge, the first online CRC algorithm with \emph{zero safety gap} while retaining sublinear decision regret.

\begin{theorem}[\AnyCOCO{} with zero safety gap]
\label{thm:main-convex-no-violation}
Suppose \Cref{as:general,as:convex-safety} hold with $G := \max\{G_\ell,G_L\} > 0$. Let $T \in \N$ be known, and set $B_\alpha := B_L + \abs{\alpha}$. Suppose there exist $\bar\lambda \in \Lambda$ and a known margin $\bar\gamma > 0$ such that $L_t(\bar\lambda) \leq \alpha - \bar\gamma$ for every $t \in [T]$. Define $B_T := 2 D G \kappa_T \ln(5T) = \tilde{O}(\sqrt{T})$. If $B_T \leq \bar\gamma T$, run \Cref{alg:anytime-coco-conformal} with target $\alpha - \gamma$, where $\gamma := B_T/T$. Then, against the original comparator $\Lambda_\safe^v$, its decisions satisfy $\frac{1}{T} \sum_{t=1}^T L_t(\lambda_t) \leq \alpha$ with
\begin{align*}
    \Regret_T^v
    &\leq 2DG(\sqrt{T} + 1)
    + \frac{5}{2} (B_\alpha + \bar\gamma)\sqrt{T}v(T)
    + \frac{D G_\ell}{\bar\gamma} B_T \\
    &= O\left(\sqrt{T} v(T)\right) + \tilde{O}\left(\sqrt{T}\right).
\end{align*}
\end{theorem}

For a fixed strictly feasible margin $\bar\gamma$, $B_T \leq \bar\gamma T$ holds for all sufficiently large $T$. The regret bound is sublinear when $v(T) = o(\sqrt{T})$ and reduces to $\tilde{O}(\sqrt{T})$ when $v \equiv 0$. We note that although \AnyCOCO{}'s standard regret bound holds anytime (without prior knowledge of the horizon $T$), the tightened version here depends on $T$.

We derive \Cref{thm:main-convex-no-violation} through a meta-algorithm based on the constraint-tightening approach of \citet{mahdavi_trading_2012}, which enables online CRC algorithms to achieve zero safety gap, provided their regret and cumulative safety bounds hold uniformly under constraint tightening. The general meta-algorithm and its formal assumptions are given in \Cref{sec:convex-meta-no-violation}.

\subsection{Monotone safety loss}
\label{sec:main-results:monotone}

We now consider safety losses that are monotone over a scalar decision domain, and may not be convex or Lipschitz. Importantly, this setting includes the discontinuous indicator losses used in online CP. We develop a novel algorithm, \BufOGD{} (\Cref{alg:buffered-monotone-ogd-conformal}), based on online gradient descent (OGD), and show that it achieves sublinear decision regret and the risk control guarantee in this setting.

\begin{assumption}[Monotone safety losses]
\label{as:monotone-scalar}
$\Lambda = [0,D]$ for some $D > 0$. For every $t \in \N$, the safety loss $L_t: \Lambda \to \R$ is nondecreasing.
\end{assumption}

The key idea behind \BufOGD{} is to exploit monotonicity to incorporate safety information directly into the projection step of OGD. Specifically, let $N_t(\lambda) := \sum_{\tau=1}^t \mathbf{1}[L_\tau(\lambda) > \alpha]$ count the safety violations incurred by a fixed decision $\lambda$ through round $t$. By monotonicity, the decisions satisfying $N_t(\lambda) \leq v(T)$ form an interval of the form $[0,b_{t+1}]$ or $[0,b_{t+1})$ containing every comparator in $\Lambda_{\mathrm{safe}}^v$. To control the learner's own violations, \BufOGD{} projects each decision-cost gradient step onto $[0,[b_{t+1}-\gamma]_+]$. The buffer $\gamma > 0$ ensures that repeated violations sufficiently shrink the projection interval, at the expense of additional decision regret. The following theorem shows how to balance these competing effects.

\begin{algorithm}[t]
\caption{\BufOGD{}}
\label{alg:buffered-monotone-ogd-conformal}
\begin{algorithmic}[1]
\State \textbf{Input:} decision set $\Lambda = [0,D]$, target $\alpha$, known horizon $T$ and budget $v(T)$, step size $\eta > 0$, buffer $\gamma > 0$
\State \textbf{Initialize:} $N_0(\lambda) = 0$ for $\lambda \in \Lambda$, $b_1 = D$, $a_1 = [D-\gamma]_+$, $\lambda_1 \in [0,a_1]$
\For{$t = 1,\dotsc,T$}
    \State Play $\lambda_t$
    \State Observe $s_t \in \partial\ell_t(\lambda_t)$ and $L_t: \Lambda \to \R$
    \State Set $N_t(\lambda) = N_{t-1}(\lambda) + \one[L_t(\lambda) > \alpha]$ for $\lambda \in \Lambda$
    \State Set $b_{t+1} = \sup\Set{\lambda \in \Lambda | N_t(\lambda) \leq v(T)}$
    \State Set $a_{t+1} = [b_{t+1}-\gamma]_+$
    \State Update $\lambda_{t+1} = \Pi_{[0,a_{t+1}]}(\lambda_t - \eta s_t)$
\EndFor
\end{algorithmic}
\end{algorithm}

\begin{theorem}[Monotone safety loss with a mistake-budget comparator]
\label{thm:main-scalar-violation}
Suppose \Cref{as:general,as:monotone-scalar} hold with $G_\ell > 0$. Suppose $T$ is known, and set $B_\alpha := B_L + \abs{\alpha}$. Run \Cref{alg:buffered-monotone-ogd-conformal} with $\eta = D/(G_\ell\sqrt{T})$ and constant buffer $\gamma = D\sqrt{(v(T)+1)/T}$. Then
\begin{align*}
    \Regret_T^v
    &\leq D G_\ell \sqrt{T} + D G_\ell \sqrt{T(v(T)+1)} \\
    &= O\left(\sqrt{T(v(T)+1)}\right), \\
    \frac{1}{T} \sum_{t=1}^T L_t(\lambda_t)
    &\leq \alpha + \frac{B_\alpha}{T} \left(\sqrt{T(v(T)+1)} + v(T)\right) \\
    &= \alpha + O\left( T^{-1/2}\sqrt{v(T)+1} \right).
\end{align*}
The upper bound on regret is sublinear and the upper bound on the safety gap vanishes whenever $v(T) = o(T)$.
\end{theorem}

The proof is given in \Cref{thm:monotone-scalar-violation}. The regret bound follows from standard OGD with a $\gamma$-buffered comparator, while the safety bound follows because every $v(T)+1$ violating rounds decrease the upper endpoint of the projection interval by at least $\gamma$, unless it has already reached zero. With $v\equiv0$ and $\gamma=D/\sqrt{T}$, both decision regret and cumulative safety gap are $O(\sqrt{T})$.

Unlike the result for convex safety losses, our result for monotone safety losses requires neither Lipschitzness nor access to safety loss subgradients. However, whereas \AnyCOCO{} is an anytime algorithm, both the step size and buffer in \Cref{thm:main-scalar-violation} for \BufOGD{} depend on advanced knowledge of $T$. Furthermore, whereas \AnyCOCO{} only needs first-order safety feedback (i.e., the value of $L_t(\lambda_t)$), \BufOGD{} assumes full-function safety safety feedback (i.e., access to the entire function $L_t$). We note that this full-function feedback is not unique to our algorithm. While first-order safety feedback suffices for simpler online CP algorithms like ACI \citep{gibbs_adaptive_2021}, several recent online CP algorithms (e.g., \citep{bhatnagar_improved_2023,areces_online_2025}) also rely on full-function safety feedback.

\subsection{OCE extension}
\label{sec:main-results:oce}

The guarantees in the preceding sections control the empirical average safety loss. However, a low average can conceal occasional large losses, which may be particularly consequential in high-stakes applications. One way to account for such losses is to control tail risks such asconditional value-at-risk (CVaR), which measures the average loss in the upper tail of the loss distribution. In this section, we extend our algorithms to control the broader family of optimized certainty equivalent (OCE) risk measures \citep{ben-tal_expected_1986,bental2007oldnew}, which includes both the expectation and CVaR as special cases.

\begin{definition}
\label{def:oce-informal}
Let $\phi: \R \to \R$ be convex, nondecreasing, and satisfy $\phi(0) = 0$, $1 \in \partial\phi(0)$. The empirical \textbf{optimized certainty equivalent (OCE) risk} with disutility function $\phi$ of a trajectory $z_{1:T} \in \R^T$ is
\[
    \OCE_\phi(z_{1:T}) := \min_{\sigma \in \R} \frac{1}{T} \sum_{t=1}^T \left( \sigma + \phi(z_t - \sigma) \right).
\]
\end{definition}

In particular, the expectation corresponds to the identity disutility $\phi(u) = u$. For a level $\beta \in [0,1)$, $\beta$-CVaR corresponds to $\phi(u) = [u]_+/(1-\beta)$:
\begin{equation}
\label{eq:cvar-risk}
    \widehat{\CVaR}_\beta := \min_{\sigma \in \R} \frac{1}{T} \sum_{t=1}^T \left( \sigma + \frac{[L_t(\lambda_t) - \sigma]_+}{1-\beta} \right).
\end{equation}
At $\beta=0$, CVaR reduces to the empirical mean.

Our goal is the risk control guarantee \eqref{eq:risk-control-guarantee} with $R = \OCE_\phi$: $\hat{R}_T = \OCE_\phi\left(L_{1:T}(\lambda_{1:T})\right) \leq \alpha + o(1)$. Since $\phi(0) = 0$ and $1 \in \partial\phi(0)$ give $\phi(u) \geq u$ for every $u \in \R$, the OCE is always at least the empirical mean, so OCE risk control is at least as strict as mean risk control.

To control OCE risk, we define the per-round surrogate safety loss
\begin{equation}
\label{eq:oce-surrogate}
    L_t^\phi(\lambda) := \sigma_t + \phi(L_t(\lambda) - \sigma_t),
\end{equation}
where $\sigma_t$ is an auxiliary threshold. For any fixed threshold $\sigma_t = \sigma$, the empirical average of the surrogate losses upper-bounds the OCE risk by \Cref{def:oce-informal}. In particular, setting $\sigma = \alpha$ gives
\[
    \OCE_\phi(L_{1:T}(\lambda_{1:T}))
    \leq \frac{1}{T} \sum_{t=1}^T L_t^\phi(\lambda_t)
    \leq \alpha + \frac{G_\phi}{T}
    \sum_{t=1}^T [L_t(\lambda_t)-\alpha]_+,
\]
where $G_\phi$ is the Lipschitz constant of $\phi$. Although our preceding results (\Cref{thm:convex-convex-sublinear-conformal,thm:main-scalar-violation}) are stated in terms of empirical average safety loss, their proofs establish the stronger guarantee that $\sum_{t=1}^T [L_t(\lambda_t)-\alpha]_+ = o(T)$. The above inequality therefore implies that both algorithms already achieve OCE risk control for any Lipschitz disutility function $\phi$ (\Cref{app:oce}).

However, the tightness of the first inequality depends on the choice of threshold $\sigma$. If $\alpha$ is far from the minimizing threshold, the surrogate may substantially overestimate the OCE risk, leading to unnecessarily conservative decisions. Following the motivation of \citet[Section~2.4]{chen_adversarially_2026} for CVaR, we therefore learn $\sigma_t$ online from the realized safety losses to mitigate this conservatism.

To apply our existing algorithms, we first show that $L_t^\phi$ preserves the required structure (\Cref{lemma:oce-surrogate}). It inherits convexity from $L_t$ and is Lipschitz when $\phi$ is Lipschitz. Since $L_t(\lambda)\leq\alpha$ does not generally imply surrogate feasibility, we additionally require strict feasibility, as in the zero-safety-gap result. We summarize these assumptions below.

\begin{assumption}
\label{as:oce-disutility}
There is a constant $G_\phi < \infty$ such that $\delta \leq G_\phi$ for every $u \in \R$ and $\delta \in \partial\phi(u)$. There exist $\bar\lambda \in \Lambda$ and $\bar\gamma > 0$ such that $L_t(\bar\lambda) \leq \alpha - \bar\gamma$ for every $t \in [T]$.
\end{assumption}

For $\gamma \in (0,\bar\gamma]$, define the set of restricted thresholds
\[
    S_\gamma := \set{\sigma \in [-B_L, B_L] | \sigma + \phi(\alpha - \gamma - \sigma) \leq \alpha}.
\]
Then, for every $\sigma_t \in S_\gamma$, $L_t(\lambda) \leq \alpha - \gamma$ implies $L_t^\phi(\lambda) \leq \alpha$, and $\bar\lambda$ is safe for every surrogate.\footnote{In this section, $\gamma$ denotes this safety margin, not the buffer of \Cref{alg:buffered-monotone-ogd-conformal}.} 

We introduce a meta-algorithm (\Cref{alg:oce-meta}) to learn $\sigma_t$ online by FTRL over $S_\gamma$, extending the CVaR threshold update of \citet[Section~2.4]{chen_adversarially_2026} to general OCE risks. Combining this threshold learner with \AnyCOCO{} gives \OCEACOCO{} (\Cref{alg:oce-anytime-coco} in \Cref{app:oce}). Threshold learning converts surrogate control into OCE control, while the safety margin allows us to compare against the original comparator class. The resulting guarantee is as follows.

\begin{theorem}[\OCEACOCO; proof in \Cref{app:oce}]
\label{thm:main-oce-convex}
Suppose \Cref{as:general,as:convex-safety,as:oce-disutility} hold with $\max\{G_\ell,G_L\} > 0$. For any $\gamma \in (0,\bar\gamma]$ with $S_\gamma \neq \emptyset$, \OCEACOCO{} satisfies
\begin{align*}
    &\Regret_T^v
    \leq O\left(\sqrt{T}(1 + v(T)) + \frac{\gamma T}{\bar\gamma}\right), \\
    &\OCE_\phi\left(L_{1:T}(\lambda_{1:T})\right)
    \leq \alpha + \tilde{O}(T^{-1/2}).
\end{align*}
\end{theorem}

The theorem gives vanishing OCE safety gap while retaining regret against the original class $\Lambda_\safe^v$. The margin $\gamma$ creates a tradeoff: a fixed $\gamma$ preserves the anytime nature of the algorithm but contributes a term of order $\gamma T/\bar\gamma$ to the regret bound. If the horizon is known and $S_{\bar\gamma/\sqrt{T}} \neq \emptyset$, choosing $\gamma = \bar\gamma/\sqrt{T}$ yields $\Regret_T^v = O(\sqrt{T}(1 + v(T)))$, and hence sublinear regret whenever $v(T) = o(\sqrt{T})$. Thus, unlike \AnyCOCO{}, the OCE extension is not anytime, so we call it \OCEACOCO{}.

We defer the quantitative bounds and the full proof to \Cref{app:oce}. The analogous extension of \BufOGD{} to OCE risk is given in \Cref{cor:oce-buffered-monotone}.

\section{Experiments}
\label{sec:experiments}

We evaluate cumulative decision cost \(\sum_{t=1}^T \ell_t(\lambda_t)\) and empirical mean or CVaR safety risk across manufacturing, fraud detection, and portfolio allocation experiments. We label our decision-cost-aware algorithms:
\begin{itemize}[nosep]
    \item \AnyCOCO{} (\Cref{alg:anytime-coco-conformal}) and its tightened variant \TightAnyCOCO{}, which runs \AnyCOCO{} at a tightened target $\alpha - \gamma$ as in \Cref{thm:main-convex-no-violation} but with a fixed margin $\gamma$ (\Cref{app:exp-common}), for convex, Lipschitz safety losses;
    \item \BufOGD{} using $v \equiv 0$ and \BufOGDv{} using $v > 0$ (\Cref{alg:buffered-monotone-ogd-conformal}) for monotone safety losses;
    \item \textsf{OCE}-prefixed versions of our algorithms for the OCE extension described in \Cref{sec:main-results:oce}.
\end{itemize}

We compare our methods against two existing online CRC algorithms, which do not consider decision cost and only provide safety risk control guarantees on our environments with monotone safety losses, and against a baseline that ignores the safety loss:
\begin{itemize}[nosep]
    \item \CC{}, the ``conformal controller'' from \cite{lekeufack_conformal_2024}, which provides risk guarantees for average safety loss ($R=\E$);
    \item \RUCC{}, the ``Rockafellar-Uryasev Conformal CVaR'' controller from \cite{chen_adversarially_2026}, which provides CVaR risk control guarantees ($R = \CVaR_\beta$);
    \item \CostOGD{}, which minimizes decision cost via projected online gradient descent on $\ell_t$, without considering safety loss.
\end{itemize}

We find that our decision-cost-aware methods control safety risk while achieving lower decision cost than existing safety-only methods that ignore decision cost. More environmental details and hyperparameters can be found in \Cref{app:experiments}, and code to reproduce our experiments is available in a repo.\footnote{\url{https://github.com/NataliaZhang/online-crc-regret.git}}

\begin{figure*}[t]
\centering
\includegraphics[width=\textwidth]{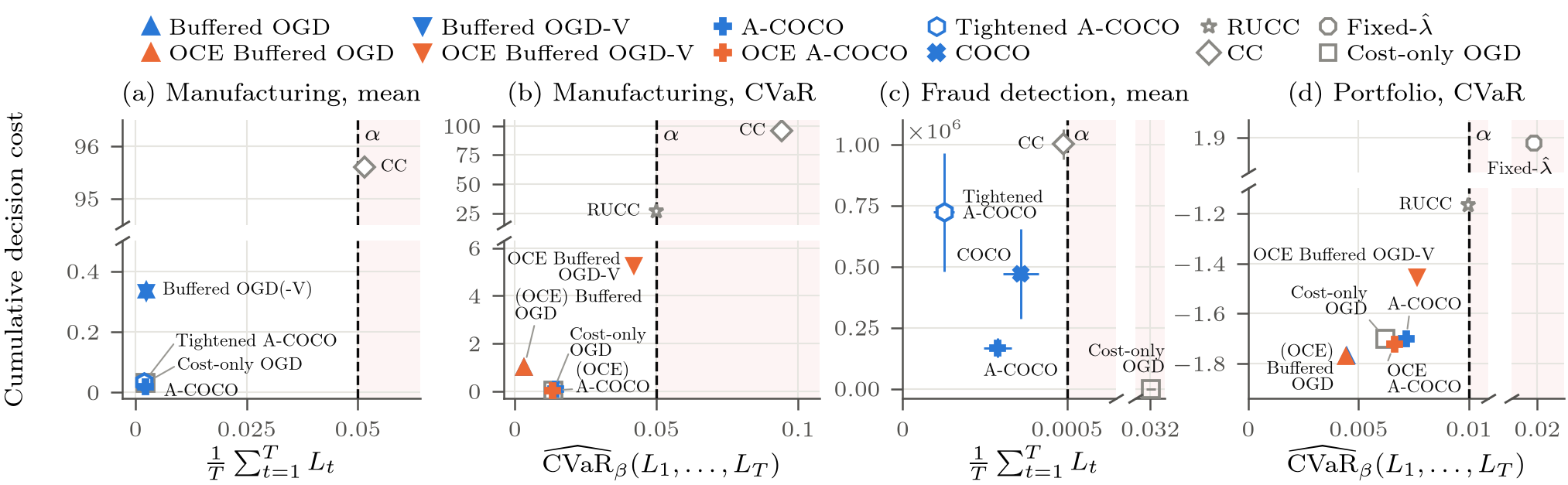}\vspace{-2em}
\caption{Decision cost versus empirical risk across the three environments. The dashed line marks the risk target $\alpha$; lower is better on both axes. Blue (base algorithms) and orange (OCE extensions) markers denote decision-aware methods, and gray hollow markers denote baselines, including the safety-only baselines and the cost-only method. (a)~Manufacturing under mean risk. (b)~Manufacturing under $\CVaR_{0.95}$. (c)~Credit-card fraud detection under mean risk. (d)~Portfolio allocation under $\CVaR_{0.85}$. }
\label{fig:exp-results}
\refstepcounter{panel}\label{fig:exp-manufacturing}
\refstepcounter{panel}\label{fig:exp-manufacturing-oce}
\refstepcounter{panel}\label{fig:exp-fraud}
\refstepcounter{panel}\label{fig:exp-portfolio}
\end{figure*}

\subsection{Synthetic manufacturing example}
\label{sec:exp-manufacturing}

We begin with a synthetic manufacturing example. An operator sets a production speed $\lambda_t \in \Lambda = [0,1]$. The decision cost $\ell_t(\lambda) := (\lambda - r_t)^2$ penalizes deviations from a moving demand target $r_t$, and the safety loss $L_t(\lambda) := \lambda^{p_t}$ is the defect rate under changing factory conditions $p_t \in [1,3]$. Demand $r_t$ and factory condition $p_t$ follow independent noisy sinusoids (see \Cref{app:exp-manufacturing}). We use $T = 2000$, $\alpha = 0.05$, and $N = 1000$ realizations.

We design $\ell_t, L_t$ to satisfy all of the assumptions required by our algorithms and the baselines we compare against. Both $\ell_t, L_t$ are convex and Lipschitz. $L_t$ is monotone increasing with $L_t(0) = 0$ and bounded by 1, and $\bar\lambda = 0$ is strictly feasible with margin $\bar\gamma = \alpha$.

By design, $r_t < \alpha$ and $L_t(\lambda) \leq \lambda$, so the safety constraint is inactive at the decision-cost minimizer. This example therefore tests whether a controller avoids driving its risk up to $\alpha$ when safer decisions also have lower cost (\Cref{sec:background:crc-too-strict}).

\textbf{Results.}\quad
On the mean safety target (\Cref{fig:exp-manufacturing}), all four of our decision-aware methods meet the safety target (\BufOGD{} and \BufOGDv{} coincide on the plot) with over 2 orders of magnitude lower decision cost than \CC. As anticipated in \Cref{sec:background:crc-too-strict}, \CC{} drives the average safety loss toward $\alpha$, even though decisions with lower safety and decision cost are available. Also as expected, we see that \TightAnyCOCO{} trades higher decision cost for a lower risk.

Under the target $\widehat{\CVaR}_{0.95} \leq \alpha$ (\Cref{fig:exp-manufacturing-oce}), all of our decision-cost-aware algorithms satisfy the tail risk safety target on average. In contrast, while \RUCC{}'s safety loss is near the CVaR target, it (like \CC{}) drives the risk to the target regardless of the demand, at a cumulative decision cost of 26.9, over 5$\times$ higher than the largest cumulative decision cost 5.3 incurred by any of our decision-cost-aware algorithms. (\CC{} fails the CVaR target, illustrating that mean control does not ensure tail-risk control.)
\CostOGD{} achieves low decision cost while meeting both safety targets, as expected given that the safety constraint is inactive by design. But unlike our methods, \CostOGD{} provides no safety guarantee.

\Cref{fig:exp-manufacturing-oce} also compares the OCE variants of \BufOGD{} and \AnyCOCO{} with their base algorithms under the same experimental settings. Both OCE variants achieve lower decision cost and empirical CVaR, with larger improvements for \AnyCOCO{}, suggesting that our OCE meta-algorithm can offer empirical benefits.

\subsection{Credit card fraud detection}
\label{sec:exp-fraud}

Following \citet{sinha_optimal_2024}, we classify credit card transactions from the dataset of \citet{pozzolo_calibrating_2015}. After randomly shuffling the dataset, we pretrain a neural network classifier on the first $20\%$ of transactions, then only update the weight vector $\lambda \in \R^{11}$ from its final linear layer online. For transaction features $z_t$, let $\varphi(z_t)$ be the features extracted by the pretrained network and $a_t(\lambda) := \inner{\lambda}{(\varphi(z_t),1)}$ denote the resulting logit. For label $y_t \in \{0,1\}$, where $y_t=1$ indicates a fraudulent transaction, we define a decision cost $\ell_t(\lambda) := (1-y_t) \log\left(1 + e^{a_t(\lambda)}\right)$ which penalizes false alarms on legitimate transactions, and a convex safety loss $L_t(\lambda) := y_t \log\left(1 + e^{-a_t(\lambda)}\right)$ which penalizes missed detections. We classify the remaining $T=227{,}846$ transactions with a mean safety target $\alpha = 5 \times 10^{-4}$. To run \CC{} on this environment with vector-valued $\lambda$, we let \CC{} pick a scalar interpolation between a randomly initialized $\lambda_1$ and a known safe decision. Further details are given in \Cref{app:exp-fraud}.

\textbf{Results.}\quad
Our decision-cost-aware methods satisfy the safety target on average while substantially reducing false alarms (\Cref{fig:exp-fraud}).\footnote{For completeness, in this environment only, we also implement another COCO algorithm proposed by \cite{sinha_optimal_2024}, the paper from which we borrow this credit card fraud detection experiment. This algorithm is simply labeled \COCO{} in \Cref{fig:exp-fraud}, and is noted by \cite{sarkar_optimal_2026} as the predecessor to \AnyCOCO{}.} \AnyCOCO{} incurs a cumulative decision cost of $\approx 1.7 \times 10^5$, while \CC{} incurs a roughly $6\times$ higher decision cost. As anticipated in \Cref{sec:background:crc-too-strict}, \CC{} does not use the decision cost to distinguish among safe decisions: it only interpolates between $\lambda_1$ and a fixed safe decision, and every such interpolation flags every transaction as fraud. Compared to \AnyCOCO{}, \TightAnyCOCO{} trades higher decision cost for lower safety loss. Error bars show $\pm 1$ standard error across ten random orderings.
In contrast, \CostOGD{} achieves a low decision cost by flagging almost no transactions, and thus fails to detect any fraud (\Cref{tab:fraud-metrics}). Its average safety loss of $0.032$ exceeds the safety target severely ($64$ times the target $\alpha$).

\subsection{Portfolio allocation}
\label{sec:exp-portfolio}

We adapt the portfolio experiment of \citet{chen_adversarially_2026} using 8742 trading days from 1991--2025. Each decision $\lambda_t \in [0,1]$ allocates wealth between the S\&P 500 and a ``risk-free'' (10-year Treasury) position. Our mean-variance decision cost is $\ell_t(\lambda) := -\left(\lambda r_t^{\mathrm{eq}} + (1-\lambda) r_t^{\mathrm{rf}}\right) + 5 \lambda^2 \hat\sigma_t^2$ where $\hat\sigma_t$ measures trailing equity volatility.
The safety loss $L_t(\lambda):=\lambda\hat\sigma_t$ measures volatility exposure. We use all $T=8742$ trading days in a single run and impose the tail-risk target $\widehat{\CVaR}_{0.85}\leq\alpha=0.01$.
$L_t$ is both convex and increasing, with $L_t(0) = 0$, so every OCE algorithm applies. 
Besides \RUCC{}, we include the safety-only baseline \FixedLambda{}, which holds the largest constant equity share whose empirical CVaR over the first 1000 days meets the target.

\textbf{Results.}\quad
All three of our decision-aware methods satisfy the CVaR target while achieving lower decision cost than \RUCC{} (\Cref{fig:exp-portfolio}).
\RUCC{} drives its risk toward the target, whereas \FixedLambda{} calibrates to $\hat\lambda=1$ during the relatively calm early 1990s and fails to adapt to changing market conditions, ending with roughly twice the target risk and the highest decision cost.
As in manufacturing, \CostOGD{} achieves a decision cost comparable to our methods and satisfies the CVaR target without controlling safety risk.
\Cref{fig:exp-portfolio} also compares the OCE variants of \BufOGD{} and \AnyCOCO{} with their base algorithms using the same hyperparameters. Both OCE variants achieve lower decision cost and empirical CVaR, with larger improvements for \AnyCOCO{}.

\section{Discussion and Conclusion}
\label{sec:conclusion}

In this work, we started with the observation that safety-only controllers can incur linear decision regret. This motivated our development of a decision-aware framework for online CRC that achieves long-run risk control with sublinear decision regret. For convex, Lipschitz safety losses, we extend existing COCO guarantees to mistake-budget comparators; for scalar monotone safety losses, we establish the first such sublinear decision regret guarantees, including for discontinuous losses. We further extend our results to zero safety gap and OCE risk measures under additional assumptions. Across manufacturing, fraud detection, and portfolio allocation experiments, our methods reduce decision cost compared to existing controllers while meeting the risk targets.

We conclude by suggesting two directions for future work. First, we have assumed adversarial decision costs and safety losses. However, in practice, we may have access to some predictions of future costs and losses. Incorporating such predictions through a so-called ``optimistic'' learning-augmented framework \citep{lekeufack_optimistic_2025,sarkar_optimal_2026} may allow us to achieve even lower decision costs in practice. Second, building on our static decision regret bounds, a natural next step is to establish dynamic decision regret bounds for online CRC against a comparator that can change over time. We believe that the rich connection between online CRC and COCO algorithms will lead to fruitful future progress in these directions.
\par

\bibliographystyle{plainnat-nourl}
\bibliography{refs}

\clearpage
\appendix
\crefalias{section}{appendix}
\crefalias{subsection}{appendix}
\section{Experimental Details}
\label{app:experiments}

This appendix provides additional details and descriptions of the algorithms and environments presented in \Cref{sec:experiments}. \Cref{tab:main-figure-values} presents the numerical values corresponding to \Cref{fig:exp-results}. All experiments were run on a single 10 CPU-core laptop.

\subsection{Common conventions}
\label{app:exp-common}

\paragraph{\AnyCOCO{}.}
We run \Cref{alg:anytime-coco-conformal}. We set $D = \diam(\Lambda)$ in the scalar environments and fix $D=10$ in the fraud detection experiments. To account for differences in scale, we adjust two optimization parameters per environment: a constant multiplier of the rate sequence $\mu_t$ (the rate multiplier) and the initial value of the AdaGrad accumulator $\sum_{\tau\leq t}\norm{\hat{s}_\tau}^2$. (\Cref{thm:convex-convex-sublinear-conformal,thm:main-convex-no-violation} are stated for rate multiplier $1$ and initial accumulator $0$.)

\TightAnyCOCO{} runs \AnyCOCO{} at the tightened target $\alpha-\gamma$, with the remaining settings of \AnyCOCO{}. We set its margin $\gamma$ and rate multiplier per environment (\Cref{app:exp-manufacturing,app:exp-fraud}).

\paragraph{Buffered methods.}
\BufOGD{} uses \Cref{alg:buffered-monotone-ogd-conformal}, corresponding to \Cref{alg:buffered-monotone-ogd} with zero boundary budget. \BufOGDv{} instead uses the known-horizon boundary budget $v(T)$ from \Cref{thm:monotone-scalar-violation}. We set $v(T)=\lfloor 2T^{1/4}\rfloor$ for the manufacturing mean target and $v(T)=\lfloor 2\sqrt{T}\rfloor$ for the CVaR targets. Both methods use a constant step size $\eta=c/\sqrt{T}$, with $c$ set per environment (\Cref{app:exp-manufacturing,app:exp-portfolio}), and a constant buffer. For the CVaR targets, \BufOGDv{} uses the theoretically prescribed buffer $D\sqrt{(v(T)+1)/T}$ from \Cref{thm:monotone-scalar-violation,cor:oce-buffered-monotone}.

\paragraph{OCE threshold.} All OCE algorithms, including \OCEACOCO{}, learn the threshold $\sigma_t$ with the AdaGrad-FTRL update of \Cref{alg:oce-meta} over the restricted domain $S_\gamma = S \cap [\alpha - \gamma/\beta,\alpha]$, starting at its midpoint. Here $S$ is an interval containing $L_t(\lambda)$ for every $t \in [T]$ and $\lambda \in \Lambda$; it replaces $[-B_L,B_L]$ in the definition of $S_\gamma$ in \Cref{sec:main-results:oce}, and in the shifted notation of \Cref{app:oce} the threshold domain is $S - \alpha$. In both CVaR environments $L_t(0) = 0$ for every $t \in [T]$, so \Cref{as:oce-strict-feasibility} holds with $z = 0$ and $\bar\gamma = \alpha$. We use the known-horizon margin $\gamma = \bar\gamma/\sqrt{T}$ of \Cref{lemma:oce-transfer-convex}.

\paragraph{Baselines.}
\CC{} \citep{lekeufack_conformal_2024} updates a scalar by $\lambda_{t+1} = \lambda_t + \eta(\alpha - L_t(\lambda_t))$. In the scalar environments, this scalar is the decision itself; in fraud detection, it is an interpolation weight (\Cref{app:exp-fraud}). \RUCC{} follows Algorithm~1 of \citet{chen_adversarially_2026}. It learns a Rockafellar-Uryasev threshold $c_t$ by AdaGrad-FTRL and updates $\lambda_t$ against the gap $c_t + \frac{1}{1-\beta}[L_t(\lambda_t)-c_t]_+ - \alpha$ using a constant outer step size. Neither method projects its iterate onto $\Lambda$; in the scalar environments, the played decision is obtained by clipping the iterate to $\Lambda$. While both methods ignore the decision cost $\ell_t$, \CostOGD{} ignores the safety loss $L_t$ and runs projected online gradient descent on $\ell_t$ with an AdaGrad step size.

\paragraph{Error bars in \Cref{fig:exp-results}.} The manufacturing points are means over the $N = 1000$ realizations, whose $\pm 1$ standard-error bars are smaller than the markers; the fraud-detection points are means over ten random orderings of the stream, with $\pm 1$ standard-error bars; the portfolio points come from a single run.

\paragraph{Parameter selection.}
Some optimization parameters were selected empirically through grid searches, generally selecting the value with the lowest decision cost among those meeting the risk target. These include the rate multipliers and initial AdaGrad accumulators of \AnyCOCO{} and its variants, the tightening margin of \TightAnyCOCO{} in fraud detection, and optimization parameters of the buffered methods and baselines. All other parameters are prescribed by our theorems, fixed by design, or taken from prior work or algorithm defaults. In particular, for \TightAnyCOCO{}, we use a tightening margin and rate multiplier that differ from those prescribed by \Cref{thm:main-convex-no-violation}, and assess the resulting safety gap empirically.

\begin{table}[t]
\centering
\caption{Numerical values corresponding to \Cref{fig:exp-results}.}
\label{tab:main-figure-values}
\sisetup{group-digits=false}
\begin{tabular}{@{}l l S[table-format=1.7] S[table-format=-7.5]@{}}
\toprule
Environment & Method & {Empirical risk $\hat{R}_T$} & {Cumulative decision cost $\sum_t \ell_t(\lambda_t)$} \\
\midrule
\multirow{6}{*}{\begin{tabular}{@{}l@{}}(a) Manufacturing, \\ mean ($\alpha = 0.05$)\end{tabular}}
& \BufOGD{} & 0.002459 & 0.3384 \\
& \BufOGDv{} & 0.002456 & 0.3311 \\
& \AnyCOCO{} & 0.002289 & 0.01959 \\
& \TightAnyCOCO{} & 0.001959 & 0.03463 \\
& \CC{} & 0.05149 & 95.61 \\
& \CostOGD{} & 0.002296 & 0.03153 \\
\midrule
\multirow{6}{*}{\begin{tabular}{@{}l@{}}(b) Manufacturing, \\ CVaR$_{0.95}$ ($\alpha = 0.05$)\end{tabular}}
& OCE \BufOGD{} & 0.003330 & 1.012 \\
& OCE \BufOGDv{} & 0.04212 & 5.283 \\
& \OCEACOCO{} & 0.01342 & 0.03825 \\
& \RUCC{} & 0.04989 & 26.94 \\
& \CC{} & 0.09420 & 95.85 \\
& \CostOGD{} & 0.01362 & 0.03153 \\
\midrule
\multirow{5}{*}{\begin{tabular}{@{}l@{}}(c) Fraud detection, \\ mean ($\alpha = 5 \times 10^{-4}$)\end{tabular}}
& \AnyCOCO{} & 0.0002895 & 166940 \\
& \TightAnyCOCO{} & 0.0001255 & 722421 \\
& \COCO{} & 0.0003603 & 470472 \\
& \CC{} & 0.0004894 & 1001163 \\
& \CostOGD{} & 0.03209 & 4.190 \\
\midrule
\multirow{6}{*}{\begin{tabular}{@{}l@{}}(d) Portfolio, \\ CVaR$_{0.85}$ ($\alpha = 0.01$)\end{tabular}}
& OCE \BufOGD{} & 0.004440 & -1.772 \\
& OCE \BufOGDv{} & 0.007656 & -1.453 \\
& \OCEACOCO{} & 0.006621 & -1.723 \\
& \RUCC{} & 0.009976 & -1.166 \\
& \FixedLambda{} & 0.01987 & 1.883 \\
& \CostOGD{} & 0.006222 & -1.700 \\
\bottomrule
\end{tabular}
\end{table}

\paragraph{Diagnostic figures.} In \Cref{fig:app-manufacturing,fig:app-manufacturing-oce,fig:app-fraud,fig:app-portfolio}, we plot for each environment the average decision cost $\frac{1}{t} \sum_{s \leq t} \ell_s(\lambda_s)$ and either the running average safety loss $\frac{1}{t} \sum_{s \leq t} L_s(\lambda_s)$ (mean target) or the running CVaR $\widehat{\CVaR}_\beta(L_1(\lambda_1),\dotsc,L_t(\lambda_t))$ (CVaR target), as functions of $t$. The final value of each such curve is the horizontal coordinate of the corresponding point in the main-text figure. The running CVaR is drawn from $t = \lceil 10/(1-\beta) \rceil$ on, so that its tail contains at least ten rounds. For scalar decisions we also show the played $\lambda_t$.

\subsection{Adaptive manufacturing}
\label{app:exp-manufacturing}

This synthetic experiment simulates a production line where an operator sets a production intensity (e.g., a conveyor speed or press cycle rate) at the start of every shift. Running the line faster raises throughput but also the rate at which units come out defective; running it slower protects quality but leaves orders unfilled. The two considerations pulling on this dial change from shift to shift, and not necessarily in a correlated way: demand fluctuates with incoming orders and inventory levels, while the line's tolerance for speed drifts with tool wear, the quality of the current material batch, and how recently the line was serviced. The speed that is simultaneously demand-appropriate and quality-safe is therefore a moving target rather than a constant that can be identified once from historical data.

\paragraph{Environment.} The decision is $\lambda_t \in \Lambda = [0,\lambda_{\max}]$, with decision cost $\ell_t(\lambda) = (\lambda - r_t)^2$ and safety loss $L_t(\lambda) = (\lambda/\lambda_{\max})^{p_t}$. For every $p_t \geq 1$, $L_t$ is convex, increasing, $(p_{\max}/\lambda_{\max})$-Lipschitz, takes values in $[0,1]$, and satisfies $L_t(0) = 0$, so $\lambda = 0$ is safe on every round. A large $p_t$ keeps $L_t(\lambda)$ near $0$ until $\lambda$ is close to $\lambda_{\max}$ (a forgiving line), while $p_t$ near $1$ makes $L_t$ rise almost linearly. Demand and condition follow independent noisy sinusoids,
\[
    r_t = \left[r_0 + A_r \sin\left(2\pi (t - 1) / P_r\right) + \zeta_t\right]_{[0,\lambda_{\max}]},
    \qquad
    p_t = \left[p_0 + A_p \sin\left(2\pi (t - 1) / P_p\right) + \nu_t\right]_{[p_{\min},p_{\max}]},
\]
where $[\cdot]_{[a,b]}$ denotes clipping to $[a,b]$ and $\zeta_t \sim \Gaussian(0,\sigma_r^2)$ and $\nu_t \sim \Gaussian(0,\sigma_p^2)$ are independent of each other and across rounds. \Cref{tab:manufacturing-env-params} lists the parameters. Demand stays near a small operating point well inside the safe region, while $p_t$ swings between a lenient and a harsh regime; the two periods differ, so harsh-condition stretches do not systematically coincide with high- or low-demand stretches. Each of the $N = 1000$ realizations is shared by all methods.

\begin{table}[t]
\centering
\caption{Manufacturing environment parameters (\Cref{app:exp-manufacturing}), shared by both targets.}
\label{tab:manufacturing-env-params}
\resizebox{\linewidth}{!}{\begin{tabular}{@{}lccccccccccccc@{}}
\toprule
Parameter & $T$ & $\lambda_{\max}$ & $\alpha$ & $r_0$ & $A_r$ & $\sigma_r$ & $P_r$ & $p_0$ & $A_p$ & $\sigma_p$ & $P_p$ & $p_{\min}$ & $p_{\max}$ \\
\midrule
Value & $2000$ & $1$ & $0.05$ & $0.02$ & $0.01$ & $0.002$ & $400$ & $2.0$ & $0.8$ & $0.05$ & $500$ & $1$ & $3$ \\
\bottomrule
\end{tabular}}
\end{table}

\paragraph{Baselines.} \CC{} uses $\eta = 0.1$ and $\lambda_1$ drawn uniformly from $[0,1]$. \RUCC{} (CVaR target only) starts at $\lambda_1 = 0.1$ and uses outer step size $0.15$. \CostOGD{} starts at $\lambda_1 = 0.1$ and uses the AdaGrad step size $\eta_t = 0.25/\sqrt{2\sum_{s \leq t} \ell_s'(\lambda_s)^2}$, with the sum initialized at $10^{-3}$.

\paragraph{Hyperparameters.} \Cref{tab:manufacturing-hparams} lists the settings; the step-size multiplier $c$ of our methods differs between the two targets. Under the mean target, the buffer $T^{-1/2}$ of \BufOGD{} is the balanced buffer $D/\sqrt{T}$ of \Cref{thm:main-scalar-violation} with $v \equiv 0$ (here $D = \lambda_{\max} = 1$), and \BufOGDv{} uses the same buffer. \AnyCOCO{} uses the rate multiplier $1$ of Algorithm~2 of \citet{sarkar_optimal_2026} under the mean target and the multiplier $100$ under the CVaR target, with initial accumulator $0.1$ and $0.01$, respectively. \AnyCOCO{} starts at $\lambda_1 = 0.1$; the buffered methods draw $\lambda_1$ uniformly from $[0,a_1]$. Under the mean target, \TightAnyCOCO{} uses the margin $\gamma = 0.04$, so that its target is $\alpha - \gamma = 0.01$, and the rate multiplier $100$. The CVaR threshold uses $S = [0,1]$ and $\gamma = \alpha/\sqrt{T} \approx 1.12 \times 10^{-3}$, so $S_\gamma \approx [0.0488,0.05]$ and $\sigma_1 \approx 0.0494$.

\begin{table}[t]
\centering
\caption{Manufacturing experiment hyperparameters, $T = 2000$. Here $v(T)$ is the boundary budget of \BufOGDv{}, and $\gamma$ is the margin of \TightAnyCOCO{}, which is run only under the mean target.}
\label{tab:manufacturing-hparams}
\begin{tabular}{@{}lll@{}}
\toprule
Method & Mean target & CVaR$_{0.95}$ target \\
\midrule
\BufOGD{} & $\eta = 16/\sqrt{T}$, buffer $T^{-1/2}$ & $\eta = 0.5/\sqrt{T}$, buffer $T^{-1/4}$ \\
\BufOGDv{} & as \BufOGD{}, $v(T) = \lfloor 2T^{1/4} \rfloor = 13$ & $\eta = 0.5/\sqrt{T}$, $v(T) = \lfloor 2\sqrt{T} \rfloor = 89$, buffer $0.212$ \\
\AnyCOCO{} & multiplier $1$, accumulator $0.1$ & multiplier $100$, accumulator $0.01$ \\
\begin{tabular}[t]{@{}l@{}}\textsf{Tightened} \\ \AnyCOCO{}\end{tabular} & $\gamma = 0.04$, multiplier $100$ & --- \\
\bottomrule
\end{tabular}
\end{table}

\begin{figure}[t]
\centering
\includegraphics[width=\textwidth]{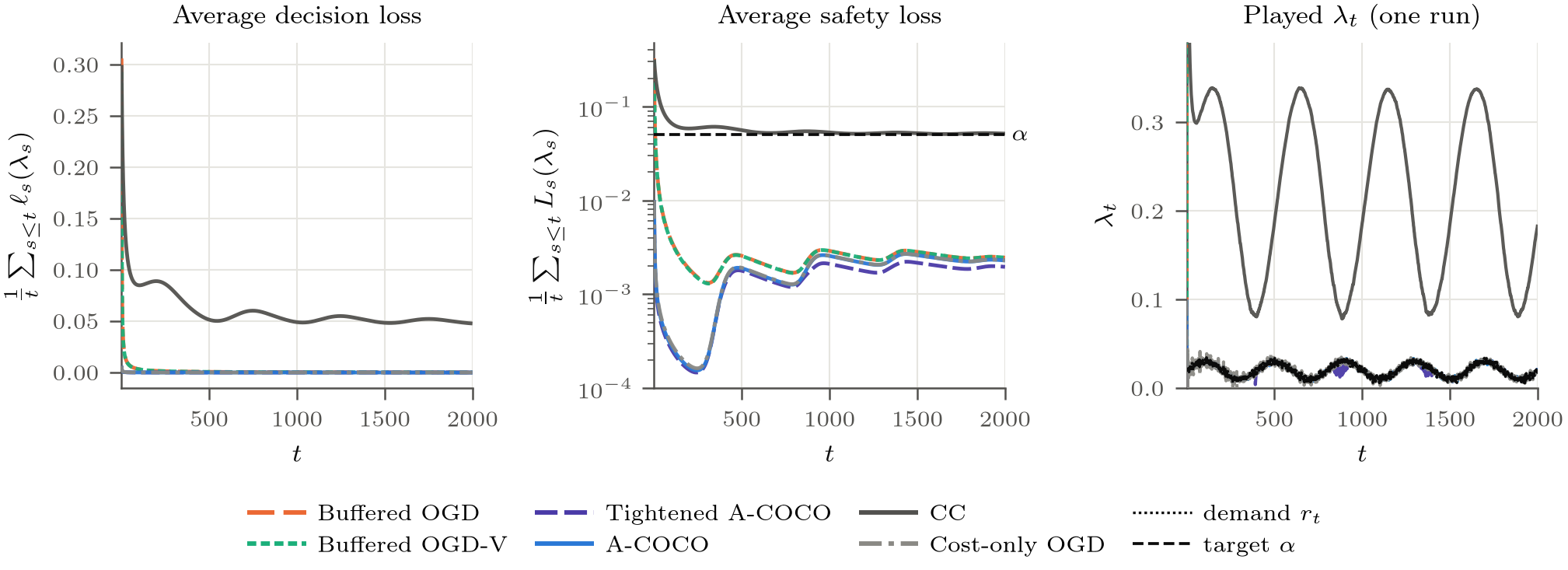}
\caption{Manufacturing, mean target ($\alpha = 0.05$). Left: average decision cost $\frac{1}{t} \sum_{s \leq t} \ell_s(\lambda_s)$. Middle: average safety loss $\frac{1}{t} \sum_{s \leq t} L_s(\lambda_s)$, with the target $\alpha$ dashed. Both are averaged over the $N = 1000$ realizations, and the middle panel is drawn on a logarithmic scale. Right: played $\lambda_t$ in one realization, with the demand $r_t$ dotted.}
\label{fig:app-manufacturing}
\end{figure}

\begin{figure}[t]
\centering
\includegraphics[width=\textwidth]{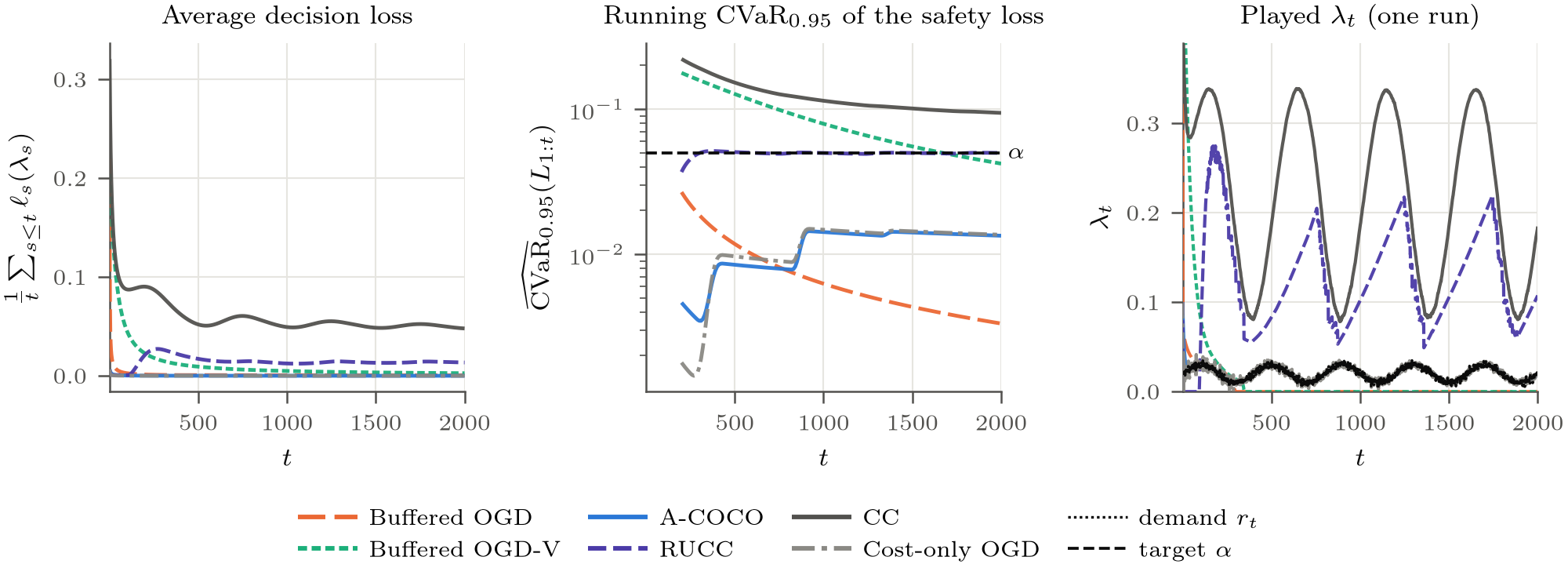}
\caption{Manufacturing, CVaR target ($\beta = 0.95$, $\alpha = 0.05$). As in \Cref{fig:app-manufacturing}, except that the middle panel shows the running CVaR $\widehat{\CVaR}_{0.95}(L_1(\lambda_1),\dotsc,L_t(\lambda_t))$ of the first $t$ rounds (from $t = 200$), averaged over the $N = 1000$ realizations. Algorithm names refer to the OCE versions.}
\label{fig:app-manufacturing-oce}
\end{figure}

\paragraph{Diagnostics.} \Cref{fig:app-manufacturing,fig:app-manufacturing-oce} show the per-round behavior behind \Cref{fig:exp-manufacturing,fig:exp-manufacturing-oce}. Under the mean target, \CC{}'s average safety loss converges to $\alpha$ while its $\lambda_t$ oscillates with the condition $p_t$ between roughly $0.08$ and $0.34$, far above the demand $r_t \approx 0.02$. The decision-aware methods move toward $r_t$ and track it. The average safety loss of \TightAnyCOCO{} stays below that of \AnyCOCO{} after the first round (final values $0.00196$ and $0.00229$). \CostOGD{} also tracks $r_t$, and its average safety loss stays below $\alpha$ and close to that of \AnyCOCO{} (final values $0.00230$ and $0.00229$).

Under the CVaR target, OCE \BufOGDv{} spends its boundary budget early: its boundary remains at $\lambda_{\max}$ for the first $v(T)+1=90$ rounds, during which $\lambda_t$ is driven by the decision-loss gradient. Consequently, its running CVaR initially exceeds $\alpha$ but decreases below the target by $t=T$. In contrast, \RUCC{} exhibits repeated increases and decreases in $\lambda_t$, reflecting its response to the accumulated safety loss. The running CVaR of \CostOGD{} stays below $\alpha$ and ends close to that of \OCEACOCO{} ($0.0136$ and $0.0134$).

\subsection{Credit-card fraud detection}
\label{app:exp-fraud}

\paragraph{Data and frozen features.} We use the credit card fraud dataset collected by Worldline and the Machine Learning Group of the Universit\'e Libre de Bruxelles, which consists of anonymized transactions made by European cardholders over two days in September 2013 \citep{pozzolo_calibrating_2015,pozzolo_learned_2014,pozzolo_credit_2018,pozzolo_adaptive_2015,carcillo_scarff_2018,carcillo_streaming_2018,lebichot_deep-learning_2019,carcillo_combining_2021,leborgne_reproducible_2022,lebichot_incremental_2021}. We obtain the dataset from Kaggle\footnote{\url{https://www.kaggle.com/datasets/mlg-ulb/creditcardfraud}} under a Database Contents License (DbCL) v1.0.

The dataset contains $284{,}807$ transactions with $30$ numerical features and $492$ frauds; we drop the time stamp and use the other $29$ features. We use 10 random seeds to draw different permutations of the transactions. The first $20\%$ of the permuted stream ($56{,}961$ transactions, containing between $88$ and $109$ fraudulent transactions) is used only to fit the feature standardization and to train a $29$-$10$-$1$ network with sigmoid activations (Adam optimizer \citep{kingma_adam_2015}, 10 epochs, batch size 256, learning rate $3 \times 10^{-3}$, set manually. 
The remaining $T = 227{,}846$ transactions (containing between $383$ and $404$ fraudulent transactions) form the online stream. The hidden layer $\varphi$ is frozen, and the online decision is the final layer $\lambda_t \in \R^{11}$, initialized at a point $\lambda_1$ drawn uniformly from $[0,1]^{11}$ and shared by all methods. Since $a_t(\lambda) = \langle \lambda, (\varphi(z_t),1) \rangle$ is affine in $\lambda$, both losses of \Cref{sec:exp-fraud} are convex, and since $\varphi(z_t) \in (0,1)^{10}$ their gradients are bounded by $\sqrt{11}$. The decision $\lambda_\safe := (0,\dotsc,0,\log(p/(1-p)))$ with $p = e^{-\alpha}$ scores $e^{-\alpha}$ on every transaction, so $L_t(\lambda_\safe) \leq \alpha$ for all $t$ and $\Lambda_\safe \neq \emptyset$.

\paragraph{\COCO{} and \AnyCOCO{}.}
Both methods project onto $\Lambda$, the ball of radius $100$. \COCO{} uses rate $1.306$ and the AdaGrad step size
$\eta_t = 10/\sqrt{2\sum_{s \leq t}\norm{h_s}^2}$,
with the sum initialized at $10^{-3}$, where $h_s$ is the direction of its primal step. The radius, the numerator $10$, the initialization, the loss scaling, and the queue update follow the code accompanying \citet{sinha_optimal_2024}.
\AnyCOCO{} uses its own AdaGrad step size, with rate multiplier $3.781\times10^4$ and initial accumulator $0$. \TightAnyCOCO{} uses the same settings with margin $\gamma=2\times10^{-4}=0.4\alpha$ and rate multiplier $6.057\times10^4$.

\paragraph{\CC{}.} The \CC{} algorithm controls a scalar, so to apply \CC{} to this experiment with vector-valued $\lambda \in \R^{11}$, we instead let \CC{} play a decision $\lambda_t = c_t \lambda_1 + (1 - c_t) \lambda_\safe$ that interpolates between the random initialization $\lambda_1$ and the known safe decision $\lambda_\safe$. We use a \CC{}-style update rule to set $c_t$ on each round:
\[
    c_t := \mathrm{clip}(w_t, 0, 1),\qquad
    w_{t+1} = w_t + \eta(\alpha - L_t(\lambda_t)),
\]
where $\mathrm{clip}(w_t, 0,1)$ clips $w_t$ to the interval $[0,1]$. We use step size $\eta = 0.185$.

The initial decision $\lambda_1$ is the random initialization shared by all methods. The decision $\lambda_1$ alone violates the target (its average safety loss, averaged over the ten orderings, is $7.5 \times 10^{-4}$), so \CC{} has to move toward $\lambda_\safe$. With $w_1 = 0.5$, \CC{} starts halfway between $\lambda_1$ and $\lambda_\safe$.

\begin{figure}[t]
\centering
\includegraphics[width=0.6\textwidth]{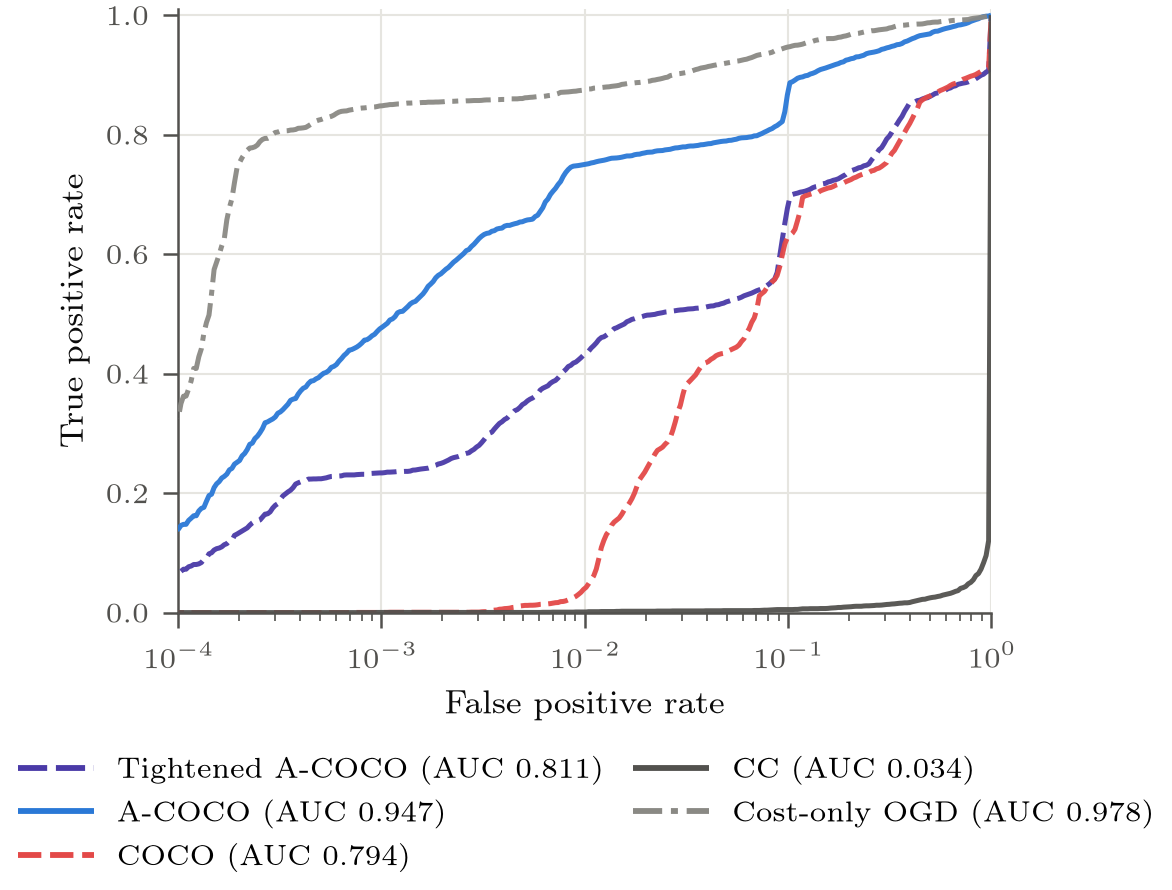}
\caption{ROC curves for the fraud detection experiment. We report each method's true-positive rate averaged over 10 seeds at each false-positive rate. Reported AUCs are averages over the 10 seeds.}
\label{fig:app-fraud-roc}
\end{figure}

\paragraph{Classification metrics.}
To further understand the classification behavior of each algorithm, we report additional metrics in \Cref{tab:fraud-metrics}.
For each transaction, we use the fraud prediction score $1/(1+e^{-a_t(\lambda_t)})$, computed before the update at round $t$.
We flag a transaction if its score is at least $1/2$, or equivalently, if $a_t(\lambda_t) \geq 0$. For each seed, we compute the false-positive rate (fraction of legitimate transactions flagged), true-positive rate (fraction of frauds flagged), and area under the ROC curve (AUC) over the full online stream.
\TightAnyCOCO{} flags more legitimate transactions than \AnyCOCO{}, consistent with its higher decision cost. 
\CC{} flags every transaction, yet assigns lower fraud prediction scores to most fraudulent transactions than to legitimate ones (AUC $0.034$), nearly reversing the desired ranking.
This is consistent with the nonnegative coefficients of $\lambda_1$ and the fact that every coordinate of $\varphi(z_t)$ is, on average, smaller for fraudulent than for legitimate transactions. \Cref{fig:app-fraud-roc} shows the corresponding ROC curves.
Despite its high AUC ($0.978$), \CostOGD{} flags almost no transactions and detects no frauds. Its low decision cost thus comes at the expense of safety.

\begin{table}[t]
\centering
\caption{Fraud detection results averaged over ten seeds (standard errors in parentheses).}
\label{tab:fraud-metrics}
\setlength{\tabcolsep}{3pt}
\sisetup{uncertainty-mode=full, uncertainty-separator={\,}, group-digits=false, retain-zero-uncertainty, table-format=1.3(3)}
\begin{tabular}{@{}l
  S[table-format=7.3(6)]
  S[table-format=3.2(3)]
  *{3}{S}@{}}
\toprule
Method & {$\sum_t \ell_t(\lambda_t)$} & {$\frac{1}{T} \sum_t L_t(\lambda_t)$ ($\times 10^{-4}$)} & {FPR} & {TPR} & {AUC} \\
\midrule
\AnyCOCO{} & 166940(39631) & 2.90(0.42) & 0.282(0.067) & 0.934(0.008) & 0.947(0.009) \\
\TightAnyCOCO{} & 722421(242703) & 1.25(0.32) & 0.695(0.093) & 0.974(0.008) & 0.811(0.091) \\
\COCO{} & 470472(184087) & 3.60(0.54) & 0.355(0.109) & 0.918(0.013) & 0.794(0.087) \\
\CC{} & 1001163(61838) & 4.89(0.01) & 1.000(0.000) & 1.000(0.000) & 0.034(0.006) \\
\CostOGD{} & 4.190(0.340) & 320.91(6.24) & 0.000(0.000) & 0.000(0.000) & 0.978(0.002) \\
\bottomrule
\end{tabular}
\end{table}

\begin{figure}[t]
\centering
\includegraphics[width=0.72\textwidth]{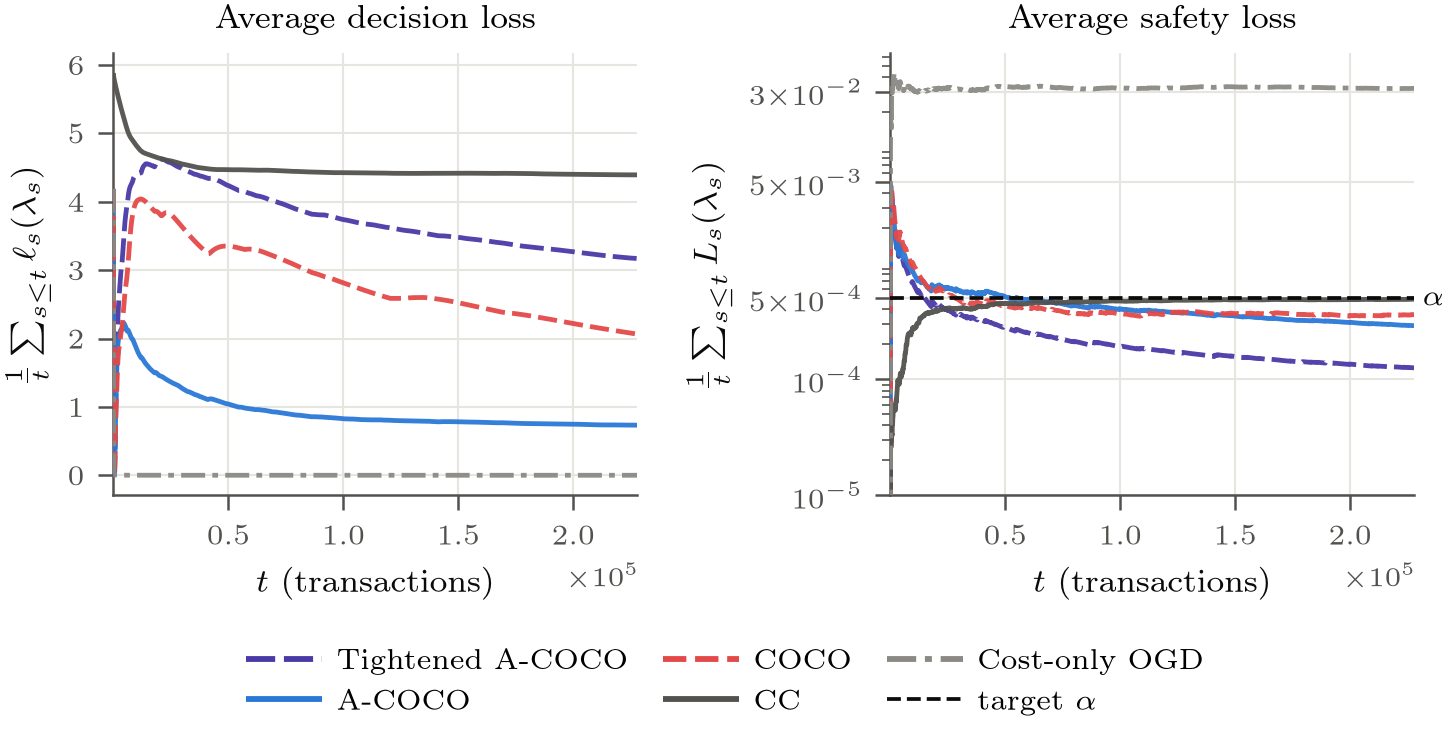}
\caption{Fraud detection, mean target ($\alpha = 5 \times 10^{-4}$). Left: average decision cost $\frac{1}{t} \sum_{s \leq t} \ell_s$. Right: average safety loss $\frac{1}{t} \sum_{s \leq t} L_s$, with the target $\alpha$ dashed. Curves are means over ten seeds, recorded every $100$ rounds; the right panel is drawn on a logarithmic scale.}
\label{fig:app-fraud}
\end{figure}

\paragraph{Diagnostics.} \Cref{fig:app-fraud} shows the per-round averages. The decision-aware methods start above $\alpha$ in average safety loss and settle below it, while \CC{}, which starts at $c_1 = w_1 = 0.5$, approaches $\alpha$ from below. Among the decision-aware methods, \TightAnyCOCO{} falls below $\alpha$ earliest and ends with the lowest average safety loss, at a higher average decision cost than \AnyCOCO{} and \COCO{}. 
\CostOGD{} keeps its average decision cost near $0$, and its average safety loss settles near $0.03$, about $64\alpha$.

\subsection{Portfolio allocation}
\label{app:exp-portfolio}

\paragraph{Data.} The equity return $r_t^{\mathrm{eq}}$ is the daily log return of the S\&P~500 total-return index (dividends reinvested; ticker \texttt{\textasciicircum SP500TR}, \citealp{yahoo_sp500tr}), downloaded from Yahoo Finance, under Yahoo's Developer API Terms of Use.\footnote{\url{https://legal.yahoo.com/us/en/yahoo/terms/product-atos/apiforydn/index.html}} We compute the safe-asset return $r^\mathrm{rf}$ from the 10-year constant-maturity Treasury yield $y_t$ (FRED series DGS10, \citealp{fred_dgs10}) by the fixed-duration approximation $r_t^{\mathrm{rf}} \approx y_{t-1}/252 - 7.5\,(y_t - y_{t-1})$, i.e., one day of carry plus the first-order price response of a bond with duration $7.5$ years. The two series are computed on their own trading calendars and then restricted to common dates. The evaluation window is 1991-01-01 to 2025-12-31 ($T = 8742$). We note that US Treasury yield data is in the public domain.

\paragraph{Environment.}
The environment is adapted from the portfolio experiment of \citet{chen_adversarially_2026}. We retain their CVaR level $\beta=0.85$, target $\alpha=0.01$, and outer step size for \RUCC{}, while using our own decision and safety losses.
The decision cost and safety loss are those of \Cref{sec:exp-portfolio}, with $\hat\sigma_t$ the standard deviation of the equity returns on the $\min\{t - 1,20\}$ days of the evaluation window preceding day $t$ ($\hat\sigma_t = 0$ for $t \leq 2$). The quadratic term gives the cumulative decision cost an interior minimizer over constant shares (the share $0.17$ below). The threshold domain is $S = [-0.5,0.5]$, and $\gamma = \alpha/\sqrt{T} \approx 1.07 \times 10^{-4}$ gives $S_\gamma \approx [0.00987,0.01]$.

\paragraph{Hyperparameters.} Our methods use the multiplier $c = 1$, so that $\eta = 1/\sqrt{T}$, and the buffer of \BufOGD{} is $T^{-1/4} \approx 0.103$; \BufOGDv{} uses $v(T) = \lfloor 2\sqrt{T} \rfloor = 186$ and the buffer $\sqrt{(v(T)+1)/T} \approx 0.146$. Every online method, \RUCC{} included, starts at $\lambda_1 = 0.5$, and the threshold of every OCE algorithm starts at the midpoint of $S_\gamma$. \RUCC{} uses the outer step size $0.05$ of \citet{chen_adversarially_2026}. \CostOGD{} uses the same AdaGrad step size as in manufacturing (\Cref{app:exp-manufacturing}), $\eta_t = 0.25/\sqrt{2\sum_{s \leq t} \ell_s'(\lambda_s)^2}$ with the sum initialized at $10^{-3}$. \AnyCOCO{} uses rate multiplier $30$ and initial accumulator $0.1$; its Lipschitz constants $G_\ell$ and $G_L$ are taken as maxima over the evaluation window and hence are computed in hindsight. \FixedLambda{} scans a grid of $1001$ values of $\lambda$ and picks the largest whose CVaR over the first $1000$ days meets the target; its calibration days are part of the evaluation window.

\begin{figure}[!tb]
\centering
\includegraphics[width=\textwidth]{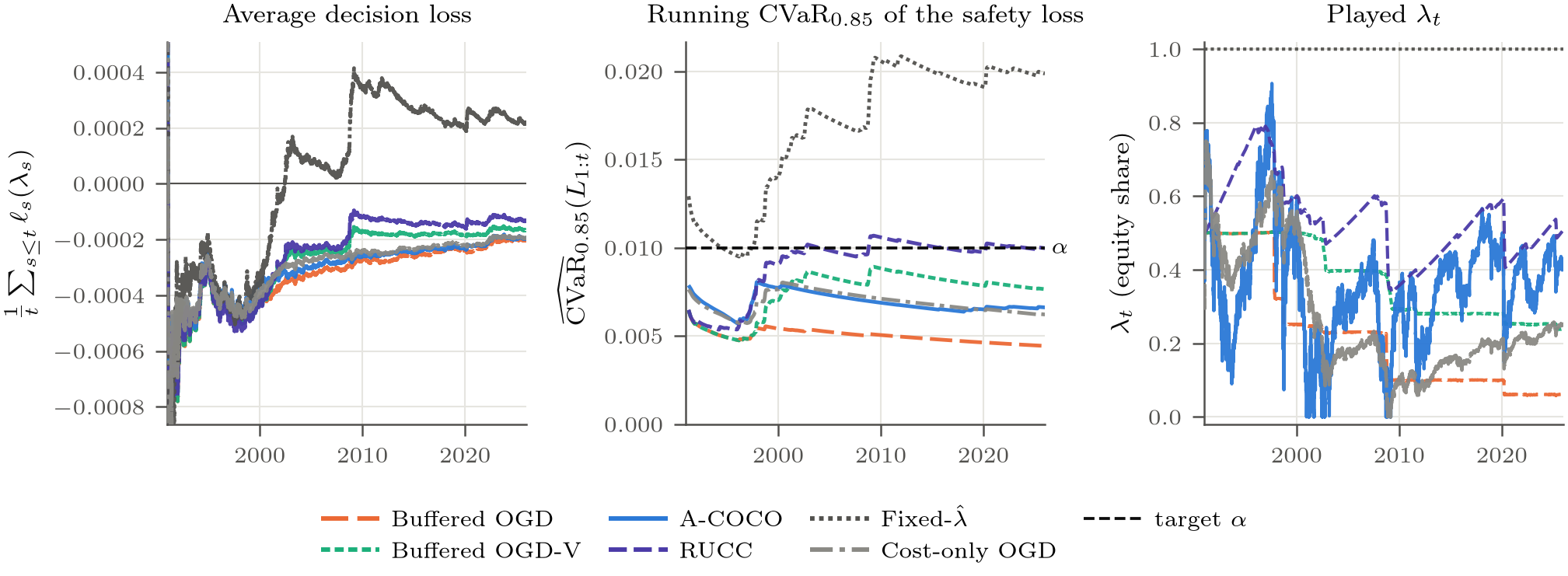}
\caption{Portfolio allocation, CVaR target ($\beta = 0.85$, $\alpha = 0.01$), single run on 1991--2025. Left: average decision cost $\frac{1}{t} \sum_{s \leq t} \ell_s(\lambda_s)$ (the vertical range excludes the first trading year). Middle: running CVaR $\widehat{\CVaR}_{0.85}(L_1(\lambda_1),\dotsc,L_t(\lambda_t))$ of the volatility budget, with the target $\alpha$ dashed. Right: played equity share $\lambda_t$. Algorithm names refer to the OCE counterparts.}
\label{fig:app-portfolio}
\end{figure}

\paragraph{Diagnostics.}
\Cref{fig:app-portfolio} shows the per-round behavior. \BufOGD{} lowers its equity share during the 1997–1998, 2008, and 2020 volatility spikes. \RUCC{}’s running CVaR exceeds $\alpha$ during parts of 2002–2025 before ending at $0.00998$. \FixedLambda{} (at $\hat\lambda=1$) exceeds $\alpha$ from mid-1997 to the end of the window. The running CVaR of \CostOGD{} stays below $\alpha$ throughout and ends at $0.0062$.
Over 1991--2025, the average equity shares of \BufOGD{}, \BufOGDv{}, \AnyCOCO{}, \RUCC{}, and \CostOGD{} are $0.22$, $0.37$, $0.36$, $0.54$, and $0.27$, respectively, compared with the decision-cost-minimizing constant share of $0.17$ in hindsight.

\clearpage

\section{Related Works}
\label{app:related-works}

In this appendix, we give a more comprehensive discussion of related works across the online conformal risk control and constrained online convex optimization literature that our work draws from.

\subsection{Related works on online conformal risk control}

\paragraph{Conformal prediction.}
Classical conformal prediction (CP) provides finite-sample predictive ``validity'' under the assumption that the data used for calibration and the test data point are exchangeable. The guarantees are typically stated as marginal coverage of prediction sets \citep{vovk2005,lei2018distribution,angelopoulos_cpgentleintro_2023}. Extensions of CP have considered non-exchangeable settings featuring distribution shifts by leveraging importance weighting to account for covariate shift \citep{tibshirani_conformal_2019}, feedback covariate shift \citep{fannjiang_conformal_2022}, or label shift \citep{podkopaev_distribution-free_2021}. These weighted CP methods for addressing distribution shift assume knowledge of or estimates of the data shift to proactively adjust inference and thereby achieve coverage guarantees that hold at inference time. In contrast, our present work considers the adversarial online setting where such shifts are neither known nor reliably estimated.

\paragraph{Conformal risk control.}
Conformal risk control generalizes standard conformal prediction to control a broader family of safety losses beyond miscoverage. While originally proposed for controlling the expected loss of monotone loss functions \citep{bates_distribution-free_2021,angelopoulos_crc_2023,blot_automatically_2025}, later extensions allowed for controlling other risk functionals including optimized certainty equivalents and CVaR-like objectives of monotone losses \citep{yeh_conformal_2025}, or even non-monotone losses \citep{angelopoulos_conformal_2026}. These generalizations beyond standard conformal prediction are particularly useful for decision-making settings in which one desires to control the risk of a task-specific safety loss, rather than prediction-set coverage alone. However, as in the standard conformal prediction setting, conformal risk control methods generally assume data exchangeability and therefore do not provide guarantees under the online, adversarial data regime.

\paragraph{Online conformal prediction.}
Recent online (also called ``adaptive'') CP methods address distribution shift and temporal nonstationarity through adaptive recalibration while retaining long-run coverage guarantees \citep{gibbs_adaptive_2021,gibbs_conformal_2024,bhatnagar_improved_2023}. Unlike weighted CP methods for addressing known or estimated distribution shifts, online CP methods give long-run coverage guarantees that hold for adversarial shifts.

A few recent online CP methods have paired long-run coverage guarantees with a guarantee on prediction-set \emph{efficiency}. \citet{srinivas_online_2026} specifically considers the 1-dimensional contiguous interval prediction problem and develops an algorithm that minimizes average interval length relative to the best fixed covering interval in hindsight, subject to a validity guarantee. The algorithm achieves a competitive ratio bound, but this is not readily translated into the regret bounds that we consider in our work. The result also does not apply to multi-dimensional prediction sets or the more general decision costs and safety losses that we study in our work. \cite{vaze_simultaneous_2026} designs an online conformal prediction algorithm with long-run coverage guarantees, along with dynamic regret bounds specifically for monotone, Lipschitz objectives that are anti-correlated with the miscoverage loss. In contrast, we study more general monotone or convex safety losses beyond the 0-1 coverage loss, and we provide static regret guarantees against convex decision costs, regardless of any positive or negative correlation between the decision cost and safety loss.

\paragraph{Online optimization for online conformal prediction.}
Several recent works have explored connections between online convex optimization (OCO) and online CP. \cite{areces_online_2025} leverage OCO algorithms to adapt to prediction errors online to achieve simultaneous coverage guarantees on both adversarial and stochastic data distributions. \cite{ramalingam_relationship_2025} and \cite{angelopoulos_gradient_2025} use OCO algorithms to develop multi-valid groupwise conditional coverage. \cite{rivera_online_2026} leverage OCO algorithms to produce a family of prediction sets corresponding to different coverage levels that are nested and valid simultaneously. \cite{liu_online_2026} show that linearized regret bounds against a pinball safety loss are readily translated into coverage guarantees. However, these works only consider the online CP setting, not the more general risk control setting involving safety losses beyond miscoverage. More importantly, they only leverage OCO results to improve their safety (coverage) guarantees, without considering decision costs. They do not establish any bounds on decision regret.

\paragraph{Online conformal risk control.}
\cite{feldman_achieving_2023} and \cite{zecchin_localized_2024} generalized online conformal prediction to the risk control setting, but focused specifically on algorithms that produce prediction sets. Later works \citep{angelopoulos_conformalpid_2023,lekeufack_conformal_2024,binucci_conformal_2025} further generalized the setting to algorithms that produce decisions, instead of merely prediction sets. Recently, \cite{chen_adversarially_2026} extended the result from \cite{lekeufack_conformal_2024} to control the empirical conditional value-at-risk (CVaR) of safety losses. While these methods establish long-run safety guarantees, they do not consider decision costs or decision regret. As we show in \Cref{ex:linear-regret}, these methods can have linear decision regret, whereas we obtain sublinear regret bounds. Furthermore, while their safety guarantees apply to monotone safety losses, they do not apply to general convex safety losses that we study in \Cref{sec:main-results:convex}. They also only establish results for expected value $\E$ or CVaR risk measures, whereas our algorithms provide bounds for all optimized certainty equivalent (OCE) risk measures, which include $\E$ and CVaR as special cases.

\subsection{Related works on constrained online convex optimization}

\paragraph{Online convex optimization.}
Online convex optimization (OCO) is a sequential decision-making framework for minimizing costs against a sequence of convex objectives \citep{zinkevich_online_2003,shalev-shwartz_online_2012,hazan_introduction_2022}. In its vanilla setting, OCO assumes that all decisions must come from a fixed, known convex constraint set $\Kcal = \{x \mid g(x) \leq 0\}$ defined by a convex safety function $g$, in which case the standard projected online gradient descent algorithm achieves the optimal $O(\sqrt{T})$ regret bound \citep{zinkevich_online_2003,hazan_introduction_2022}.

\paragraph{Online convex optimization with long-term constraints.}
Introduced by \cite{mahdavi_trading_2012}, OCO with long-term constraints considers an easier problem than vanilla OCO. Instead of requiring the learner to pick a decision within the constraint set $\Kcal$ on every round, \cite{mahdavi_trading_2012} allows the learner to pick decisions $x_t$ that approximately satisfy the constraint on average. Specifically, the ``long-term constraint'' is a sublinear cumulative safety loss, $\CSL_T := \sum_t g(x_t) = o(T)$, so that the average per-round safety loss approaches 0 in the long-run. This problem formulation is motivated by settings where projecting each decision into $\Kcal$ on every round may be computationally challenging, whereas \cite{mahdavi_trading_2012} showed that a primal-dual online algorithm that avoids the per-round projection step can still satisfy the long-term constraint with $O(T^{3/4})$ cumulative safety loss and $O(\sqrt{T})$ regret. A series of works \citep{jenatton2016adaptive,yuan_online_2018,yu_low_2020,guo_online_2022} subsequently developed improved algorithms and analyses. Notably, \cite{guo_online_2022} achieves an $O(1)$ bound on cumulative constraint violation, $\CCV_T := \sum_t [g(x_t)]_+$, an even stricter safety objective than $\CSL_T$, while still achieving $O(\sqrt{T})$ regret.

\paragraph{Constrained online convex optimization.}
We refer to constrained online convex optimization (COCO) as the OCO problem where the learner aims to also satisfy a sequence of convex constraint functions, but each constraint function is only revealed after the learner has already committed to a decision on that round. This setting is different from OCO with long-term constraints, in which there is a finite number of fixed constraint functions known to the learner from the very start. The general COCO problem setting considers potentially adversarial time-varying constraints and thus includes OCO with long-term constraints as a special case.

The original study of COCO is generally attributed to \cite{mannor_online_2009}, who established a fundamental impossibility result in the context of two-player infinite-horizon stochastic games: it is impossible to simultaneously achieve sublinear bounds for both regret and cumulative safety loss against the best fixed offline action that satisfies the long-term constraint over the entire horizon. Subsequent work therefore considered a weaker comparator (as defined by $\Lambda_\safe$ or $\Kcal_\safe$ in this work) that satisfies the constraints at every round. \cite{sun_safety-aware_2017} presented a generalization of the primal-dual online algorithm from \citet{mahdavi_trading_2012}, achieving the same $O(\sqrt{T})$ and $O(T^{3/4})$ cumulative safety loss bounds while allowing for time-varying, adversarial safety losses. A series of works \citep{guo_online_2022,sinha_optimal_2024,yi_distributed_2025,sarkar_optimal_2026} have subsequently developed improved algorithms and analyses. Notably, \cite{sarkar_optimal_2026} achieves $O(\sqrt{T})$ regret and an $\tilde{O}(\sqrt{T})$ bound on cumulative constraint violation. Most recently, \cite{sarkar_geometric_2026} achieves an even stronger $O(\sqrt{T})$ bound on cumulative constraint violation, but at the cost of requiring a (potentially increasingly expensive) projection operation on every round.

In this work, we thus adopt \cite{sarkar_optimal_2026}'s algorithm as our starting point, which we then adapt to the online CRC setting. To the best of our knowledge, we are also the first to adapt \cite{mahdavi_trading_2012}'s zero cumulative safety loss guarantee to the adversarial time-varying constraints setting.

Finally, we mention that \cite{liakopoulos_cautious_2019} also introduce a stronger comparator than the always-safe comparator $\Kcal_\safe$ commonly used in the COCO literature. Specifically, \cite{liakopoulos_cautious_2019} consider a comparator $\Kcal_K$ that satisfies zero cumulative safety loss on any contiguous window of $K$ rounds, with $K < T$. There are two key differences between our results and those of \cite{liakopoulos_cautious_2019}. First, the main difference between $\Kcal_K$ and the comparator $\Kcal_\safe^v$ we use in this work is that we allow the comparator to make up to $v(T)$ mistakes, without restricting the magnitudes of those violations. Second, whereas the cumulative safety loss bound in \cite{liakopoulos_cautious_2019} worsens with larger $K$, our cumulative safety loss bound for convex safety losses (\Cref{thm:anytime-coco-oco}) is independent of $v$.

\subsection{Generalization of existing online CRC guarantees}
\label{app:existing-crc-guarantee}

As mentioned in \Cref{sec:background:crc-too-strict}, several existing online CRC algorithms come with upper and/or lower bounds on the empirical risk $\hat{R}_T$ (with $R = \E$). In this appendix, we show that these bounds come from a unifying theorem.

\begin{theorem}[existing online CRC guarantee]
\label{thm:existing-crc-guarantee}
Let $\Lambda$ be a nonempty decision set. Consider a sequence of safety loss functions $(L_t: \Lambda \to [L_{\min}, L_{\max}])_{t \in \N}$, where $L_{\min} \leq L_{\max}$. Let $\alpha \in [L_{\min}, L_{\max}]$ be a target safety level, and let $(\eta_t > 0)_{t \in \N}$ be a sequence of positive, nonincreasing step sizes. Define $s_0 := 0$ and $s_t := 1/\eta_t$ for every $t \in \N$. Let $R = \E$.

Starting from any $z_0 \in \R$, consider the following controller that generates decisions $\lambda_t$ for every $t \in \N$:
\[
    \lambda_t = p_t(z_{t-1}),
    \quad
    z_t = z_{t-1} - \eta_t \left( L_t(\lambda_t) - \alpha \right),
\]
where $p_t: \R \to \Lambda$ is a sequence of causal control maps. For every $T \in \N$, define the weighted reference state
\begin{equation}
\label{eq:existing-crc-reference}
    \tilde{z}_T := \frac{1}{s_T} \sum_{t=1}^T (s_t - s_{t-1}) z_{t-1}.
\end{equation}
The following conclusions hold for every $T \in \N$.

\textbf{Safe threshold.} If there exists a nonincreasing sequence $(\underline{z}_t \in \R)_{t \in \N}$ such that $L_t(\lambda_t) \leq \alpha$ whenever $z_{t-1} < \underline{z}_t$, then
\[
    \hat{R}_T
    \leq \alpha + \frac{\tilde{z}_T - \min\left\{z_0,\, \underline{z}_T - \eta_1(L_{\max} - \alpha)\right\}}{T \eta_T}.
\]
\textbf{Unsafe threshold.} If $(\overline{z}_t \in \R)_{t \in \N}$ is nondecreasing and satisfies, for all $t \in \N$, $z_{t-1} > \overline{z}_t \implies L_t(\lambda_t) \geq \alpha$, then
\[
    \hat{R}_T
    \geq \alpha - \frac{\max\left\{z_0,\, \overline{z}_T + \eta_1(\alpha - L_{\min})\right\} - \tilde{z}_T}{T \eta_T}.
\]
\end{theorem}

\begin{proof}[Proof of \Cref{thm:existing-crc-guarantee}]
Fix $T \in \N$. Multiplying the controller update by $s_t$ and summing gives
\[
    \sum_{t=1}^T \left(L_t(\lambda_t) - \alpha\right)
    = \sum_{t=1}^T s_t (z_{t-1} - z_t)
    = \sum_{t=1}^T (s_t - s_{t-1}) z_{t-1} - s_T z_T
    = s_T (\tilde{z}_T - z_T),
\]
where the second equality uses $s_0 = 0$ and the last equality uses \eqref{eq:existing-crc-reference}. Consequently,
\begin{equation}
\label{eq:existing-crc-risk-identity}
    \hat{R}_T - \alpha
    = \frac{1}{T} \sum_{t=1}^T L_t(\lambda_t) - \alpha
    = \frac{s_T}{T} (\tilde{z}_T - z_T)
    = \frac{\tilde{z}_T - z_T}{T \eta_T}.
\end{equation}

Now, suppose the safe threshold assumption holds. For $t \in \N$, define $a_t := \min\left\{z_0,\, \underline{z}_t - \eta_1(L_{\max} - \alpha)\right\}$. We prove that $z_t \geq a_t$ for every $t \in \N$.

Fix $t \in \N$. If $z_k \geq z_{k-1}$ for every $k \in [t]$, then $z_t \geq z_0 \geq a_t$. Otherwise, let $k$ be the last index in $[t]$ such that $z_k < z_{k-1}$. Since $\eta_k$ is positive, $z_k < z_{k-1}$ is only possible if $L_k(\lambda_k) > \alpha$, so the safe threshold assumption gives $z_{k-1} \geq \underline{z}_k$. Consequently,
\begin{align*}
    z_k
    &= z_{k-1} - \eta_k (L_k(\lambda_k) - \alpha) \\
    &\geq \underline{z}_k - \eta_k (L_k(\lambda_k) - \alpha) \\
    &\geq \underline{z}_k - \eta_k(L_{\max}-\alpha) \\
    &\geq \underline{z}_t - \eta_1(L_{\max}-\alpha) \\
    &\geq a_t,
\end{align*}
where we used that both $(\underline{z}_t)_{t \in \N}$ and $(\eta_t)_{t \in \N}$ are nonincreasing. By the choice of $k$, the state never decreases after time $k$, so $z_t \geq z_k \geq a_t$.

Substituting $z_T \geq a_T$ into \eqref{eq:existing-crc-risk-identity} gives the safe threshold conclusion.

Now, suppose the unsafe threshold assumption holds. Define $b_t := \max\left\{z_0,\, \overline{z}_t + \eta_1(\alpha - L_{\min})\right\}$ for every $t \in \N$. An analogous argument to the one above shows that $z_t \leq b_t$ for every $t \in \N$. Substituting $z_T \leq b_T$ into \eqref{eq:existing-crc-risk-identity} proves the unsafe threshold conclusion.
\end{proof}

\paragraph{Recovering existing guarantees.}
We now specialize \Cref{thm:existing-crc-guarantee} to four existing methods. In each case, $L_{\min} = 0$, $L_{\max} = 1$, and $R = \E$, so $\hat{R}_T = \frac{1}{T} \sum_{t=1}^T L_t(\lambda_t)$.

If both threshold assumptions hold, the proof gives $a_T \leq z_t \leq b_T$ for every $t \in \{0,\dotsc,T\}$, since $a_t$ is nonincreasing and $b_t$ is nondecreasing. Define the weights $w_t := (s_t - s_{t-1})/s_T$, which are nonnegative and sum to one by telescoping:
\[
    \sum_{t=1}^T w_t = \frac{1}{s_T} \sum_{t=1}^T (s_t - s_{t-1}) = 1.
\]
We can thus write $\tilde{z}_T = \sum_{t=1}^T w_t z_{t-1}$ as a weighted average of the states $z_0,\dotsc,z_{T-1}$. Hence, $a_T \leq \tilde{z}_T \leq b_T$. Combining the two conclusions of \Cref{thm:existing-crc-guarantee} therefore gives
\begin{equation}
\label{eq:existing-crc-two-sided}
    \abs{\hat{R}_T - \alpha} \leq \frac{b_T - a_T}{T \eta_T}.
\end{equation}

We will also use the following fact: if $\eta_t \equiv \eta$, then $s_t = 1/\eta$ for $t \geq 1$, and \eqref{eq:existing-crc-reference} gives $\tilde{z}_T = z_0$.

\paragraph{Adaptive conformal inference (ACI).}
Consider \citet[Proposition~4.1]{gibbs_adaptive_2021}. Let $\alpha \in (0,1)$, let $\widehat{C}_t(a)$ be ACI's prediction set at miscoverage level $a$, and use its extended-quantile convention: $\widehat{C}_t(a) = \Ycal$ if $a < 0$ and $\widehat{C}_t(a) = \emptyset$ if $a > 1$. Set
\[
    \Lambda = \R,\quad p_t(z) = z,\quad z_0 = \alpha_1 \in [0,1],\quad \eta_t = \gamma > 0,
\]
and $L_t(a) := \one[Y_t \notin \widehat{C}_t(a)]$. With $z_{t-1} = \lambda_t = \alpha_t$ and $\mathrm{err}_t := L_t(\alpha_t)$, the controller update is exactly
\[
    \alpha_{t+1} = \alpha_t + \gamma(\alpha - \mathrm{err}_t).
\]
The safe and unsafe thresholds are $\underline{z}_t = 0$ and $\overline{z}_t = 1$, respectively. Thus $a_T = -\gamma(1 - \alpha)$, $b_T = 1 + \gamma \alpha$, and $\tilde{z}_T = \alpha_1$. The two conclusions yield
\begin{align*}
    \abs{\frac{1}{T} \sum_{t=1}^T \mathrm{err}_t - \alpha}
    &\leq \frac{\max\{\alpha_1 + \gamma(1 - \alpha),\,1 - \alpha_1 + \gamma \alpha\}}{T \gamma} \\
    &\leq \frac{\max\{\alpha_1,1 - \alpha_1\} + \gamma}{T \gamma},
\end{align*}
which is exactly the bound in \citet[Proposition~4.1]{gibbs_adaptive_2021}.

\paragraph{Online conformal prediction with decaying step sizes.}
Consider \citet[Theorem~1]{angelopoulos_online_2024}. Write $S_t: \Xcal \times \Ycal \to [0,B]$ for the score functions, to distinguish them from the reciprocal step sizes $s_t$, and let $B \geq 0$ and $\alpha \in (0,1)$. Define the threshold-indexed prediction sets
\[
    C_t(q) := \Set{y \in \Ycal | S_t(X_t,y) \leq q}.
\]
Set $\Lambda = \R$, $p_t(z) = -z$, $z_0 = -q_1$ with $q_1 \in [0,B]$, and $L_t(q) := \one[Y_t \notin C_t(q)]$. Let $(\eta_t)_t$ be positive, nonincreasing step sizes. Then $z_{t-1} = -q_t$ and $\lambda_t = q_t$, so the controller update becomes
\[
    q_{t+1} = q_t + \eta_t \left(\one[Y_t \notin C_t(q_t)] - \alpha\right).
\]
If $z < -B$, then $C_t(-z) = \Ycal$; if $z > 0$, then $C_t(-z) = \emptyset$. Hence $\underline{z}_t = -B$ and $\overline{z}_t = 0$ are valid thresholds, giving
\[
    a_T = -B - \eta_1(1 - \alpha),\qquad b_T = \eta_1 \alpha,\qquad b_T - a_T = B + \eta_1.
\]
Applying \eqref{eq:existing-crc-two-sided} and writing coverage as one minus miscoverage gives
\[
    \abs{\frac{1}{T} \sum_{t=1}^T \one[Y_t \in C_t(q_t)] - (1 - \alpha)}
    \leq \frac{B + \eta_1}{T \eta_T},
\]
exactly recovering \citet[Theorem~1]{angelopoulos_online_2024}.

\paragraph{Conformal decision theory (CDT), $K=1$.}
Consider \citet[Theorem~1]{lekeufack_conformal_2024} with $K=1$. Let $D_t^\lambda$ denote the decision rule indexed by $\lambda$, and let $\Lcal: \mathcal{U} \times \Ycal \to [0,1]$ be its safety loss. Set $\Lambda = \R$, $p_t(z) = z$, $z_0 = \lambda_1$, $\alpha = \varepsilon \in [0,1]$, $\eta_t = \eta > 0$, and
\[
    L_t(\lambda) := \Lcal(D_t^\lambda(x_t),y_t).
\]
Then $z_{t-1} = \lambda_t$ and the controller update is exactly $\lambda_{t+1} = \lambda_t + \eta(\varepsilon - L_t(\lambda_t))$. CDT's $K=1$ assumption states that there exist $\lambda^{\safe} \in \R$ and $\varepsilon^{\safe} \in [0,\varepsilon]$ such that
\[
    \forall t \in \N,\ \forall \lambda \leq \lambda^{\safe}:\qquad
    L_t(\lambda) \leq \varepsilon^{\safe}.
\]
Thus $\underline{z}_t = \lambda^{\safe}$ is a safe threshold. Under CDT's initialization $\lambda_1 \geq \lambda^{\safe} - \eta$, the lower state bound satisfies
\[
    a_T = \min\{\lambda_1,\lambda^{\safe} - \eta(1 - \varepsilon)\}
    \geq \lambda^{\safe} - \eta.
\]
Since $\tilde{z}_T = \lambda_1$, the safe threshold conclusion gives
\[
    \hat{R}_T \leq \varepsilon + \frac{\lambda_1 - a_T}{T \eta}
    \leq \varepsilon + \frac{(\lambda_1 - \lambda^{\safe})/\eta + 1}{T},
\]
exactly CDT's bound for $K=1$. CDT only assumes a safe threshold and does not assert a lower risk bound. Clearly, though, under the unsafe threshold assumption, CDT would also have a lower risk bound.

Note that \Cref{thm:existing-crc-guarantee} can be further generalized to include the $K > 1$ (``eventually safe'') assumption from \citet[Theorem~1]{lekeufack_conformal_2024}, but we omit the details as it is orthogonal to the main contributions of this paper.

\paragraph{Conformal PID control.}
Consider \citet[Proposition~3]{angelopoulos_conformalpid_2023}. Write $\Lcal_t: 2^{\Ycal} \times \Ycal \to [0,1]$ for the paper's loss functions, with $\Lcal_t(\Ycal,y) = 0$ and $\Lcal_t(\emptyset,y) = 1$ for every $t \in \N$ and $y \in \Ycal$. Let $C_t(q)$ denote the prediction set at threshold $q$, with $C_t(q) = \emptyset$ if $q \leq -b$ and $C_t(q) = \Ycal$ if $q \geq b$, where $b > 0$ may be infinite. The saturation maps satisfy, for some $c > 0$ and nondecreasing, sublinear $h: \N \to \R_+$,
\[
    \forall t \in \N,\ \forall x \in \R:\qquad
    x \geq ch(t) \implies r_t(x) \geq b,\qquad
    x \leq -ch(t) \implies r_t(x) \leq -b.
\]
Define the cumulative risk error
\[
    E_0 := 0,\qquad E_t := \sum_{i=1}^t \left(\Lcal_i(C_i(q_i),y_i) - \alpha\right),
    \qquad \alpha \in (0,1).
\]
The integrator uses $q_{t+1} = r_t(E_t)$. To recover it, take $\Lambda = 2^{\Ycal}$, $L_t(C) := \Lcal_t(C,y_t)$, $z_0 = 0$, $\eta_t = 1$, $p_1(z) = C_1(q_1)$, and
\[
    \forall t \geq 2:\qquad p_t(z) := C_t(r_{t-1}(-z)).
\]
Then $z_t = -E_t$ and $\lambda_t = C_t(q_t)$.

Choose $\underline{z}_t = -ch(t)$ and $\overline{z}_t = ch(t)$. At $t=1$, both feedback implications are vacuous because $z_0 = 0$ and $h(1) \geq 0$. For every $t \geq 2$, monotonicity of $h$ and saturation give
\begin{align*}
    z_{t-1} < -ch(t)
    &\implies E_{t-1} > ch(t) \geq ch(t - 1)
    \implies q_t \geq b
    \implies L_t(\lambda_t) = 0, \\
    z_{t-1} > ch(t)
    &\implies E_{t-1} < -ch(t) \leq -ch(t - 1)
    \implies q_t \leq -b
    \implies L_t(\lambda_t) = 1.
\end{align*}
The thresholds therefore satisfy both assumptions, and $a_T = -ch(T) - (1 - \alpha)$, $b_T = ch(T) + \alpha$, and $\tilde{z}_T = 0$. Combining the two conclusions yields
\[
    \abs{\frac{1}{T} \sum_{t=1}^T \left(\Lcal_t(C_t(q_t),y_t) - \alpha\right)}
    \leq \frac{ch(T) + \max\{\alpha,1 - \alpha\}}{T}
    \leq \frac{ch(T) + 1}{T},
\]
which is exactly \citet[Proposition~3]{angelopoulos_conformalpid_2023}.

\section{Introduction to Proofs from Section~\ref{sec:main-results}}
\label{app:proofs-intro}

In the rest of the appendix, we prove the theorems presented in \Cref{sec:main-results}. However, we will present the proofs primarily following the notation of the online convex optimization (OCO) literature, instead of the conformal risk control notation used in the main text.  We do so for two reasons. First, the results we present here are, to a slight degree, more general than the main text's results. Second, our proofs are largely inspired by proof techniques from the OCO literature, and thus we believe it will be more useful to the reader to present the proofs using notation that is more standard in that literature. As noted in the main text, \Cref{tab:notation-correspondence} gives a dictionary between the two notations.

\paragraph{Notation and setting.} Here, we introduce the notation as well as the online learning setting we assume throughout the appendix.

Let the decision domain $\Kcal \subset \R^d$ be a nonempty closed convex set with diameter bounded by $D \in (0,\infty)$, i.e.,
\[
    \diam(\Kcal) := \max_{x,y \in \Kcal} \norm{x-y} \leq D.
\]
At each round $t \in \N$, the learner selects $x_t \in \Kcal$, then observes the decision cost $f_t: \Kcal \to \R$ and a safety loss $g_t: \Kcal \to \R$. The learner's goal is to minimize cumulative decision cost while keeping the cumulative safety loss under control.

We assume that every decision cost function $f_t$ is convex with bounded subgradients. Specifically, we assume that there exists $G_f < \infty$ such that
\[
    \forall t \in \N,\, x \in \Kcal,\, s \in \partial f_t(x): \qquad
    \norm{s} \leq G_f.
\]
In particular, this assumption implies that $f_t$ is $G_f$-Lipschitz continuous.

We also assume that the safety loss functions are bounded by some constant $B_g < \infty$:
\[
    \forall t \in \N,\, x \in \Kcal: \qquad
    \abs{g_t(x)} \leq B_g.
\]

\paragraph{Safety criteria.} Intuitively, we treat $g_t(x) \leq 0$ as a ``soft'' safety constraint at each time step. Formally, we define our main safety criterion in terms of the \emph{cumulative safety loss} at some time horizon $T \in \N$,
\[
    \CSL_T := \sum_{t=1}^T g_t(x_t).
\]
Note that some works in the constrained OCO (COCO) literature define safety in terms of the \emph{cumulative constraint violation},
\[
    \CCV_T := \sum_{t=1}^T [g_t(x_t)]_+.
\]
Since $\CSL_T \leq \CCV_T$, a bound on $\CCV_T$ is stronger. In this paper, we will generally focus more on $\CSL_T$, though, because it is more natural in the online conformal risk control setting. Generally, we aim to prove that an algorithm guarantees either zero cumulative safety loss ($\CSL_T \leq 0$) or sublinear cumulative safety loss ($\CSL_T \leq o(T)$).

We will also quantify safety in terms of the number of time steps on which the safety constraint is violated. Define
\[
    V := \set{ t \in [T] | g_t(x_t) > 0 },
\]
so $\abs{V}$ is the number of violating rounds.

\paragraph{Regret.}
We quantify the learner's performance using static regret against a fixed baseline $x \in \Kcal$:
\[
    \Regret_T(x) := \sum_{t=1}^T f_t(x_t) - \sum_{t=1}^T f_t(x).
\]
It is standard to restrict the baseline $x$ to be chosen from some comparator class $\tilde\Kcal \subseteq \Kcal$, and aim to achieve sublinear regret with respect to $\tilde\Kcal$, i.e.,
\[
    \sup_{x \in \tilde\Kcal} \Regret_T(x)
    = \sum_{t=1}^T f_t(x_t) - \inf_{x \in \tilde\Kcal} \sum_{t=1}^T f_t(x)
    \leq o(T).
\]
A learner that guarantees sublinear regret is called a \emph{no-regret} learner.

In this work, we consider 3 types of comparator classes: $\Kcal_\mathrm{matched}$, $\Kcal_\safe$, and $\Kcal_\safe^v$. The first comparator class we introduce, $\Kcal_\mathrm{matched}$, consists of fixed decisions which achieve zero cumulative safety loss:
\begin{equation}
\label{eq:K-ideal}
    \Kcal_\mathrm{matched}
    := \Set{x \in \Kcal | \sum_{t=1}^T g_t(x) \leq 0}.
\end{equation}
We call this the ``matched'' comparator class because this comparator is evaluated using the same cumulative safety criterion as the learner. As we will show in \Cref{app:impossible}, though, there does not exist any no-regret learner with respect to $\Kcal_\mathrm{matched}$ that simultaneously guarantees sublinear $\CSL_T$ for an arbitrary sequence of convex or monotone safety loss functions $g_t$.

On the other hand, the second comparator class we introduce, $\Kcal_\safe \subseteq \Kcal_\mathrm{matched}$, represents a very conservative baseline that only takes actions that are known to be safe at every time step:
\[
    \Kcal_\safe := \set{ x \in \Kcal | \forall t \in [T]:\ g_t(x) \leq 0 }.
\]
This is the comparator class commonly studied in the COCO literature, as discussed in \Cref{app:related-works}. The original motivation for studying $\Kcal_\safe$ arises specifically because of the impossibility of simultaneously guaranteeing sublinear regret with respect to $\Kcal_\mathrm{matched}$ and sublinear cumulative safety loss for sequences of convex safety losses \citep{mannor_online_2009,mahdavi_trading_2012}. However, we consider $\Kcal_\safe$ too conservative of a comparator for the online conformal risk control setting, where a controller satisfying the safety guarantee is still allowed to make mistakes. Thus, we do not find it sufficient for a learner to achieve sublinear regret with respect to $\Kcal_\safe$.

Instead, we define a new comparator set $\Kcal_\safe^v$, which allows a learner to make some unsafe decisions, while still allowing us to prove meaningful sublinear regret bounds. Let $v: \N \to \Z_+$ be a nondecreasing function, and define
\begin{equation}
\label{eq:Kcal-safe}
    \Kcal_\safe^v := \Set{ x \in \Kcal | \sum_{t=1}^T \one[g_t(x) > 0] \leq v(T) }.
\end{equation}
$\Kcal_\safe^v$ is the set of decisions that are unsafe on at most $v(T)$ rounds, while $\Kcal_\safe$ is the set of decisions that are never unsafe. Note that $\Kcal_\safe = \Kcal_\safe^\zero \subseteq \Kcal_\safe^v$. We will assume that $\Kcal_\safe$ is nonempty, so $\Kcal_\safe^v$ is likewise nonempty.

Then, we have corresponding regret definitions:
\begin{subequations}
\label{eq:regret}
\begin{align}
    \Regret_T^v
    :=& \sum_{t=1}^T f_t(x_t) - \inf_{x \in \Kcal_\safe^v} \sum_{t=1}^T f_t(x), \\
    \Regret_T := \Regret_T^\zero
    :=& \sum_{t=1}^T f_t(x_t) - \inf_{x \in \Kcal_\safe} \sum_{t=1}^T f_t(x).
\end{align}
\end{subequations}
Observe that $\Regret_T \leq \Regret_T^v$ because $\Kcal_\safe \subseteq \Kcal_\safe^v$. Thus, a sublinear bound on $\Regret_T^v$ implies a sublinear bound on $\Regret_T$, but not vice versa.

\paragraph{Outline of results.}
We summarize our assumptions as follows. (This is equivalent to \Cref{as:general}.)

\begin{assumption}[Standing assumptions]
\label{as:general-oco}\hfill
\begin{enumerate}[nosep]
\item $\Kcal \subset \R^d$ is a nonempty, closed, convex set with diameter bounded by $D \in (0,\infty)$.
\item For every $t \in \N$, the decision cost function $f_t: \Kcal \to \R$ is convex and subdifferentiable.
\item There is a constant $G_f < \infty$ such that, for all $t \in \N$ and $x \in \Kcal$, every subgradient $s \in \partial f_t(x)$ is bounded as $\norm{s} \leq G_f$.
\item There is a constant $B_g < \infty$ such that $\abs{g_t(x)} \leq B_g$ for every $t \in \N$, $x \in \Kcal$.
\item The always-safe set is nonempty: $\Kcal_\safe \neq \emptyset$.
\item The comparator's mistake budget $v: \N \to \Z_+$ is nondecreasing, known, and sublinear ($v(T) = o(T)$).
\end{enumerate}
\end{assumption}

Under \Cref{as:general-oco}, the subsequent sections of this appendix consider different structural assumptions on $g_t$ and prove the corresponding regret and safety guarantees.
\begin{itemize}
    \item \Cref{app:convex-safety} considers the setting where the safety losses $g_t$ are convex and Lipschitz.
    \item \Cref{app:monotone-scalar} considers the setting where $d=1$ (the decision domain is a scalar interval) and the safety losses $g_t$ are monotone (but not necessarily convex or Lipschitz).
    \item \Cref{app:oce} extends the guarantees of \Cref{app:convex-safety,app:monotone-scalar} to a long-run optimized certainty equivalent (OCE) target, via a meta-algorithm that applies to any base algorithm with uniform regret and cumulative safety loss bounds.
\end{itemize}

\paragraph{Handling multiple safety losses.}
Before presenting the proof, we make a brief note about the generalization of our results to multiple safety loss functions.

While the presentation above only considers a single safety loss $g_t$, it is straightforward to accommodate multiple safety losses in our framework. Suppose we have $m \in \N$ safety losses $g_{1,t},\dotsc,g_{m,t}: \Kcal \to \R$ at every time step. Then, we can take their pointwise maximum through $g_t: \Kcal \to \R$, defined for all $t \in \N$ by
\begin{equation}
\label{eq:scalar-safety-loss-oco}
    g_t(x) := \max_{i \in [m]} g_{i,t}(x),
    \qquad x \in \Kcal.
\end{equation}
As the following lemma shows, the pointwise maximum preserves the four structural properties that we rely on in our algorithms and proofs.

\begin{lemma}
\label{lemma:max-preserves-regularity}
Let $m \in \N$, let $\phi_1, \dotsc, \phi_m: \Kcal \to \R$ be arbitrary functions, and set $\phi := \max_{j \in [m]} \phi_j$. Then:
\begin{enumerate}[nosep, label=(\roman*)]
\item if every $\phi_j$ is convex, then $\phi$ is convex;
\item if every $\phi_j$ is $G$-Lipschitz for a common $G \in \R_+$, then $\phi$ is $G$-Lipschitz;
\item if $\Kcal \subseteq \R$ and every $\phi_j$ is monotone in the \emph{same} direction (all nondecreasing, or all nonincreasing), then $\phi$ is monotone in that same direction;
\item if $\abs{\phi_j(x)} \leq B_g$ for every $j \in [m]$ and $x \in \Kcal$, then $\abs{\phi(x)} \leq B_g$ for every $x \in \Kcal$; and if $\phi_j(x) \leq B_g$ for every $j,x$, then $\phi(x) \leq B_g$ for every $x$.
\end{enumerate}
\end{lemma}
\begin{proof}
(i) For $x,x' \in \Kcal$ and $w \in [0,1]$, let $j^\star \in \argmax_{j \in [m]} \phi_j(wx + (1-w)x')$. Convexity of $\phi_{j^\star}$ gives
\begin{align*}
    \phi(wx + (1-w) x')
    &= \phi_{j^\star}(wx + (1-w) x') \\
    & \leq w \phi_{j^\star}(x) + (1-w) \phi_{j^\star}(x') \\
    & \leq w \phi(x) + (1-w) \phi(x').
\end{align*}

(ii) For $x,x' \in \Kcal$, let $j^\star \in \argmax_{j \in [m]} \phi_j(x)$. Since $\phi(x') \geq \phi_{j^\star}(x')$,
\[
    \phi(x)-\phi(x')
    = \phi_{j^\star}(x) - \phi(x')
    \leq \phi_{j^\star}(x) - \phi_{j^\star}(x')
    \leq G\norm{x-x'}.
\]
Exchanging the roles of $x$ and $x'$ gives the same bound for $\phi(x')-\phi(x)$, so $\abs{\phi(x)-\phi(x')} \leq G\norm{x-x'}$.

(iii) Suppose every $\phi_j$ is nondecreasing. For $x \leq x'$ in $\Kcal$ and every $j \in [m]$, $\phi_j(x) \leq \phi_j(x') \leq \phi(x')$; taking the maximum over $j$ gives $\phi(x) \leq \phi(x')$. The nonincreasing case is identical with the inequalities reversed.

(iv) $\phi(x) = \max_j \phi_j(x) \leq B_g$ is immediate, and $\phi(x) \geq \phi_1(x) \geq -B_g$ under the two-sided hypothesis.
\end{proof}

\section{Impossibility of sublinear regret with respect to matched comparator}
\label{app:impossible}

In this section, for any set $\Kcal \subseteq \R$, sequence $(f_t: \Kcal \to \R)_{t \in \N}$ of decision cost functions, and sequence $(g_t: \Kcal \to \R)_{t \in \N}$ of safety loss functions, we define
\[
    \Regret_T^\mathrm{matched}
    := \sum_{t=1}^T f_t(x_t) - \inf_{x \in \Kcal_\mathrm{matched}} \sum_{t=1}^T f_t(x),
\]
where $\Kcal_\mathrm{matched}$ is as defined in \eqref{eq:K-ideal}.

First, we restate a result by \cite{areces_online_2025}, which shows that it is impossible to achieve simultaneous sublinear cumulative safety loss and sublinear regret with respect to $\Kcal_\mathrm{matched}$ when the safety loss functions are convex and bounded. The proof by \cite{areces_online_2025} is constructive and based on a similar argument by \cite{mannor_online_2009} from a 2-player game setting with known constraints.

\begin{theorem}[restatement of {\citealp[Theorem D.3]{areces_online_2025}}]
\label{thm:no-simultaneous-sublinear-regret-csl-convex}
There exists a nonempty compact convex set $\Kcal \subset \R$ on which no learner, possibly randomized, can guarantee both
\[
    \Regret_T^\mathrm{matched} \leq o(T)
    \quad\text{and}\quad
    \CSL_T \leq o(T),
    \quad\text{almost surely (with respect to the learner's randomization)},
\]
against every sequence of convex Lipschitz decision costs $f_t: \Kcal \to \R$ and bounded convex Lipschitz safety losses $g_t: \Kcal \to \R$, where $f_t, g_t$ may be adaptive (i.e., dependent on the learner's past actions but not on the learner's current randomization). The impossibility holds even when we assume $\Kcal_\safe \neq \emptyset$ and restrict $\{f_t, g_t\}_{t \in \N}$ to be affine functions.
\end{theorem}

Next, we state a similar impossibility result for the setting of monotone safety loss functions. Notably, the construction by \cite{areces_online_2025}, when specialized to scalar domains, already uses monotone safety loss functions. However, our result is ``stronger'' in three senses. Most importantly, our impossibility result holds even when restricting safety losses to be shifted indicator functions, as commonly used in the online conformal prediction setting. Second, unlike the construction used by \cite{areces_online_2025} which requires choosing $(f_t, g_t)$ adaptively, we provide a construction that holds even when $(f_t, g_t)$ are oblivious to the learner's decisions. Finally, our result establishes not only that no learner can ensure simultaneous sublinear $\Regret_T^\mathrm{matched}$ and $\CSL_T$ almost surely, but also that no learner can achieve sublinear \emph{expected} $\Regret_T^\mathrm{matched}$ and \emph{expected} $\CSL_T$.

\begin{theorem}
\label{thm:no-simultaneous-sublinear-regret-csl-monotone}
There exists a nonempty compact convex set $\Kcal \subset \R$ on which no online learner, possibly randomized, can guarantee both
\[
    \E\left[\Regret_T^\mathrm{matched}\right] \leq o(T)
    \quad\text{and}\quad
    \E[\CSL_T] \leq o(T)
\]
against every sequence of convex Lipschitz decision costs $f_t: \Kcal \to \R$ and bounded safety losses $g_t: \Kcal \to \R$ that are monotone in the same direction (all nondecreasing or all nonincreasing). The sublinear rates may depend on the sequence. Expectations are over the learner's randomization. The impossibility holds even when $\Kcal_\safe \neq \emptyset$, when $(f_t, g_t)$ are oblivious (i.e., fixed before play begins), and when $g_t$ are restricted to shifted indicator losses.
\end{theorem}
\begin{proof}
Fix any learner. We construct a single deterministic infinite loss sequence, depending on the learner's strategy but not on its realized random choices, on which sublinear expected cumulative safety loss implies linear expected regret along a subsequence of horizons. Fix any $\alpha \in (0,1)$, let $\Kcal = [0,1]$, and set $f_t(x) = -x$ for every $t \in \N$. Choose thresholds $b_t \in \{0,1\}$ and set
\[
    g_t(x) := \one[x > b_t] - \alpha.
\]
Every $g_t$ is bounded and nondecreasing, and $g_t(0) = -\alpha$, so $0 \in \Kcal_\safe$.

Then, the following recursion specifies an oblivious sequence. Let $c := (1+\alpha)/2$, $T_0 := 0$, and $K_0 := 0$. For each phase $i \in \N$:
\begin{enumerate}[nosep]
    \item Starting at round $T_{i-1}+1$, set $b_t = 0$ for at least one round and continue until the first time $\tau_i > T_{i-1}$ such that
    \[
        \frac{1}{\tau_i} \sum_{t=1}^{\tau_i} \mu_t \leq c,
    \]
    where $\mu_t := \E[x_t]$. Note that $\mu_t$ depends only on the learner's strategy and possibly the deterministic losses $(f_\tau, g_\tau)_{\tau=1}^{t-1}$ before round $t$, but not on $(f_t, g_t)$. Furthermore, $\mu_t$ averages over all learner randomization. Consequently, $\mu_t$, and hence each phase boundary, is deterministic and independent of the learner's realized random choices. If the stopping condition never holds, set $b_t = 0$ forever.
    \item If $\tau_i$ is finite, let $K_i := K_{i-1} + \tau_i-T_{i-1}$ be the total number of rounds with threshold $0$, and set $T_i := \ceil{K_i/\alpha}$. Set $b_t = 1$ for $t = \tau_i+1,\dotsc,T_i$, then start the next phase.
\end{enumerate}
Every phase boundary is deterministic. Also, $T_i \geq \tau_i$, because $\tau_i-T_{i-1}$ is an integer and
\[
    T_i
    = \ceil{\frac{K_{i-1}}{\alpha} + \frac{\tau_i-T_{i-1}}{\alpha}}
    \geq \ceil{\frac{K_{i-1}}{\alpha}} + \tau_i-T_{i-1}
    = \tau_i.
\]
The recursion therefore defines one infinite deterministic sequence, which can be specified before play begins. (Note that the second part of a phase may have zero rounds.)

Suppose $\E[\CSL_T] \leq o(T)$ on this sequence. We first show that every $\tau_i$ is finite. Otherwise, from some finite time onward, $b_t = 0$, so
\[
    \frac{\E[\CSL_T]}{T}
    = \frac{1}{T} \sum_{t=1}^T \E\left[\one[x_t > 0]\right] - \alpha + O(T^{-1}).
\]
Since $x_t \leq \one[x_t > 0]$, the expected safety guarantee would imply
\[
    \limsup_{T \to \infty} \frac{1}{T} \sum_{t=1}^T \mu_t
    \leq \alpha < c,
\]
forcing the stopping condition to hold eventually, a contradiction. Therefore, all phases finish and $T_i \to \infty$.

At every horizon $T_i$, the fixed decision $x=1$ is feasible because
\[
    \sum_{t=1}^{T_i} g_t(1) = K_i - \alpha T_i \leq 0.
\]
It also minimizes total decision cost over $\Kcal$. Since $T_i$ and $\tau_i$ are deterministic, the stopping condition and $\mu_t \leq 1$ give
\[
    \E\left[\Regret_{T_i}^\mathrm{matched}\right]
    = \sum_{t=1}^{T_i} (1-\mu_t)
    \geq \sum_{t=1}^{\tau_i} (1-\mu_t)
    \geq (1-c) \tau_i.
\]
Since $K_i \leq \tau_i$, we have $T_i \leq \tau_i/\alpha + 1$, and hence
\[
    \limsup_{T \to \infty} \frac{\E\left[\Regret_T^\mathrm{matched}\right]}{T}
    \geq \liminf_{i \to \infty} (1-c) \frac{\tau_i}{T_i}
    \geq \alpha(1-c)
    = \frac{\alpha(1-\alpha)}{2}
    > 0.
\]
Thus, the learner cannot achieve both expected sublinear bounds on every deterministic infinite sequence, even with sequence-dependent rates.
\end{proof}

We can now specialize our impossibility result to the online conformal prediction (online CP) setting, in the following corollary.

\begin{corollary}
\label{cor:no-simultaneous-miscoverage-sublinear-regret-online-cp}
Fix $\alpha \in (0,1)$. There exist a nonempty compact interval $\Lambda \subset \R$ and a sequence of prediction set functions $C_t: \Lambda \to \powerset([0,1])$ for which no online CP algorithm, possibly randomized, can guarantee both
\[
    \E\left[\Regret_T^\mathrm{matched}\right] \leq o(T)
    \quad\text{and}\quad
    \E\left[\frac{1}{T} \sum_{t=1}^T \one[y_t \notin C_t(\lambda_t)]\right] \leq \alpha + o(1)
\]
for every label sequence $(y_t)_{t \in \N}$ in $[0,1]$ and every sequence of convex decision costs $\ell_t: \Lambda \to \R$. The expectations are over the algorithm's randomization. Here,
\[
    \Lambda_\mathrm{matched}
    := \Set{\lambda \in \Lambda | \frac{1}{T} \sum_{t=1}^T \one[y_t \notin C_t(\lambda)] \leq \alpha}, \qquad
    \Regret_T^\mathrm{matched}
    := \sum_{t=1}^T \ell_t(\lambda_t) - \inf_{\lambda \in \Lambda_\mathrm{matched}} \sum_{t=1}^T \ell_t(\lambda).
\]
The impossibility holds even when $(y_t)_{t \in \N}$ is a deterministic sequence, $\{C_t(\lambda)\}_{\lambda \in \Lambda}$ form a nested family of prediction sets, $(\ell_t)_{t \in \N}$ are 1-Lipschitz, and the prediction sets can be chosen with a parameter $\lambda_\safe \in \Lambda$ satisfying $C_t(\lambda_\safe) = [0,1]$ for every $t \in \N$, so $\Lambda_\safe \neq \emptyset$ for every label sequence.
\end{corollary}
\begin{proof}
Apply the threshold construction in the proof of \Cref{thm:no-simultaneous-sublinear-regret-csl-monotone} with the given $\alpha$. Set $\Lambda = \Kcal = [0,1]$, $\ell_t(\lambda) = f_t(\lambda) = -\lambda$, and $C_t(\lambda) = [0,1-\lambda]$. For each threshold $b_t \in \{0,1\}$, choose the label $y_t = 1-b_t$. The miscoverage loss is
\[
    L_t(\lambda)
    = \one[y_t \notin C_t(\lambda)]
    = \one[\lambda > b_t],
\]
so $g_t(\lambda) = L_t(\lambda) - \alpha$. The label sequence is deterministic and fixed before play begins. These prediction sets are nested, and setting $\lambda=0$ covers every label. Moreover, $\Lambda_\mathrm{matched} = \Kcal_\mathrm{matched}$ and the two regret definitions coincide. The claimed risk guarantee would imply
\[
    \E[\CSL_T]
    = \E\left[\sum_{t=1}^T L_t(\lambda_t)\right] - \alpha T
    \leq o(T).
\]
Together with sublinear expected decision regret, this contradicts the theorem's construction.
\end{proof}

Because of these impossibility results, the rest of this paper focuses on the comparator $\Kcal_\safe^v$ (or $\Lambda_\safe^v$ in conformal notation) instead of $\Kcal_\mathrm{matched}$.

\section{Regret Bounds for Convex, Lipschitz Safety Losses}
\label{app:convex-safety}

In this section, we will prove regret bounds for the setting where the decision costs $f_t$ and the safety losses $g_t$ are all convex and Lipschitz, defined on a vector decision domain $\Kcal \subset \R^d$.

\begin{assumption}[Convex, Lipschitz safety loss]
\label{as:convex-safety-oco}\hfill
\begin{enumerate}[nosep]
\item For every $t \in \N$, the safety loss function $g_t: \Kcal \to \R$ is convex and subdifferentiable.
\item There is a constant $G_g < \infty$ such that for every $t \in \N$ and $x \in \Kcal$, every subgradient $r \in \partial g_t(x)$ is bounded as $\norm{r} \leq G_g$. Consequently, $g_t$ is $G_g$-Lipschitz on $\Kcal$.
\end{enumerate}
\end{assumption}

We start by considering the \AnyCOCO{} Algorithm and establish sublinear $\Regret_T^v$ and sublinear $\CCV_T$ in \Cref{sec:convex-with-violation}. Then, under a strict feasibility assumption, we establish a meta-theorem that achieves zero cumulative safety loss in \Cref{sec:convex-meta-no-violation}.

\subsection{\AnyCOCO{} Algorithm with Sublinear Violation}
\label{sec:convex-with-violation}

In this setting of convex, Lipschitz safety losses, we adapt the \AnyCOCO{} algorithm (\Cref{alg:anytime-coco}) from \citet[Algorithm 2]{sarkar_optimal_2026}. We choose \AnyCOCO{} because it is an \emph{anytime} online algorithm, meaning that it does not require prior knowledge of the horizon length $T$, and because it achieves a near-optimal $\tilde{O}(\sqrt{T})$ bound on cumulative constraint violation $\CCV_T$. (Although \citet{sarkar_geometric_2026} achieves a slightly better $O(\sqrt{T})$ bound on $\CCV_T$, it requires a potentially computationally intensive projection operation which \AnyCOCO{} avoids.)

The main difference between our analysis and Theorem 4.2 of \citet{sarkar_optimal_2026} is that \citet{sarkar_optimal_2026} only consider $\Regret_T$, whereas we aim to bound $\Regret_T^v$. We also propose a simpler sequence of Lyapunov function parameters.

Define $G := \max\{G_f,G_g\}$. If $G = 0$, then all $f_t$ and $g_t$ are constant functions, so $\Regret_T^v = \CCV_T = 0$, regardless of the choice of decisions. Thus, we may assume $G > 0$. For notational convenience, define the scaled decision cost and scaled safety loss
\[
    \tilde{f}_t(x) := \frac{f_t(x)}{2DG},
    \qquad
    \tilde{g}_t(x) := \frac{[g_t(x)]_+}{2DG},
    \qquad x \in \Kcal.
\]
The scaled functions are convex, with Lipschitz bounds $G_f/(2DG)$ and $G_g/(2DG)$, respectively, each at most $(2D)^{-1}$.

Let $(\mu_t > 0)_{t \in \Z_+}$ be a nonincreasing sequence of strictly positive numbers. (Whereas \cite{sarkar_optimal_2026} uses the notation $\lambda_t$, we use $\mu_t$ to avoid confusion with the conformal risk control parameter.) Define the sequence of functions $(\Phi_t: \R_+ \to \R)_{t \in \Z_+}$ by
\[
    \Phi_t(q) := e^{\mu_t q} - 1.
\]
The algorithm maintains an inflated queue $Q_t$ and uses the weight $w_t := \Phi_t'(Q_t) = \mu_t e^{\mu_t Q_t}$, evaluated after updating the queue. The weight $w_t$ is then used to define a surrogate cost function
\[
    \hat{f}_t(x) = \tilde{f}_t(x) + w_t \cdot \tilde{g}_t(x).
\]
\AnyCOCO{} simply runs online subgradient descent on $(\hat{f}_t)_{t \in \N}$ using a sequence of adaptive learning rates $(\eta_t)_{t \in \N}$ based on AdaGrad \citep{duchi_adaptive_2011}.

\begin{algorithm}[t]
\caption{\AnyCOCO{}}
\label{alg:anytime-coco}
\begin{algorithmic}[1]
\State \textbf{Input:} decision set $\Kcal \subset \R^d$ with $\diam(\Kcal) \leq D \in (0,\infty)$, $G = \max\{G_f,G_g\} > 0$, learning rate scale $c > 0$, sequence $(\mu_t)_{t \in \N}$
\State \textbf{Initialize:} fix any $x_1 \in \Kcal$, and set $\mu_0 := \mu_1$, $Q_0 := 0$
\For{$t = 1,2,\dotsc$}
    \State Submit $x_t$
    \State Observe $g_t(x_t)$, $s_t \in \partial f_t(x_t)$, and $r_t \in \partial g_t(x_t)$
    \State Update $Q_t = \frac{\mu_{t-1}}{\mu_t} Q_{t-1} + \tilde{g}_t(x_t)$ and set $w_t = \mu_t e^{\mu_t Q_t}$
    \State Set $r_t^+ := \begin{cases}
        r_t, & \text{if } g_t(x_t) > 0 \\
        0, & \text{otherwise}.
        \end{cases}$
    \State Define $\hat{f}_t = \tilde{f}_t + w_t \tilde{g}_t$ and $\hat{s}_t = (s_t + w_t r_t^+)/(2DG)$
    \State Set $\eta_t = \begin{cases}
        \frac{c}{\sqrt{\sum_{\tau=1}^t \norm{\hat{s}_\tau}^2}},
            & \text{if } \sum_{\tau=1}^t \norm{\hat{s}_\tau}^2 > 0, \\
        0, & \text{otherwise}.
        \end{cases}$
    \State Update $x_{t+1} = \Pi_\Kcal\left( x_t - \eta_t \hat{s}_t \right)$
\EndFor
\end{algorithmic}
\end{algorithm}

We first state the adaptive regret bound used to control the surrogate losses. This result is an adaptation of \cite[Theorem 4.14]{orabona_online_2026}. We introduce a learning rate scale $c > 0$ to match the tunable learning rate that we implement in practice. While $c = D/\sqrt{2}$ minimizes the theoretical regret bound, we find that tuning the learning rate scale can have a significant impact on empirical performance.

\begin{lemma}[AdaGrad regret bound]
\label{lemma:adagrad-regret}
Suppose $\Kcal \subset \R^d$ is a nonempty, closed, convex set with diameter at most $D > 0$. Let $f_t: \Kcal \to \R$ be a sequence of subdifferentiable convex functions for $t \in \N$. Fix $c > 0$. Starting from any $x_1 \in \Kcal$, for each $t \in \N$ choose $s_t \in \partial f_t(x_t)$ and set
\[
    G_t := \norm{s_t},
    \qquad
    \eta_t := \begin{cases}
        \frac{c}{\sqrt{\sum_{\tau=1}^t G_\tau^2}}, & \sum_{\tau=1}^t G_\tau^2 > 0, \\
        0, & \sum_{\tau=1}^t G_\tau^2 = 0,
    \end{cases}
    \qquad
    x_{t+1} := \Pi_\Kcal\left(x_t - \eta_t s_t\right),
\]
where $\Pi_\Kcal$ is Euclidean projection onto $\Kcal$. Then, for all $T \in \N$ and $x \in \Kcal$,
\[
    \sum_{t=1}^T f_t(x_t) - \sum_{t=1}^T f_t(x)
    \leq \left( \frac{D^2}{2c} + c \right) \sqrt{\sum_{t=1}^T G_t^2}.
\]
\end{lemma}
\begin{proof}
Fix $T \in \N$ and $x \in \Kcal$. Suppose $G_t = 0$ for every $t \in [T]$. Then $s_t = 0 \in \partial f_t(x_t)$, so $x_t$ minimizes $f_t$ by convexity of $f_t$. Thus, $f_t(x_t) - f_t(x) \leq 0$ for every $t \in [T]$.

Otherwise, let $j \in [T]$ be the first round with $G_j > 0$; all earlier rounds contribute nonpositive regret. Nonexpansiveness of Euclidean projection onto $\Kcal$ gives, for all $t \in \{j, \dotsc, T\}$,
\[
    \norm{x_{t+1} - x}^2
    = \norm{\Pi_\Kcal(x_t - \eta_t s_t) - x}^2
    \leq \norm{x_t - \eta_t s_t - x}^2
    = \norm{x_t - x}^2 - 2 \eta_t s_t^\top (x_t - x) + \eta_t^2 G_t^2.
\]
Rearranging and using convexity of $f_t$ gives
\[
    f_t(x_t) - f_t(x)
    \leq s_t^\top (x_t - x)
    \leq \frac{\norm{x_t - x}^2 - \norm{x_{t+1} - x}^2}{2\eta_t} + \frac{\eta_t}{2} G_t^2,
\]
where $\eta_t > 0$ because $t \geq j$. The step sizes $(\eta_t)_{t \geq j}$ are strictly positive and nonincreasing, and we also have $\norm{x_t - x} \leq D$ for every $t \in [T]$. Thus,
\begin{align*}
    \sum_{t=j}^T \frac{\norm{x_t - x}^2 - \norm{x_{t+1} - x}^2}{2 \eta_t}
    &= \frac{\norm{x_j - x}^2}{2\eta_j} + \sum_{t=j+1}^T \left(\frac{1}{2\eta_t} - \frac{1}{2\eta_{t-1}}\right) \norm{x_t - x}^2 - \frac{\norm{x_{T+1} - x}^2}{2\eta_T} \\
    &\leq \frac{D^2}{2\eta_j} + D^2 \sum_{t=j+1}^T \left(\frac{1}{2\eta_t} - \frac{1}{2\eta_{t-1}}\right)
    = \frac{D^2}{2 \eta_T}.
\end{align*}
For $t \in [T]$, define $A_t := \sum_{\tau=1}^t G_\tau^2$ with $A_0 := 0$, so $A_{t-1} \leq A_t$. Note that $A_{j-1} = 0$, and $A_t > 0$ for all $t \in \{j, \dotsc, T\}$. Then,
\[
    \forall t \in \{j, \dotsc, T\}:\qquad
    \sqrt{A_t} - \sqrt{A_{t-1}}
    = \frac{A_t - A_{t-1}}{\sqrt{A_t} + \sqrt{A_{t-1}}}
    = \frac{G_t^2}{\sqrt{A_t} + \sqrt{A_{t-1}}}
    \geq \frac{G_t^2}{2 \sqrt{A_t}}.
\]
Rearranging gives
\[
    \forall t \in \{j, \dotsc, T\}:\qquad
    \frac{G_t^2}{\sqrt{A_t}} \leq 2 \left( \sqrt{A_t} - \sqrt{A_{t-1}} \right).
\]
Then, since $A_{j-1} = 0$, we have
\[
    \sum_{t=j}^T \frac{G_t^2}{\sqrt{A_t}}
    \leq 2 \sum_{t=j}^T \left(\sqrt{A_t} - \sqrt{A_{t-1}}\right)
    = 2 \left( \sqrt{A_T} - \sqrt{A_{j-1}} \right)
    = 2 \sqrt{A_T}.
\]
Putting everything together, we have
\begin{align*}
    \sum_{t=1}^T \left(f_t(x_t) - f_t(x)\right)
    \leq \sum_{t=j}^T \left(f_t(x_t) - f_t(x)\right)
    &\leq \sum_{t=j}^T \left( \frac{\norm{x_t - x}^2 - \norm{x_{t+1} - x}^2}{2 \eta_t} + \frac{\eta_t}{2} G_t^2 \right) \\
    &\leq \frac{D^2}{2\eta_T} + \frac{c}{2} \sum_{t=j}^T \frac{G_t^2}{\sqrt{A_t}} \\
    &\leq \frac{D^2 \sqrt{A_T}}{2c} + c \sqrt{A_T}
    = \left( \frac{D^2}{2c} + c \right) \sqrt{A_T}.
\end{align*}
\end{proof}

Now, we state our main theorem, which bounds $\Regret_T^v$, $\CSL_T$, and $\CCV_T$ for \AnyCOCO{} in terms of the parameter sequence $(\mu_t)_t$. The bounds give sufficient conditions for $O(\sqrt{T}(1 + v(T)))$ regret and $\tilde{O}(\sqrt{T})$ cumulative constraint violation. Taking $v \equiv 0$, $c = D/\sqrt{2}$, and fixing a particular schedule of $(\mu_t)_t$ recovers the rates of \citet[Theorem 4.2]{sarkar_optimal_2026} exactly.

\begin{theorem}[\AnyCOCO{} with a violating comparator]
\label{thm:anytime-coco-oco}
Suppose \Cref{as:general-oco,as:convex-safety-oco} hold, and suppose $G := \max\{G_f,G_g\} > 0$. Fix any learning rate scale $c > 0$, and define $\kappa_c := \frac{D^2}{2c} + c$. Let $(\mu_t)_{t \in \N}$ be a nonincreasing, strictly positive sequence that satisfies
\[
    \sum_{t=1}^\infty \mu_t^2 \leq \frac{D^2}{2 \kappa_c^2},
    \quad\text{and}\quad
    \frac{1}{\mu_t} = \tilde{O}(\sqrt{t}).
\]
Then \Cref{alg:anytime-coco} satisfies, for every $T \in \N$,
\begin{align*}
    \Regret_T^v
    &\leq \sqrt{2} \kappa_c G (\sqrt{T} + 1) + \frac{5}{2} B_g v(T) \sqrt{T}
    = O\left( \sqrt{T}(1 + v(T)) \right),
    \\
    \CSL_T \leq \CCV_T
    &\leq \frac{2DG}{\mu_T} \ln\left( \left(3 + \frac{\sqrt{2} \kappa_c}{D}\right) T \right)
    = \tilde{O}\left( \sqrt{T} \right).
\end{align*}
Both upper bounds are sublinear whenever $v(T) = o(\sqrt{T})$.
\end{theorem}
\begin{proof}
Fix a horizon $T \in \N$. Define regret against any fixed comparator $x \in \Kcal$ by
\[
    F_T(x) := \sum_{t=1}^T (f_t(x_t) - f_t(x)).
\]
We first derive a regret decomposition that explicitly accounts for the comparator's possible safety violations. Since $(\mu_t)_t$ is a nonincreasing, strictly positive sequence and $\tilde{g}_t(x_t) \geq 0$, the queue recursion $Q_t = \frac{\mu_{t-1}}{\mu_t} Q_{t-1} + \tilde{g}_t(x_t)$ with $\mu_0 = \mu_1$ and $Q_0 = 0$ gives
\begin{align*}
    Q_T
    &\geq \sum_{t=1}^T \tilde{g}_t(x_t) = \frac{\CCV_T}{2DG}, \\
    \mu_t Q_t
    &= \mu_{t-1} Q_{t-1} + \mu_t \tilde{g}_t(x_t)
    \geq \mu_{t-1} Q_{t-1}, \qquad t \in [T].
\end{align*}
Thus, $\Phi_t(Q_t) = e^{\mu_t Q_t} - 1$ is nondecreasing in $t$.

$\Phi_t$ is convex, which means that $\Phi_t(q_2) \leq \Phi_t(q_1) + \Phi_t'(q_2) \cdot (q_2 - q_1)$ for all $q_1, q_2 \in \R_+$. Setting $q_1 = (\mu_{t-1} / \mu_t) Q_{t-1}$ and $q_2 = Q_t$ gives
\[
    \Phi_t(Q_t)
    \leq \Phi_t\left(\frac{\mu_{t-1}}{\mu_t} Q_{t-1} \right) + \Phi_t'(Q_t) \cdot \tilde{g}_t(x_t).
\]
Using the identity $\Phi_t((\mu_{t-1} / \mu_t) Q_{t-1}) = \Phi_{t-1}(Q_{t-1})$ and rearranging yields a bound on the one-step ``drift'' of the potential function:
\[
    \Phi_t(Q_t) - \Phi_{t-1}(Q_{t-1})
    \leq \Phi_t'(Q_t) \cdot \tilde{g}_t(x_t)
    = w_t \cdot \tilde{g}_t(x_t).
\]
Then, for all $t \in [T]$ and $x \in \Kcal$,
\begin{align*}
& \Phi_t(Q_t) - \Phi_{t-1}(Q_{t-1}) + \left( \tilde{f}_t(x_t) - \tilde{f}_t(x) \right) \\
&\leq w_t \tilde{g}_t(x_t) + \left( \hat{f}_t(x_t) - w_t \tilde{g}_t(x_t) \right) - \left( \hat{f}_t(x) - w_t \tilde{g}_t(x) \right) \\
&= \hat{f}_t(x_t) - \hat{f}_t(x) + w_t \tilde{g}_t(x).
\end{align*}
Summing over $t \in [T]$ and observing that $\Phi_0(Q_0) = 0$ gives
\begin{align}
\label{eq:anytime-coco-regret-via-surrogate}
    \Phi_T(Q_T) + \frac{F_T(x)}{2DG}
    &= \sum_{t=1}^T \left[ \Phi_t(Q_t) - \Phi_{t-1}(Q_{t-1}) + \left( \tilde{f}_t(x_t) - \tilde{f}_t(x) \right) \right] \notag \\
    &\leq \sum_{t=1}^T \left(\hat{f}_t(x_t) - \hat{f}_t(x)\right)
        + \frac{1}{2DG} \sum_{t=1}^T w_t[g_t(x)]_+.
\end{align}
The final term in \eqref{eq:anytime-coco-regret-via-surrogate} is the extra term required for a violating comparator.

Let $s_t \in \partial f_t(x_t)$ and $r_t \in \partial g_t(x_t)$. Since $[g_t]_+ \geq g_t$ and $[g_t]_+ \geq 0$, the vector $r_t^+$ is a subgradient of $[g_t]_+$ at $x_t$, including when $g_t(x_t) = 0$. Then, since $w_t \geq 0$, $\hat{s}_t := (s_t + w_t r_t^+)/(2DG)$ is a subgradient of $\hat{f}_t$ at $x_t$. By assumption, $\norm{s_t} \leq G_f$ and $\norm{r_t} \leq G_g$. Since $r_t^+$ is either $r_t$ or the zero vector, we also have $\norm{r_t^+} \leq G_g$. Thus, by the triangle inequality and $w_t \geq 0$,
\[
    \norm{\hat{s}_t}
    \leq \frac{G_f + G_g w_t}{2DG}.
\]
Applying \Cref{lemma:adagrad-regret} to the surrogate losses $\hat{f}_t$ with the given $c > 0$ gives
\begin{equation}
\label{eq:anytime-coco-surrogate-regret}
    \sum_{t=1}^T \left(\hat{f}_t(x_t) - \hat{f}_t(x)\right)
    \leq \kappa_c\sqrt{\sum_{t=1}^T \norm{\hat{s}_t}^2}
    \leq \frac{\kappa_c}{2DG}\sqrt{\sum_{t=1}^T (G_f + G_g w_t)^2}
    \leq \frac{\kappa_c}{\sqrt{2}DG}\left(G_f\sqrt{T} + G_g\sqrt{\sum_{t=1}^T w_t^2}\right)
\end{equation}
where $\kappa_c := \frac{D^2}{2c} + c$ and the last inequality uses $(a+b)^2 \leq 2(a^2+b^2)$ and $\sqrt{a+b} \leq \sqrt{a} + \sqrt{b}$.

Next, observe that $w_t = \mu_t (1 + \Phi_t(Q_t))$, and $(\Phi_t(Q_t))_{t \in [T]}$ is nondecreasing. Thus,
\begin{equation}
\label{eq:anytime-coco-sum-wt2}
    \sqrt{\sum_{t=1}^T w_t^2}
    = \sqrt{\sum_{t=1}^T \mu_t^2 (1 + \Phi_t(Q_t))^2}
    \leq \sqrt{(1 + \Phi_T(Q_T))^2 \sum_{t=1}^T \mu_t^2}
    = (1 + \Phi_T(Q_T)) a_T,
\end{equation}
where $a_T := \sqrt{\sum_{t=1}^T \mu_t^2}$. Combining \eqref{eq:anytime-coco-regret-via-surrogate}, \eqref{eq:anytime-coco-surrogate-regret}, and \eqref{eq:anytime-coco-sum-wt2} gives
\[
    \Phi_T(Q_T) + \frac{F_T(x)}{2DG}
    \leq \frac{\kappa_c}{\sqrt{2} DG} \left(G_f\sqrt{T} + G_g a_T(1 + \Phi_T(Q_T))\right)
    + \frac{1}{2DG} \sum_{t=1}^T w_t[g_t(x)]_+.
\]
Multiplying through by $2DG$, rearranging, and defining $\delta_T := 2DG - \sqrt{2} \kappa_c G_g a_T$ gives our key regret decomposition inequality:
\begin{equation}
\label{eq:anytime-coco-regret-decomposition}
    \forall x \in \Kcal:\qquad
    F_T(x) \leq \sqrt{2} \kappa_c G_f \sqrt{T} + \sqrt{2}\kappa_c G_g a_T - \delta_T\Phi_T(Q_T) + \sum_{t=1}^T w_t[g_t(x)]_+.
\end{equation}
Also, since each $f_t$ is $G_f$-Lipschitz continuous and $\diam(\Kcal) \leq D$, we have
\begin{equation}
\label{eq:anytime-coco-lipschitz-bound}
    \forall x \in \Kcal:\quad
    -D G_f T
    \leq -\sum_{t=1}^T G_f\norm{x_t - x}
    \leq F_T(x)
    = \sum_{t=1}^T (f_t(x_t) - f_t(x))
    \leq \sum_{t=1}^T G_f\norm{x_t - x}
    \leq D G_f T.
\end{equation}

\emph{Bounding $\CCV_T$ and $\CSL_T$.}
Fix $x^0 \in \Kcal_\safe$, whose existence follows from \Cref{as:general-oco}. Then
\[
    -D G_f T
    \leq F_T(x^0)
    \leq \sqrt{2}\kappa_c G_f\sqrt{T} + \sqrt{2}\kappa_c G_g a_T - \delta_T\Phi_T(Q_T).
\]
The first inequality comes from applying \eqref{eq:anytime-coco-lipschitz-bound} to $x = x^0$. The second inequality comes from \eqref{eq:anytime-coco-regret-decomposition} with $\sum_{t=1}^T w_t[g_t(x^0)]_+ = 0$ because $g_t(x^0) \leq 0$ for every $t \in [T]$. Rearranging gives
\[
    \delta_T \Phi_T(Q_T)
    \leq \sqrt{2}\kappa_c G_f\sqrt{T} + \sqrt{2}\kappa_c G_g a_T + D G_f T.
\]
Suppose $\delta_T > 0$. Then, using $1 + \Phi_T(Q_T) = e^{\mu_T Q_T}$ gives
\begin{equation}
\label{eq:anytime-coco-potential}
    e^{\mu_T Q_T}
    \leq 1 + \frac{\sqrt{2} \kappa_c G_f \sqrt{T} + \sqrt{2}\kappa_c G_g a_T + D G_f T}{\delta_T}
    = \frac{N_T}{\delta_T}
\end{equation}
where $N_T := 2DG + \sqrt{2} \kappa_c G_f \sqrt{T} + D G_f T$. Taking logarithms and using $\CCV_T \leq 2DG Q_T$ gives
\[
    \CSL_T \leq \CCV_T
    \leq 2DG Q_T
    \leq \frac{2DG}{\mu_T} \ln\frac{N_T}{\delta_T}.
\]

\emph{Bounding $\Regret_T^v$.}
\eqref{eq:anytime-coco-potential} holds for every $T \in \N$, assuming $\delta_T > 0$ for each $T$. Thus, for fixed $T \in \N$, we have
\[
    \forall t \in [T]:\qquad
    e^{\mu_t Q_t} \leq \frac{N_t}{\delta_t},
    \qquad
    w_t = \mu_t e^{\mu_t Q_t} \leq \frac{\mu_t N_t}{\delta_t} \leq M_T,
\]
where $M_T := \max_{t \in [T]} \mu_t N_t / \delta_t$. Fix any $x \in \Kcal_\safe^v$. By definition of $\Kcal_\safe^v$, its set of violating rounds $V_T(x) := \set{t \in [T] | g_t(x) > 0}$ has cardinality at most $v(T)$. Since $[g_t(x)]_+ \leq B_g$, we have
\begin{equation}
\label{eq:anytime-coco-violation-penalty}
    \sum_{t=1}^T w_t[g_t(x)]_+
    = \sum_{t \in V_T(x)} w_t[g_t(x)]_+
    \leq B_g\sum_{t \in V_T(x)} \frac{\mu_t N_t}{\delta_t}
    \leq B_g v(T) M_T.
\end{equation}
Combining \eqref{eq:anytime-coco-regret-decomposition} with \eqref{eq:anytime-coco-violation-penalty}, and using $\delta_T > 0$ and $\Phi_T(Q_T) \geq 0$, gives
\begin{equation}
\label{eq:anytime-coco-FT-regret-bound}
    F_T(x) \leq \sqrt{2}\kappa_c G_f\sqrt{T} + \sqrt{2}\kappa_c G_g a_T + B_g v(T) M_T.
\end{equation}
Thus, by \eqref{eq:anytime-coco-lipschitz-bound} and \eqref{eq:anytime-coco-FT-regret-bound}, we have
\[
    \Regret_T^v = \sup_{x \in \Kcal_\safe^v} F_T(x)
    \leq \min\set{D G_f T,\ \sqrt{2}\kappa_c G_f\sqrt{T} + \sqrt{2}\kappa_c G_g a_T + B_g v(T) M_T}.
\]

\emph{Optimizing regret and $\CCV$ rates.}
Thus far in the proof, we have only assumed that $\delta_t > 0$ and $(\mu_t)_t$ is a nonincreasing, strictly positive sequence. We now derive sufficient conditions on $(\mu_t)_t$ to optimize the $\Regret_T^v$ and $\CCV_T$ rates.

Since we require $\delta_t = 2DG - \sqrt{2} \kappa_c G_g a_t > 0$ for all $t \in [T]$, a sufficient condition is to require $a_t \leq A$ for some $A > 0$ satisfying $\sqrt{2} \kappa_c G_g A < 2DG$, or equivalently, $\kappa_c G_g A < \sqrt{2} DG$. Define $\underline\delta := 2DG - \sqrt{2} \kappa_c G_g A$ so $\delta_t \geq \underline\delta > 0$.

Now, observe that for every $t \in \N$,
\[
    t \mu_t^2 \leq \sum_{\tau=1}^t \mu_\tau^2 = a_t^2 \leq A^2,
\]
so $\mu_t \leq A / \sqrt{t}$. Furthermore, observe that $N_t \leq N_1 t$. Thus,
\[
    M_T = \max_{t \in [T]} \frac{\mu_t N_t}{\delta_t}
    \leq \max_{t \in [T]} \frac{A N_1 t}{\sqrt{t} \underline\delta}
    = \frac{A N_1}{\underline\delta} \sqrt{T}.
\]
As long as $A$ is chosen independently of $T$, then we have
\[
    \Regret_T^v
    \leq \min\set{D G_f T,\ \sqrt{2}\kappa_c G_f\sqrt{T} + \sqrt{2}\kappa_c G_g A + \frac{A N_1 B_g v(T)}{\underline\delta} \sqrt{T} }
    = O(\sqrt{T}(1 + v(T))).
\]
For constraint violation, we have
\[
    \CCV_T \leq \frac{2DG}{\mu_T} \ln\frac{N_1 T}{\underline\delta}.
\]
Thus, to obtain $\CCV_T \leq \tilde{O}(\sqrt T)$, it suffices to have $\frac{1}{\mu_t} = \tilde{O}(\sqrt t)$.

In summary, we can obtain the desired rate bounds on $\Regret_T^v$ and $\CCV_T$ as long as
\[
    \sqrt{\sum_{t=1}^\infty \mu_t^2} \leq A \text{ for some $A$ satisfying } \kappa_c G_g A < \sqrt{2} DG,
    \quad\text{and}\quad
    \frac{1}{\mu_t} = \tilde{O}(\sqrt t).
\]

To simplify expressions (at the cost of looser bounds), we can fix a particular choice of $A = D / (\sqrt{2} \kappa_c)$, so $\underline\delta = 2DG - D G_g \geq DG$. Then, we have
\[
    \frac{N_1}{\underline\delta}
    \leq \frac{2DG + \sqrt{2} \kappa_c G_f + D G_f}{DG}
    \leq \frac{3DG + \sqrt{2} \kappa_c G}{DG}
    = 3 + \frac{\sqrt{2} \kappa_c}{D}.
\]
Using $\kappa_c \geq \sqrt{2} D$ for all $c > 0$, we have
\begin{align*}
    \Regret_T^v
    &\leq \sqrt{2} \kappa_c G_f \sqrt{T} + \sqrt{2}\kappa_c G_g A + \frac{A N_1 B_g v(T)}{\underline\delta} \sqrt{T} \\
    &\leq \sqrt{2} \kappa_c G_f \sqrt{T} + D G_g + \frac{D}{\sqrt{2} \kappa_c} \left( 3 + \frac{\sqrt{2} \kappa_c}{D} \right) B_g v(T) \sqrt{T} \\
    &\leq \sqrt{2} \kappa_c G (\sqrt{T} + 1) + \frac{5}{2} B_g v(T) \sqrt{T},
    \\
    \CCV_T
    &\leq \frac{2DG}{\mu_T} \ln\left( \left(3 + \frac{\sqrt{2} \kappa_c}{D}\right) T \right).
\end{align*}
\end{proof}

\paragraph{Choosing the parameter sequence $(\mu_t)_t$.}
\Cref{thm:anytime-coco-oco} gives sufficient conditions on $(\mu_t)_t$ to achieve the desired regret and safety bounds. Here, we present two choices of $(\mu_t)_t$ that satisfy these sufficient conditions.

First, we present an adaptation of the schedule from \citet{sarkar_optimal_2026}, which sets
\begin{equation}
\label{eq:anytime-coco-parameters}
    \mu_t := \frac{1}{4\sqrt{t}\sqrt{1 + \ln t}\left(1 + \ln(1 + \ln t)\right)},
    \qquad t \in \N.
\end{equation}
For a general learning rate scale $c$, consider the same form with a tunable prefactor,
\begin{equation}
\label{eq:anytime-coco-iterated-log-schedule}
    \mu_t := \frac{b}{\sqrt{t}\sqrt{1 + \ln t}\left(1 + \ln(1 + \ln t)\right)},
    \qquad t \in \N.
\end{equation}
Clearly, $\frac{1}{\mu_t} = \tilde{O}(\sqrt{t})$. Integral comparison with the substitution $z = 1 + \ln(1 + \ln u)$ gives
\begin{align*}
    \sum_{t=1}^\infty \mu_t^2
    &\leq b^2\left(1 + \int_1^\infty \frac{\diff u}{u(1 + \ln u)\left(1 + \ln(1 + \ln u)\right)^2}\right) \\
    &= b^2\left(1 + \int_1^\infty \frac{\diff z}{z^2}\right)
    = 2b^2.
\end{align*}
By \Cref{thm:anytime-coco-oco}, it suffices to choose $b > 0$ such that $2 b^2 \leq D^2 / (2 \kappa_c^2)$, or equivalently, $b \leq D/(2\kappa_c)$. This gives
\[
    \CCV_T \leq O\left(\sqrt{T}(1 + \ln T)^{3/2}\left(1 + \ln(1 + \ln T)\right)\right).
\]
In particular, $c = D/\sqrt{2}$ gives $\kappa_c = \sqrt{2}D$ and $D/(2\kappa_c) = 1/(2\sqrt{2}) > 1/4$, so the schedule \eqref{eq:anytime-coco-parameters} satisfies these conditions. Since $\sqrt{2}\kappa_c = 2D$ and $3 + \sqrt{2}\kappa_c/D = 5$, \Cref{thm:anytime-coco-oco} then gives
\[
    \Regret_T^v \leq 2DG(\sqrt{T} + 1) + \frac{5}{2} B_g v(T) \sqrt{T},
    \qquad
    \CCV_T \leq \frac{2DG}{\mu_T} \ln(5T).
\]
\Cref{alg:anytime-coco-conformal} is \Cref{alg:anytime-coco} with these choices, and \Cref{thm:convex-convex-sublinear-conformal} restates these bounds in the notation of \Cref{tab:notation-correspondence}.

Alternatively, we can also consider the sequence
\begin{equation}
\label{eq:anytime-coco-log-schedule}
    \mu_t := \frac{b}{\sqrt{t}(1 + \ln t)},
    \qquad t \in \N
\end{equation}
which is strictly positive and decreasing. Integral comparison gives
\[
    \sum_{t=1}^\infty \mu_t^2
    \leq b^2\left(1 + \int_1^\infty \frac{\diff u}{u(1 + \ln u)^2}\right)
    = 2b^2.
\]
As with the Sarkar-Sinha schedule, we can choose $b \leq D/(2\kappa_c)$ to satisfy the sufficient conditions of \Cref{thm:anytime-coco-oco}. This schedule then achieves
\[
    \CCV_T \leq O\left(\sqrt{T}(1 + \ln T)^2\right),
\]
which is a slightly worse rate than the Sarkar-Sinha schedule, but is simpler to implement and tune.

\subsection{Meta-algorithm for zero cumulative safety loss}
\label{sec:convex-meta-no-violation}

The tightening argument can be applied to any base online algorithm with uniform regret and cumulative safety loss bounds. For comparison with $\Kcal_\safe^v$, the base regret guarantee must allow the same mistake budget under the tightened constraints. The following theorem separates this requirement from the cost of tightening.

\begin{assumption}[Uniform base algorithm guarantees]
\label{as:meta-base}
Let the horizon $T \in \N$ be known, and let $v: \N \to \Z_+$ be a nondecreasing function. Let $G_f, G_g \geq 0$ be fixed constants. Let $\Acal$ be an online algorithm that takes a sequence of inputs $(f_t, g_t)_{t=1}^T$ and an absolute bound $B_g \geq 0$ on the safety losses such that $\abs{g_t(x)} \leq B_g$ for every $t \in [T]$ and $x \in \Kcal$. Let $\Acal$ generate a sequence of decisions $(x_t)_{t=1}^T \subseteq \Kcal$, which we denote by
\[
    (x_t)_{t=1}^T \leftarrow \Acal\left((f_t, g_t)_{t=1}^T, B_g\right).
\]
There exist known functions $A_T^v, B_T^v: \R_+ \to \R_+$ such that for every $B_g \geq 0$ and every sequence of objective and safety losses $(f_t,g_t)_{t=1}^T$ satisfying \Cref{as:general-oco,as:convex-safety-oco} with the same $G_f,G_g$ and safety loss bound $B_g$, the decisions $(x_t)_{t=1}^T$ generated by $\Acal\left((f_t, g_t)_{t=1}^T, B_g\right)$ satisfy
\[
    \Regret_T^v \leq A_T^v(B_g), \qquad
    \CSL_T \leq B_T^v(B_g).
\]
\end{assumption}

\begin{definition}[Whole-horizon constraint]
\label{def:max-shifted-constraint}
For $x \in \Kcal$, define the aggregate (whole-horizon) constraint
\[
    g(x) := \max_{t \in [T]} g_t(x).
\]
\end{definition}

By construction, $g(x) \leq 0$ if and only if $g_t(x) \leq 0$ for every $t \in [T]$, i.e., if and only if $x \in \Kcal_\safe$.

\begin{lemma}[The whole-horizon constraint is convex and Lipschitz]
\label{lemma:max-lipschitz}
Suppose \Cref{as:convex-safety-oco} holds. Then $g$ of \Cref{def:max-shifted-constraint} is convex and $G_g$-Lipschitz on $\Kcal$.
\end{lemma}
\begin{proof}
Each $g_t$, $t \in [T]$, is convex and $G_g$-Lipschitz on $\Kcal$ by \Cref{as:convex-safety-oco}. Apply \Cref{lemma:max-preserves-regularity}(i) and (ii) with $m = T$ and $\phi_t = g_t$.
\end{proof}

\begin{theorem}[Meta-algorithm for zero cumulative safety loss]
\label{thm:meta-no-violation}
Suppose \Cref{as:general-oco,as:convex-safety-oco} hold with safety loss bound $B_g$, and let $\Acal$ satisfy \Cref{as:meta-base} for the same $T,v,G_f,G_g$, with bounds $A_T^v, B_T^v$. Suppose a known margin $\bar\gamma > 0$ satisfies $\Kcal_{\bar\gamma} \neq \emptyset$ and $B_T^v(B_g + \bar\gamma) \leq \bar\gamma T$, where $\Kcal_{\bar\gamma} := \set{x \in \Kcal | g(x) \leq -\bar\gamma}$ for the whole-horizon constraint $g$ of \Cref{def:max-shifted-constraint}. Set
\[
    \gamma := \frac{B_T^v(B_g + \bar\gamma)}{T},
    \qquad
    g_t^\gamma(x) := g_t(x) + \gamma,
    \qquad t \in [T],\ x \in \Kcal,
\]
and run $(x_t)_{t=1}^T \leftarrow \Acal\left((f_t, g_t^\gamma)_{t=1}^T, B_g + \bar\gamma\right)$. Measured against the original safety losses $g_t$ and original comparator set $\Kcal_\safe^v$, the decisions $(x_t)_{t=1}^T$ satisfy
\begin{align*}
    \Regret_T^v
    &\leq A_T^v(B_g + \bar\gamma) + \frac{D G_f}{\bar\gamma} B_T^v(B_g + \bar\gamma), \\
    \CSL_T
    &\leq 0.
\end{align*}
\end{theorem}

\begin{proof}
We first verify that the base guarantees apply to the tightened problem. Since $0 \leq B_T^v(B_g + \bar\gamma) = \gamma T \leq \bar\gamma T$, dividing through by $T$ gives $0 \leq \gamma \leq \bar\gamma$. Each $g_t^\gamma$ is convex and has the same subgradients as $g_t$, so its subgradient bound remains $G_g$, and
\[
    \abs{g_t^\gamma(x)} \leq \abs{g_t(x)} + \gamma \leq B_g + \bar\gamma,
    \qquad \forall t \in [T],\ x \in \Kcal.
\]
Choose any $z \in \Kcal_{\bar\gamma}$. By definition of $\Kcal_{\bar\gamma}$, we have $g_t(z) \leq -\bar\gamma$ for every $t \in [T]$, and hence $g_t^\gamma(z) \leq 0$. Thus $z$ is always safe for the tightened losses $g_t^\gamma$, so \Cref{as:meta-base} applies to $(f_t,g_t^\gamma)_{t=1}^T$ with safety loss bound $B_g + \bar\gamma$. Define the tightened comparator set
\[
    \Kcal_{\safe,\gamma}^v
    := \Set{x \in \Kcal | \sum_{t=1}^T \one[g_t^\gamma(x) > 0] \leq v(T)}.
\]
The regret and cumulative safety loss guarantees in \Cref{as:meta-base}, measured using the tightened safety losses, give
\begin{align}
\label{eq:meta-shifted-regret}
    \sum_{t=1}^T f_t(x_t) - \inf_{y \in \Kcal_{\safe,\gamma}^v} \sum_{t=1}^T f_t(y)
    &\leq A_T^v(B_g + \bar\gamma), \\
\label{eq:meta-shifted-safety}
    \sum_{t=1}^T g_t^\gamma(x_t)
    &\leq B_T^v(B_g + \bar\gamma).
\end{align}

To convert the regret bound against $\Kcal_{\safe,\gamma}^v$ into a bound against $\Kcal_\safe^v$, fix any $x \in \Kcal_\safe^v$ and define a new comparator $y$ that is a convex combination of $x \in \Kcal_\safe^v \subseteq \Kcal$ and $z \in \Kcal_{\bar\gamma} \subseteq \Kcal$:
\[
    y := \left(1 - \frac{\gamma}{\bar\gamma}\right)x + \frac{\gamma}{\bar\gamma} z.
\]
Because $\gamma/\bar\gamma \in [0,1]$ and $\Kcal$ is convex, $y \in \Kcal$. On every round $t \in [T]$ with $g_t(x) \leq 0$, convexity of $g_t$ gives
\[
    g_t^\gamma(y)
    = g_t(y) + \gamma
    \leq \left(1 - \frac{\gamma}{\bar\gamma}\right) g_t(x) + \frac{\gamma}{\bar\gamma} g_t(z) + \gamma
    \leq 0 - \gamma + \gamma = 0.
\]
Consequently, $g_t^\gamma(y) > 0$ implies $g_t(x) > 0$, so
\[
    \sum_{t=1}^T \one[g_t^\gamma(y) > 0]
    \leq \sum_{t=1}^T \one[g_t(x) > 0]
    \leq v(T).
\]
Thus $y \in \Kcal_{\safe,\gamma}^v$, so \eqref{eq:meta-shifted-regret} gives
\begin{equation}
\label{eq:meta-regret-comparator}
    \sum_{t=1}^T \left(f_t(x_t) - f_t(y)\right) \leq A_T^v(B_g + \bar\gamma).
\end{equation}

To bound the cost of using $y$ as the comparator instead of $x$, note that $x,z \in \Kcal$ and $\diam(\Kcal) \leq D$ imply $\norm{z-x} \leq D$. Hence
\[
    \norm{y-x}
    = \frac{\gamma}{\bar\gamma} \norm{z-x}
    \leq \frac{D \gamma}{\bar\gamma}.
\]
By the $G_f$-Lipschitz property of each $f_t$ and \eqref{eq:meta-regret-comparator}, we obtain
\begin{align*}
    \sum_{t=1}^T \left(f_t(x_t) - f_t(x)\right)
    &= \sum_{t=1}^T \left(f_t(x_t) - f_t(y)\right)
        + \sum_{t=1}^T \left(f_t(y) - f_t(x)\right) \\
    &\leq A_T^v(B_g + \bar\gamma) + G_f T \norm{y-x} \\
    &\leq A_T^v(B_g + \bar\gamma) + \frac{D G_f}{\bar\gamma} \gamma T \\
    &= A_T^v(B_g + \bar\gamma) + \frac{D G_f}{\bar\gamma} B_T^v(B_g + \bar\gamma).
\end{align*}
This inequality holds for every $x \in \Kcal_\safe^v$, hence
\[
    \Regret_T^v
    = \sum_{t=1}^T  f_t(x_t) - \inf_{x \in \Kcal_\safe^v} \sum_{t=1}^T f_t(x)
    \leq A_T^v(B_g + \bar\gamma) + \frac{D G_f}{\bar\gamma} B_T^v(B_g + \bar\gamma).
\]
For cumulative safety loss, \eqref{eq:meta-shifted-safety} gives
\[
    \CSL_T
    = \sum_{t=1}^T g_t(x_t)
    = \sum_{t=1}^T g_t^\gamma(x_t) - \gamma T
    \leq B_T^v(B_g + \bar\gamma) - \gamma T = 0.
\]
\end{proof}

For fixed $D,G_f,B_g,\bar\gamma$, the transferred regret is $O(A_T^v(B_g + \bar\gamma) + B_T^v(B_g + \bar\gamma))$. In particular, sublinear base bounds at constraint bound $B_g + \bar\gamma$ remain sublinear, and $B_T^v(B_g + \bar\gamma) = o(T)$ ensures that the margin condition holds for all sufficiently large $T$. The theorem gives a known-horizon, terminal guarantee; it does not assert nonpositive cumulative safety loss at every earlier prefix of the same run.

\section{Regret Bounds for Monotone Safety Losses}
\label{app:monotone-scalar}

This appendix considers the setting where the safety losses $g_t$ are monotone. Notably, we do not require $g_t$ to be convex or Lipschitz. Importantly, this setting accommodates step functions of the form
\[
    g_t(x) = \one[x \geq c_t] - \alpha,
    \text{ for some threshold $c_t \in \R$ and constant $\alpha \in \R$},
\]
commonly used in online conformal prediction. To the best of our knowledge, this setting of monotone constraints without Lipschitz assumptions is new to the constrained online convex optimization literature.

We require the decision costs $f_t$ to remain convex and Lipschitz. We assume that the decision domain is a scalar interval $\Kcal = [0,D]$ for some $D > 0$. Considerations of multivariate decision domains ($\Kcal \subset \R^d$ with $d>1$) are left for future work.

We prove regret bounds against the comparator class $\Kcal_\safe^v$ of \eqref{eq:Kcal-safe}, whose members may violate constraints on at most $v(T)$ rounds. We establish a general proposition that first bounds regret and cumulative safety loss for arbitrary step sizes, buffers, and boundary budgets. We then use it to obtain sublinear bounds when the horizon is known.

\begin{assumption}[Monotone safety losses]
\label{as:monotone-scalar-oco}\hfill
\begin{enumerate}[nosep]
\item $\Kcal = [0,D]$ for some $D \in (0,\infty)$.
\item For every $t \in [T]$, the objective $f_t: \Kcal \to \R$ is convex and $G_f$-Lipschitz, where $G_f \in [0,\infty)$, and the observed subgradient $s_t \in \partial f_t(x_t)$ satisfies $\abs{s_t} \leq G_f$.
\item For every $t \in [T]$, the safety loss $g_t: \Kcal \to \R$ is nondecreasing: $g_t(x) \leq g_t(x')$ whenever $x,x' \in \Kcal$ and $x \leq x'$.
\item There is a constant $B_g \in [0,\infty)$ such that $g_t(x) \leq B_g$ for every $t \in [T]$ and $x \in \Kcal$.
\item The always-safe set is nonempty: $\Kcal_\safe \neq \emptyset$.
\end{enumerate}
\end{assumption}

\begin{lemma}[0 is always safe]
\label{lemma:zero-always-safe}
Suppose \Cref{as:monotone-scalar-oco} holds. Then $g_t(0) \leq 0$ for every $t \in [T]$.
\end{lemma}
\begin{proof}
Because $\Kcal_\safe$ is nonempty, there exists some $x^\star \in \Kcal_\safe \subseteq \Kcal$, so $x^\star \geq 0$. For every $t \in [T]$, monotonicity gives $g_t(0) \leq g_t(x^\star) \leq 0$.
\end{proof}

Recall from \Cref{app:proofs-intro} that $v: \N \to \Z_+$ is a nondecreasing mistake budget for the comparator, and we assume that $v$ is known. For $t \in \{0,1,\dotsc,T\}$ and $x \in \Kcal$, define the cumulative violation count of a comparator $x$ as
\[
    N_t(x) := \sum_{s=1}^t \one[g_s(x) > 0],
    \qquad N_0(x) := 0.
\]
Thus, $\Kcal_\safe^v = \set{x \in \Kcal | N_T(x) \leq v(T)}$.

\begin{algorithm}[t]
\caption{\BufOGD{}}
\label{alg:buffered-monotone-ogd}
\begin{algorithmic}[1]
\State \textbf{Input:} decision set $\Kcal = [0,D]$, step sizes $(\eta_t > 0)_{t \in \N}$, buffers $(\gamma_t > 0)_{t \in \N}$, nondecreasing budget $w: \N \to \Z_+$
\State \textbf{Initialize:} $b_1 = D$, $a_1 = [D-\gamma_1]_+$, $x_1 \in [0,a_1]$
\For{$t = 1,2,\dotsc$}
    \State Play $x_t$
    \State Observe $s_t \in \partial f_t(x_t)$ and $g_t: \Kcal \to \R$
    \State Set $b_{t+1} = \sup\Set{x \in \Kcal | N_t(x) \leq w(t)}$
    \State Set $a_{t+1} = [b_{t+1}-\gamma_{t+1}]_+$
    \State Update $x_{t+1} = \Pi_{[0,a_{t+1}]}(x_t-\eta_t s_t)$
\EndFor
\end{algorithmic}
\end{algorithm}

Our main algorithm for this setting is \Cref{alg:buffered-monotone-ogd}, whose key innovation is to use a buffered projection onto a safe boundary $b_{t+1}$. After every round $t$, the algorithm takes a gradient step $x_t - \eta_t s_t$, computes a safe boundary $b_{t+1}$, then projects the new iterate to be within the safe boundary. However, instead of using the safe boundary $b_{t+1}$ directly, our algorithm shrinks the feasible set by a buffer $\gamma_{t+1} > 0$. This buffer is crucial for controlling constraint violations.

Our algorithm also uses a nondecreasing boundary budget $w: \N \to \Z_+$, which may differ from $v$. This distinction is needed because a comparator $x \in \Kcal_\safe^v$ can spend all of its $v(T)$ violations before the horizon $T$. Requiring $N_t(x) \leq v(t)$ at every earlier round $t < T$ can exclude such a comparator $x$ from our algorithm's safe boundary. With a known horizon $T$, we use $w(t) = v(T)$ (\Cref{thm:monotone-scalar-violation}).

We now prove some useful properties of our algorithm.

\begin{lemma}[Properties of the safe boundary]
\label{lemma:boundary-properties}
Suppose \Cref{as:monotone-scalar-oco} holds and $w: \N \to \R_+$ is nondecreasing. The iterates $(x_t)_t$, $(a_t)_t$, and $(b_t)_t$ of \Cref{alg:buffered-monotone-ogd} satisfy:
\begin{enumerate}[nosep, label=(\roman*)]
\item $b_t$ is well-defined and $b_t \in [0,D]$ for every $t \in [T+1]$;
\item if $x \in \Kcal_\safe^v$ and $w(t) \geq v(T)$ for some $t \in [T]$, then $x \leq b_{t+1}$;
\item $x_t \in [0,a_t]$ for every $t \in [T+1]$.
\end{enumerate}
\end{lemma}
\begin{proof}
\textbf{(i)} \Cref{lemma:zero-always-safe} gives $N_t(0) = 0 \leq w(t)$. Hence the set defining $b_{t+1}$ is nonempty and bounded above by $D$, so its supremum belongs to $[0,D]$.

\textbf{(ii)} $N_t(x) \leq N_T(x) \leq v(T) \leq w(t)$, so $x$ belongs to the set that defines $b_{t+1}$.

\textbf{(iii)} The claim holds at initialization and is preserved by each projection.
\end{proof}

Our next result establishes regret and safety bounds for \Cref{alg:buffered-monotone-ogd} under general step sizes, buffers, and boundary budgets. We sketch the intuition for the result here.

For the regret bound, we split the horizon into two parts. On the first $\tau-1$ rounds where $w(t) < v(T)$, \Cref{lemma:boundary-properties}(ii) does not apply, so it is possible that the comparator $x \in \Kcal_\safe^v$ exceeds the ``safe'' boundary $b_{t+1}$ and is incorrectly deemed ``infeasible'' by our algorithm. On these rounds, we incur up to linear regret. On the remaining rounds, where $w(t) \geq v(T)$, the comparator is feasible ($x \leq b_{t+1}$) and we can use standard OGD analysis techniques to bound regret. However, it is possible that $x$ exceeds the buffered boundary $a_{t+1}$, so we cannot use the usual projection inequality. Instead, we compare to a buffered comparator $u_t := [x-\gamma_t]_+$ which is guaranteed to be in $[0, a_{t+1}]$. The final term in \eqref{eq:buffered-monotone-full-regret} represents the bounded movement penalty in the buffered comparator $u_t$ and vanishes when the buffers are constant.

For the safety bound, we count the number of violating rounds in groups of size $w(T)+1$. The $+1$ is included to account for the possibility that $w(T) = 0$.

\begin{proposition}[\BufOGD{} bounds]
\label{prop:buffered-monotone-general-bound}
Suppose \Cref{as:monotone-scalar-oco} holds. Run \Cref{alg:buffered-monotone-ogd} with a nondecreasing boundary budget $w: \N \to \Z_+$, nonincreasing positive step sizes $(\eta_t)_{t=1}^T$, and nonincreasing positive buffers $(\gamma_t)_{t=1}^{T+1}$. Suppose $w(T) \geq v(T)$, and define
\[
    \tau := \min\set{t \in [T] | w(t) \geq v(T)}.
\]
Then
\begin{equation}
\label{eq:buffered-monotone-full-regret}
    \Regret_T^v
    \leq D G_f(\tau-1) + \frac{D^2}{2\eta_T}
    + \frac{G_f^2}{2} \sum_{t=\tau}^T \eta_t
    + G_f \sum_{t=\tau}^T \gamma_t
    + \frac{D}{\eta_T} \min\{D, \gamma_{\tau} - \gamma_T\},
\end{equation}
and
\begin{equation}
\label{eq:buffered-monotone-violation}
\begin{aligned}
    |V| &\leq \left(w(T)+1\right) \frac{D-b_{T+1}}{\gamma_T} + w(T), \\
    \CSL_T &\leq \CCV_T \leq B_g |V|.
\end{aligned}
\end{equation}
\end{proposition}

\begin{proof}
We start by proving the regret bound. Fix $x \in \Kcal_\safe^v$. Since $f_t$ is $G_f$-Lipschitz, the regret on the first $\tau-1$ rounds is bounded by
\[
    \sum_{t=1}^{\tau-1} \left(f_t(x_t)-f_t(x)\right)
    \leq G_f \sum_{t=1}^{\tau-1} \abs{x_t-x}
    \leq DG_f(\tau-1).
\]
For $t \in \{\tau,\dotsc,T\}$, define $u_t := [x-\gamma_t]_+$. For this analysis, we will use $u_t$ as a comparator instead of $x$ directly. We can split
\[
    f_t(x_t)-f_t(x)
    = [f_t(x_t)-f_t(u_t)] + [f_t(u_t)-f_t(x)],
\]
then bound each term separately. The second term can be bounded directly by the Lipschitz property of $f_t$:
\[
    f_t(u_t) - f_t(x) \leq G_f \abs{u_t-x} \leq G_f \gamma_t.
\]
To bound the first term, note that $\gamma_{t+1} \leq \gamma_t$ by assumption, and $x \leq b_{t+1}$ by \Cref{lemma:boundary-properties}(ii). Consequently,
\[
    0 \leq u_t = [x-\gamma_t]_+
    \leq [b_{t+1}-\gamma_{t+1}]_+ = a_{t+1}.
\]
Since both $x_{t+1}, u_t \in [0, a_{t+1}]$, nonexpansiveness of projection onto $[0, a_{t+1}]$ gives
\begin{equation}
\label{eq:buffered-monotone-projection}
    \begin{aligned}
    \abs{x_{t+1}-u_t}^2
    &= \abs{\Pi_{[0,a_{t+1}]}(x_t - \eta_t s_t) - \Pi_{[0,a_{t+1}]}(u_t)}^2
    \leq \abs{x_t - \eta_t s_t - u_t}^2 \\
    &= (x_t-u_t)^2 - 2\eta_t s_t(x_t-u_t) + \eta_t^2 s_t^2.
    \end{aligned}
\end{equation}
Let $s_t \in \partial f_t(x_t)$, so $|s_t| \leq G_f$ by assumption. Then, by convexity of $f_t$, we have
\[
    f_t(x_t) - f_t(u_t)
    \leq s_t (x_t - u_t)
    \leq \frac{(x_t-u_t)^2-(x_{t+1}-u_t)^2}{2\eta_t} + \frac{\eta_t s_t^2}{2}
    \leq \frac{(x_t-u_t)^2-(x_{t+1}-u_t)^2}{2\eta_t} + \frac{G_f^2}{2}\eta_t,
\]
where the second inequality follows from rearranging \eqref{eq:buffered-monotone-projection}.

Now, we sum the squared-distance terms over $t \in \{\tau, \dotsc, T\}$. Set $c_t := 1/(2\eta_t)$ and define $c_{\tau-1} := 0$. Regrouping gives
\begin{align*}
    &\sum_{t=\tau}^T c_t\left((x_t-u_t)^2-(x_{t+1}-u_t)^2\right) \\
    &= \sum_{t=\tau}^T (c_t-c_{t-1})(x_t-u_t)^2
    + \sum_{t=\tau+1}^T c_{t-1} \left((x_t-u_t)^2-(x_t-u_{t-1})^2\right)
    - c_T (x_{T+1}-u_T)^2.
\end{align*}
Since $x_t,u_t \in [0,D]$, we can bound the first sum by
\[
    \sum_{t=\tau}^T (c_t-c_{t-1})(x_t-u_t)^2
    \leq D^2 \sum_{t=\tau}^T (c_t-c_{t-1})
    = D^2 c_T.
\]
For the second sum, observe that $(u_t)_t$ is nondecreasing and both $(u_t + u_{t-1}), 2x_t \in [0, 2D]$, so
\[
    (x_t-u_t)^2-(x_t-u_{t-1})^2
    = (u_t+u_{t-1}-2x_t) (u_t-u_{t-1})
    \leq 2D(u_t-u_{t-1}).
\]
Using $c_{t-1} \leq c_T$ and dropping the nonpositive final term gives
\[
    \sum_{t=\tau}^T
    \frac{(x_t-u_t)^2-(x_{t+1}-u_t)^2}{2\eta_t}
    \leq \frac{D^2}{2\eta_T} + \frac{D}{\eta_T}(u_T-u_\tau).
\]
The map $z \mapsto [z]_+$ is nondecreasing and 1-Lipschitz. Hence
\[
    0 \leq u_T-u_\tau
    \leq \min\{D,\gamma_\tau-\gamma_T\}.
\]
Putting everything together, we have
\[
    \sum_{t=\tau}^T \left(f_t(x_t)-f_t(x)\right)
    \leq \frac{D^2}{2\eta_T}
    + \frac{D}{\eta_T} \min\{D, \gamma_\tau - \gamma_T\}
    + \frac{G_f^2}{2} \sum_{t=\tau}^T \eta_t
    + G_f \sum_{t=\tau}^T \gamma_t.
\]
Adding in the first $\tau-1$ rounds and taking the supremum over $x \in \Kcal_\safe^v$ proves \eqref{eq:buffered-monotone-full-regret}.

Next, we prove the safety bound by counting the number of violating rounds among each group $S \subseteq V$ of $q := w(T)+1$ rounds, so $|S| = q$. Define $\bar{x} := \max_{t \in S} x_t$ as the largest decision among the group. Then, for any decision $y \in [\bar{x}, D]$ and $t \in S$, monotonicity of $g_t$ gives $g_t(y) \geq g_t(x_t) > 0$. Therefore, for every $t \in [T+1]$ with $t > \max S$, we have
\[
    N_{t-1}(y) \geq q = w(T) + 1 > w(t-1).
\]
Hence, $y$ does not belong to the set defining $b_t$, so $b_t \leq \bar{x}$ for every $t \in [T+1]$ with $t > \max S$.

Enumerate $V = \{t_1,\dotsc,t_{|V|}\}$ with $t_1 < \dotsb < t_{|V|}$, and set $J := \floor{|V|/q}$. For $j \in [J]$, divide the first $Jq$ rounds of $V$ into $J$ consecutive groups of $q$ rounds each:
\[
    S_j := \{t_{(j-1)q+1},\dotsc,t_{jq}\}, \qquad
    \bar{x}_j := \max_{t \in S_j} x_t.
\]
For $j \in \{2, \dotsc, J\}$, the argument above shows that $b_t \leq \bar{x}_{j-1}$ for every $t \in S_j$. For the $j=1$ case, define $\bar{x}_0 := D$, so that the inequality $b_t \leq \bar{x}_{j-1} = \bar{x}_0 = D$ holds for all $t \in S_1$. Thus, for every $j \in [J]$, we have $b_t \leq \bar{x}_{j-1}$ for all $t \in S_j$.

Next, observe that for every $t \in V$, we have $x_t > 0$ by \Cref{lemma:zero-always-safe}. Thus, $a_t > 0$, and since $(\gamma_t)_t$ is nonincreasing, we have
\[
    x_t \leq a_t
    = b_t - \gamma_t
    \leq b_t - \gamma_T.
\]
In particular, for every $j \in [J]$, consider $t_j^\star := \argmax_{t \in S_j} x_t$, so $\bar{x}_j = x_{t_j^\star}$. Then $t_j^\star \in V$ and $t_j^\star \in S_j$, so the above inequality gives
\[
    \bar{x}_j \leq b_{t_j^\star} - \gamma_T
    \leq \bar{x}_{j-1} - \gamma_T
    \leq D - j \gamma_T.
\]

If $J \geq 1$, then $b_{T+1} \leq \bar{x}_J \leq D - J \gamma_T$, which rearranges to
\[
    J \leq \frac{D - b_{T+1}}{\gamma_T}.
\]
If $J = 0$, the inequality still holds because $b_{T+1} \leq D$. In either case, at most $q-1$ rounds remain within the horizon $T$ after the $J$ groups, so we can bound
\[
    |V| \leq Jq + q - 1
    \leq q \frac{D - b_{T+1}}{\gamma_T} + q - 1
    \leq \left(w(T) + 1\right) \frac{D - b_{T+1}}{\gamma_T} + w(T),
\]
giving the desired result.

Finally, $[g_t(x_t)]_+ \leq B_g \cdot \one[t \in V]$ for every $t \in [T]$. Summing over $t \in [T]$ gives
\[
    \CSL_T
    \leq \CCV_T = \sum_{t=1}^T [g_t(x_t)]_+
    \leq B_g |V|.
\]
\end{proof}

\begin{theorem}[Monotone scalar safety loss, known horizon]
\label{thm:monotone-scalar-violation}
Suppose \Cref{as:monotone-scalar-oco} holds and $G_f>0$. If $T$ and $v(T)$ are known in advance, run \Cref{alg:buffered-monotone-ogd} with $w(t)=v(T)$ for every $t\in[T]$ and constant schedules
\[
    \eta_t=\eta:=\frac{D}{G_f\sqrt T},
    \qquad \gamma_t=\gamma>0.
\]
Then
\begin{equation}
\label{eq:scalar-known-horizon-bounds}
\begin{aligned}
    \Regret_T^v &\leq DG_f\sqrt T+G_f\gamma T, \\
    \CSL_T &\leq \CCV_T
    \leq B_g\left(\frac{D(v(T)+1)}{\gamma}+v(T)\right).
\end{aligned}
\end{equation}
In particular, the choice $\gamma=D\sqrt{(v(T)+1)/T}$ gives
\begin{align*}
    \Regret_T^v
    &\leq D G_f \sqrt{T} + D G_f \sqrt{T(v(T)+1)}
    = O\left(\sqrt{T(v(T)+1)}\right), \\
    \CSL_T
    &\leq \CCV_T \leq B_g \sqrt{T(v(T)+1)} + B_g v(T)
    = O\left( \sqrt{T(v(T)+1)} + v(T) \right).
\end{align*}
Both upper bounds are sublinear whenever $v(T)=o(T)$. If $G_f=0$, every $f_t$ is constant, so $\Regret_T^v=0$ and the safety bound holds for any positive step sizes.
\end{theorem}
\begin{proof}
Since $w(t)=v(T)$, we have $\tau=1$. Constant buffers give $\gamma_\tau - \gamma_T = 0$. Substituting into \eqref{eq:buffered-monotone-full-regret} yields
\[
    \Regret_T^v
    \leq \frac{D^2}{2\eta} + \frac{G_f^2\eta T}{2} + G_f \gamma T
    = D G_f \sqrt{T} + G_f \gamma T.
\]
Using $D-b_{T+1}\leq D$ in \eqref{eq:buffered-monotone-violation} proves the safety bound in \eqref{eq:scalar-known-horizon-bounds}.
\end{proof}

\Cref{thm:main-scalar-violation} is the restatement of \Cref{thm:monotone-scalar-violation} in online CRC notation.

\section{Extension to OCE risk measures}
\label{app:oce}

This appendix extends the algorithms of \Cref{app:convex-safety,app:monotone-scalar} to control the empirical optimized certainty equivalent (OCE) of the realized safety losses \citep{ben-tal_expected_1986,bental2007oldnew}. 
\Cref{thm:main-oce-convex} follows from \Cref{cor:oce-anytime-coco}, and its proof is given directly after the proof of that corollary; \Cref{cor:oce-buffered-monotone} is the monotone result cited in \Cref{sec:main-results:oce}.
Both corollaries combine the OCE meta-theorem (\Cref{thm:oce-meta}) with a transfer lemma that bounds its comparator cost, \Cref{lemma:oce-transfer-convex} for \AnyCOCO{} and \Cref{lemma:oce-transfer-monotone} for \BufOGD{}.
\Cref{sec:oce-setup} collects the definitions and assumptions, \Cref{sec:oce-meta} gives the meta-algorithm and states \Cref{thm:oce-meta}, and \Cref{sec:oce-instances} derives the two corollaries.
The remaining subsections prove \Cref{thm:oce-meta}, prove the transfer lemmas (\Cref{sec:oce-transfer}), and treat three special cases: a fixed threshold, which gives OCE control while preserving the original safety constraints; CVaR and the mean; and the maximum of several safety losses.

\subsection{Setup}
\label{sec:oce-setup}

We use the OCO notation of \Cref{app:proofs-intro} and work with the shifted safety loss $g_t = L_t - \alpha$ as in \Cref{tab:notation-correspondence}.
We shift the threshold by the same amount, writing $s_t = \sigma_t - \alpha$ for the threshold $\sigma_t$ in \Cref{sec:main-results:oce}.
Thus the safety target $\alpha$ in the original notation corresponds to zero in this appendix.
We write $C_{\min}$ and $C_{\max}$ for lower and upper bounds on $g_t$.
Taking $C_{\min} = -B_L - \alpha$ and $C_{\max} = B_L - \alpha$ makes the set $S_\gamma$ in \eqref{def:surrogate-margin} the translate by $-\alpha$ of the set $S_\gamma$ in \Cref{sec:main-results:oce}; any interval $S$ containing all values of $g_t$ may be used instead, as in \Cref{app:experiments}.
The next definition writes the OCE in terms of a threshold loss and defines the surrogate safety loss, the shifted form of the main-text surrogate \eqref{eq:oce-surrogate} that the base algorithm receives.

\begin{definition}[Empirical OCE and surrogate safety loss]
\label{def:oce-oco}
Let $\phi: \R \to \R$ satisfy the conditions of \Cref{def:oce-informal}.
For a loss $r\in\R$ and a threshold $s\in\R$, define the threshold loss 
$$
\omega_\phi(r,s) := s + \phi(r - s).
$$ 
For $(r_1,\dotsc,r_T) \in \R^T$, the empirical OCE is
$$
    \OCE_\phi(r_{1:T}) := \inf_{s \in \R} \frac{1}{T} \sum_{t=1}^T \omega_\phi(r_t,s).
$$
Given an online threshold $s_t \in \R$ on round $t \in [T]$, we define the surrogate safety losses
$$
g_t^\phi(x) := \omega_\phi\left(g_t(x),s_t\right) = s_t + \phi\left(g_t(x) - s_t\right),
    \qquad x \in \Kcal.
$$
\end{definition}

The empirical OCE agrees with \Cref{def:oce-informal}. 

To return to the original safety losses in the conformal notation, set $\sigma=s+\alpha$. This leaves the residual unchanged and adds $\alpha$ to the threshold loss:
$$
\omega_\phi(L_t(x_t),s+\alpha)
=\alpha+\omega_\phi(g_t(x_t),s).
$$

Averaging over time and minimizing over the threshold $s \in \R$ yields
\begin{equation}
\label{eq:oce-translation}
\OCE_\phi\left(L_1(x_1),\dotsc,L_T(x_T)\right) = \alpha + \OCE_\phi\left(g_1(x_1),\dotsc,g_T(x_T)\right).
\end{equation}
To bound the OCE of the original safety losses, we bound the OCE of the shifted losses and add $\alpha$.

The analysis needs every residual $r - s$ of the threshold loss to stay in a fixed interval on which $\phi$ has bounded slope.
Item~(1) of the next assumption requires $C_{\min}$ and $C_{\max}$ to bound $g_t(x)$ for every round and decision; since the thresholds are also chosen between these bounds, every residual lies in a fixed interval.
Item~(2) adds to the conditions of \Cref{def:oce-informal} a bound on the subgradients of $\phi$ over that interval.
\Cref{lemma:oce-surrogate} uses both items to bound the surrogate losses and their Lipschitz constants, and \Cref{lemma:oce-threshold} uses them to bound the threshold subgradients.

\begin{assumption}[Bounded safety losses and OCE disutility]
\label{as:oce-disutility-oco}\hfill
\begin{enumerate}[nosep]
\item There are constants $C_{\min} \leq C_{\max}$ such that $g_t(x) \in S := [C_{\min},C_{\max}]$ for all $t \in [T]$ and $x \in \Kcal$. Write $D_S := C_{\max} - C_{\min}$ and $I := [-D_S,D_S]$, so that $r - s \in I$ whenever $r,s \in S$.
\item The disutility $\phi: \R \to \R$ is convex and nondecreasing, with $\phi(0) = 0$ and $1 \in \partial\phi(0)$. There is a constant $G_\phi < \infty$ such that every subgradient of $\phi$ at a point in $I$ belongs to $[0,G_\phi]$.
\end{enumerate}
\end{assumption}

In the monotone setting, \Cref{as:monotone-scalar-oco} requires only an upper bound on $g_t$. The adaptive threshold update also uses a uniform lower bound so that the threshold interval $S$ can be fixed before the run.
Since $\phi(0)=0$ and $1\in\partial\phi(0)$, we have
\begin{equation}
\label{eq:phi-above-identity}
    \phi(u) \geq u
    \qquad \forall u \in \R.
\end{equation}

\paragraph{Safety margin.}

The base algorithm counts violations using the surrogate constraint $g_t^\phi(x)\leq 0$.
A decision that satisfies $g_t(x)\leq 0$ may still violate this surrogate constraint. 
To address this, we restrict the thresholds so that any decision that is safe by a prescribed margin also satisfies the surrogate constraint.

A decision meets a margin $\gamma>0$ on round $t$ if
$g_t(x)\leq-\gamma$. To ensure that such a decision also satisfies the surrogate constraint, it is enough to test the threshold at $-\gamma$, the largest loss that meets the margin. Define 
\begin{equation}
\label{def:surrogate-margin}
    S_\gamma
    := \set{s \in S | \omega_\phi(-\gamma,s) \leq 0}.
\end{equation}
    
\Cref{lemma:oce-restricted-thresholds} shows that this test suffices: for every threshold $s_t \in S_\gamma$, a decision with $g_t(x) \leq -\gamma$ satisfies $g_t^\phi(x) \leq 0$, which is \eqref{eq:oce-margin-safe}.
The lemma also shows that $S_\gamma$, when nonempty, is a compact interval; we write $W_\gamma$ for its width.

The base algorithms require a single decision that is safe on every round. We impose a strict margin on that decision so it remains safe under the surrogate constraints.
\Cref{sec:oce-transfer} also relies on this strictly feasible decision to construct comparators that meet the margin.

\begin{assumption}[Strict feasibility]
\label{as:oce-strict-feasibility}
There exist $z \in \Kcal$ and $\bar\gamma > 0$ such that $g_t(z) \leq -\bar\gamma$ for every $t \in [T]$.
\end{assumption}

For $0<\gamma\leq\bar\gamma$, \eqref{eq:oce-margin-safe} gives $g_t^\phi(z)\leq 0$ on every round when $s_t\in S_\gamma$.
The interval $S_\gamma$ is nonempty whenever $-\gamma \in S$, since $\omega_\phi(-\gamma,-\gamma) = -\gamma < 0$. Under \Cref{as:oce-strict-feasibility}, we have $C_{\min} \leq -\bar\gamma \leq -\gamma$, so $C_{\max}\geq-\gamma$ is sufficient.
In particular, $C_{\max}\geq 0$ ensures that $S_\gamma$ is nonempty for every $\gamma\in(0,\bar\gamma]$.

Let $v:\N\to\Z_+$ be nondecreasing. We first compare against fixed
decisions that meet the margin on all but at most $v(T)$ rounds.
Their comparator class is
$$
    \Kcal_{\safe,\gamma}^v
    := \Set{x \in \Kcal |
        \sum_{t=1}^T \one[g_t(x) > -\gamma] \leq v(T)}.
$$
By \eqref{eq:oce-margin-safe}, each of these decisions violates the
surrogate constraint on at most $v(T)$ rounds. Since
$\Kcal_{\safe,\gamma}^v\subseteq\Kcal_\safe^v$, imposing the margin
can raise the best comparator cost. We measure that increase by
\begin{equation}
\label{def:oce-cost-diff}
    E_T^v(\gamma)
    := \inf_{y \in \Kcal_{\safe,\gamma}^v} \sum_{t=1}^T f_t(y)
       - \inf_{x \in \Kcal_\safe^v} \sum_{t=1}^T f_t(x).
\end{equation}
    
For $0<\gamma\leq\bar\gamma$, both classes contain $z$. The decision
costs are Lipschitz on the bounded set $\Kcal$, so both infima are
finite and $E_T^v(\gamma)\geq 0$. \Cref{sec:oce-transfer} bounds
this increase.

\paragraph{Constants.}
The meta-algorithm, its guarantee, and the instance bounds use the constants
$$
    \bar{C} := \max\{\abs{C_{\min}},\abs{C_{\max}}\},
    \qquad
    B_g^\phi := \bar{C} + G_\phi D_S,
    \qquad
    G_g^\phi := G_\phi G_g,
    \qquad
    \bar{G}_\phi := \max\{1,G_\phi - 1\},
$$
where $G_g$ is the Lipschitz bound of \Cref{as:convex-safety-oco} in the convex setting.
For thresholds in $S$, \Cref{lemma:oce-surrogate} shows that $B_g^\phi$ bounds the surrogate safety losses and, in the convex setting, that $G_g^\phi$ is their Lipschitz constant.
Since every subgradient $\delta$ of $\phi$ at a point of $I$ lies in $[0,G_\phi]$, we have $\abs{1-\delta} \leq \bar{G}_\phi$, which bounds the subgradients of the threshold loss used by the threshold update in \Cref{sec:oce-meta}.

\subsection{The OCE meta-algorithm and its guarantee}
\label{sec:oce-meta}
This subsection presents a meta-algorithm for controlling the empirical OCE while bounding decision regret. 
On round $t$, a base algorithm $\Acal$ chooses $x_t$ and receives the decision cost $f_t$ and the surrogate safety loss $g_t^\phi$ defined using the current threshold $s_t$. 
The meta-algorithm then uses the realized safety loss $r_t:=g_t(x_t)$ to choose the next threshold $s_{t+1}$. 
The reduction must compare the surrogate sum under these online thresholds with the minimum over common thresholds, and it must keep suitable comparators feasible for the surrogate constraints.

The OCE minimizes over a common threshold $s$ for all rounds.
Thus, for any fixed $s$, its definition gives
$$
    T\cdot\OCE_\phi(r_{1:T})
    \leq \sum_{t=1}^T \omega_\phi(r_t,s).
$$
Any fixed threshold, such as the choice $s = 0$ discussed at the end of this appendix, therefore gives a valid bound, but the minimizing threshold depends on the full loss sequence.
The meta-algorithm instead learns the threshold online, so that its surrogate sum is compared with the minimum over common thresholds rather than with the total threshold loss at one threshold fixed in advance.
Because it uses a sequence of thresholds $s_1,\dotsc,s_T$, its surrogate sum can be smaller than this minimum. 
We design the threshold update to limit how far below that minimum the sum can fall. 
Specifically, we show that
$$
T\cdot\OCE_\phi(r_{1:T})\leq
\sum_{t=1}^T\omega_\phi(r_t,s_t)+O(\sqrt{T}).
$$
The base algorithm bounds the signed surrogate sum on the right. The inequality therefore gives an upper bound on the OCE.

For the second requirement, the thresholds are restricted to $S_\gamma$ (\Cref{sec:oce-setup}), so that a decision that meets the margin $\gamma$ also satisfies the surrogate constraint.
We first bound regret against comparators that meet this margin on all but $v(T)$ rounds, and then bound the additional regret of comparing against the original class $\Kcal_\safe^v$.
The paragraphs below present the threshold update (\Cref{alg:oce-meta}); \Cref{lemma:oce-threshold} proves its guarantee.
\Cref{thm:oce-meta} combines them with uniform base guarantees.

\paragraph{Threshold update.}

We choose the threshold by follow-the-regularized-leader (FTRL) over $S_\gamma$. After observing $r_t$, we choose $s_{t+1}$ by minimizing the sum of the threshold losses through round $t$ plus a quadratic penalty centered at the midpoint $s_0$ of $S_\gamma$.
The penalty is scaled by $G_t$, which tracks the sum of squared threshold subgradients as in AdaGrad \citep{duchi_adaptive_2011}.

If $\delta_t\in\partial\phi(r_t-s_t)$, then $1-\delta_t$ is a subgradient of the threshold loss $\omega_\phi(r_t,\cdot)$ at $s_t$. 
Since
$r_t,s_t\in S$, the residual $r_t-s_t$ lies in $I$ and
$0\leq\delta_t\leq G_\phi$. Hence
$$
    \abs{1-\delta_t}\leq\bar{G}_\phi
    :=\max\{1,G_\phi-1\}.
$$
The update extends the CVaR threshold rule of
\citet[Section~2.4]{chen_adversarially_2026} to a general disutility
$\phi$ and a threshold interval of width $W_\gamma$.

We write $\Acal()$ for the initial decision returned by the base algorithm and $\Acal(f_t,g_t^\phi)$ for its next decision after receiving the required feedback for these losses. Each call updates the same running instance of $\Acal$.

\begin{algorithm}[t]
\caption{OCE meta-algorithm}
\label{alg:oce-meta}
\begin{algorithmic}[1]
\State \textbf{Input:} base algorithm $\Acal$, disutility $\phi$, constants $C_{\min},C_{\max},G_\phi$ of \Cref{as:oce-disutility-oco}, margin $\gamma>0$ with $S_\gamma\neq\emptyset$
\State \textbf{Initialize:} initialize $\Acal$ and set $x_1 = \Acal()$; set $s_0$ to the midpoint of $S_\gamma$, $s_1=s_0$, and $G_0=\bar{G}_\phi$
\State \textbf{Convention:} if $W_\gamma=0$, keep $s_t=s_0$ and omit the threshold minimization
\For{$t=1,2,\dotsc$}
    \State Submit $x_t$
    \State Observe the required feedback from $f_t$ and $g_t$ and set $r_t=g_t(x_t)$
    \State Choose $\delta_t\in\partial\phi(r_t-s_t)$
    \State Compute $g_t^\phi(x)=s_t+\phi(g_t(x)-s_t)$
    \State Set $x_{t+1} = \Acal(f_t,g_t^\phi)$
    \State Set $G_t=\sqrt{G_{t-1}^2+(1-\delta_t)^2}$
    \State Update $s_{t+1}\in\argmin_{s\in S_\gamma}\left\{\sum_{u=1}^t\omega_\phi(r_u,s)+\frac{G_t}{W_\gamma}(s-s_0)^2\right\}$
\EndFor
\end{algorithmic}
\end{algorithm}

The threshold $s_t$ is chosen from past feedback, before $r_t$ is observed.
Once the round's feedback arrives, $\Acal$ receives the surrogate value $s_t + \phi(r_t - s_t)$.
In the convex setting, if the feedback supplies $q_t\in\partial g_t(x_t)$, we pass $\delta_t q_t$ as a surrogate subgradient by \Cref{lemma:oce-surrogate}(iv). 
If $\Acal$ requires full-function feedback, we pass the function $x\mapsto s_t+\phi(g_t(x)-s_t)$. The threshold update then uses $r_t$ to choose $s_{t+1}$ for the next round.

\paragraph{Base algorithm guarantees.}
The OCE reduction constructs surrogate safety losses using thresholds learned during the run. 
We therefore need the base algorithm's guarantees to hold for every loss sequence with the surrogate bounds $B_g^\phi$ and, in the convex setting, $G_g^\phi$. This is the same uniformity requirement used in \Cref{as:meta-base}.

\begin{assumption}[Uniform base algorithm guarantees]
\label{as:oce-base}
Fix a horizon $T \in \N$, a nondecreasing budget $v: \N \to \Z_+$, and either \Cref{as:general-oco,as:convex-safety-oco} or \Cref{as:monotone-scalar-oco} as the base assumptions.
Let $\Acal$ be a deterministic online algorithm whose decision $x_t \in \Kcal$ depends only on feedback from rounds $1,\dotsc,t-1$.

There are bounds $A_T^v,B_T^v \in \R$ such that, for every loss sequence $(f_t',g_t')_{t=1}^T$ satisfying the chosen base assumptions with $B_g^\phi$ in place of $B_g$ and, in the convex case, $G_g^\phi$ in place of $G_g$, the decisions of algorithm $\Acal$ satisfy
\[
    \Regret_T^v \leq A_T^v,
    \qquad
    \CSL_T \leq B_T^v.
\]
All other constants in the base assumptions remain unchanged. The bounds are independent of the loss sequence, and regret and cumulative safety loss are evaluated on $(f_t',g_t')_{t=1}^T$.
\end{assumption}

\begin{theorem}[OCE meta-theorem]
\label{thm:oce-meta}
Fix $T \in \N$ and a nondecreasing $v: \N \to \Z_+$. Suppose \Cref{as:oce-disutility-oco,as:oce-strict-feasibility} hold and $(f_t,g_t)_{t=1}^T$ satisfies either \Cref{as:general-oco,as:convex-safety-oco} or \Cref{as:monotone-scalar-oco}. Let $\Acal$ satisfy \Cref{as:oce-base} for the same base assumptions, horizon $T$, and budget $v$, with bounds $A_T^v,B_T^v$.

Run \Cref{alg:oce-meta} with base algorithm $\Acal$ and margin $\gamma \in (0,\bar\gamma]$ such that $S_\gamma \neq \emptyset$. Its decisions satisfy
\begin{align*}
    \sum_{t=1}^T f_t(x_t) - \inf_{y \in \Kcal_{\safe,\gamma}^v} \sum_{t=1}^T f_t(y) &\leq A_T^v, \\
    \Regret_T^v &\leq A_T^v + E_T^v(\gamma), \\
    \OCE_\phi\left(g_1(x_1),\dotsc,g_T(x_T)\right)
    &\leq \frac{B_T^v}{T} + \frac{W_\gamma \bar{G}_\phi}{4\sqrt{T}}.
\end{align*}
In the conformal notation of \Cref{tab:notation-correspondence}, with $\lambda_t = x_t$,
\[
    \OCE_\phi\left(L_1(\lambda_1),\dotsc,L_T(\lambda_T)\right) \leq \alpha + \frac{B_T^v}{T} + \frac{W_\gamma \bar{G}_\phi}{4\sqrt{T}}.
\]
\end{theorem}

We prove \Cref{thm:oce-meta} after \Cref{sec:oce-instances}, together with the lemmas it uses.

The reduction introduces two additional terms.
The OCE bound adds a threshold error $W_\gamma\bar G_\phi/(4\sqrt{T})$, which is at most $D_S\bar G_\phi/(4\sqrt{T})$.
The regret bound adds the comparator cost $E_T^v(\gamma)$ incurred by imposing the safety margin.
This cost need not be sublinear for fixed $\gamma$. 

For a fixed margin, the reduction is anytime if both the base algorithm and the threshold update are horizon independent and their guarantees hold at every horizon. 
Under these conditions, \Cref{thm:oce-meta} applies to every prefix of the same run.
Choosing a single margin $\gamma$ as a function of the terminal horizon $T$ instead requires that horizon to be known in advance.

\subsection{Instances: \OCEACOCO{} and OCE \BufOGD{}}
\label{sec:oce-instances}

We now instantiate the OCE construction with \AnyCOCO{} and \BufOGD{}.
Both algorithms use the surrogate safety loss $g_t^\phi(x) = s_t + \phi(g_t(x) - s_t)$ and update the threshold $s_t$ from the observed safety losses.
We give their explicit updates and derive their regret and OCE bounds from \Cref{thm:oce-meta}.

Throughout this subsection, $s_t$ denotes the threshold and $r_t = g_t(x_t)$ denotes the realized safety loss.
We write $\zeta_t \in \partial f_t(x_t)$ and $q_t \in \partial g_t(x_t)$ for subgradients, and $\hat{\zeta}_t$ for the combined gradient used by \AnyCOCO{}.
We denote the buffers in \BufOGD{} by $\varepsilon_t$ to distinguish them from the safety margin $\gamma$.

\paragraph{\OCEACOCO{}.}
\Cref{alg:oce-anytime-coco} applies \AnyCOCO{} to the surrogate safety losses.
By \Cref{lemma:oce-surrogate}(iv), these losses have Lipschitz bound $G_g^\phi = G_\phi G_g$ and admit the subgradient $\delta_t q_t$, where $\delta_t \in \partial\phi(r_t - s_t)$.
The algorithm therefore uses the common Lipschitz bound $G^\phi := \max\{G_f,G_\phi G_g\}$.
It requires the same local value and subgradient feedback as the base algorithm; the threshold update uses the observed safety losses $r_1,\dotsc,r_t$.

\begin{algorithm}[t]
\caption{\OCEACOCO{}}
\label{alg:oce-anytime-coco}
\begin{algorithmic}[1]
\State \textbf{Input:} decision set $\Kcal$ with $\diam(\Kcal) \leq D$, Lipschitz bounds $G_f,G_g \geq 0$ with $\max\{G_f,G_g\} > 0$, disutility $\phi$, constants $C_{\min},C_{\max},G_\phi$ of \Cref{as:oce-disutility-oco}, margin $\gamma > 0$ with $S_\gamma \neq \emptyset$
\State \textbf{Parameters:} $G^\phi = \max\{G_f,G_\phi G_g\}$, $\mu_t$ from \eqref{eq:anytime-coco-parameters}, with $\mu_0 = \mu_1$
\State \textbf{Initialize:} fix any $x_1 \in \Kcal$; set $Q_0 = 0$, $s_0 =$ midpoint of $S_\gamma$, $s_1 = s_0$, $G_0 = \bar{G}_\phi$
\State \textbf{Convention:} if $W_\gamma = 0$, keep $s_t = s_0$ and omit the threshold minimization
\For{$t = 1,2,\dotsc$}
    \State Submit $x_t$
    \State Observe $r_t = g_t(x_t)$, and choose $\zeta_t \in \partial f_t(x_t)$, $q_t \in \partial g_t(x_t)$, and $\delta_t \in \partial\phi(r_t - s_t)$
    \State Compute $g_t^\phi(x_t) = s_t + \phi(r_t - s_t)$; set $q_t^+ = \delta_t q_t$ if $g_t^\phi(x_t) > 0$, and $q_t^+ = 0$ otherwise
    \State Update $Q_t = \frac{\mu_{t-1}}{\mu_t} Q_{t-1} + \frac{[g_t^\phi(x_t)]_+}{2DG^\phi}$ and set $w_t = \mu_t e^{\mu_t Q_t}$
    \State Set $\hat{\zeta}_t = \frac{\zeta_t + w_t q_t^+}{2DG^\phi}$
    \State Set $\eta_t = \frac{D}{\sqrt{2\sum_{\tau=1}^t \norm{\hat{\zeta}_\tau}^2}}$ if the denominator is positive, and $\eta_t = 0$ otherwise
    \State Update $x_{t+1} = \Pi_\Kcal\left[x_t - \eta_t \hat{\zeta}_t\right]$
    \State Set $G_t = \sqrt{G_{t-1}^2 + (1 - \delta_t)^2}$
    \State Update $s_{t+1} \in \argmin_{s \in S_\gamma} \left\{\sum_{u=1}^t \omega_\phi(r_u,s) + \frac{G_t}{W_\gamma}(s - s_0)^2\right\}$
\EndFor
\end{algorithmic}
\end{algorithm}

\begin{corollary}[\OCEACOCO{}]
\label{cor:oce-anytime-coco}
Suppose \Cref{as:general-oco,as:convex-safety-oco,as:oce-disutility-oco,as:oce-strict-feasibility} hold with $G^\phi := \max\{G_f,G_\phi G_g\} > 0$.
Let $v: \N \to \Z_+$ be nondecreasing and $\gamma \in (0,\bar\gamma]$ with $S_\gamma \neq \emptyset$. 
Then \Cref{alg:oce-anytime-coco} satisfies
\begin{align*}
    \Regret_T^v
    &\leq 2 D G^\phi (\sqrt{T} + 1) + \frac{5}{2} B_g^\phi \sqrt{T} v(T) + \frac{D G_f}{\bar\gamma} \gamma T, \\
    \OCE_\phi\left(g_1(x_1),\dotsc,g_T(x_T)\right)
    &\leq \frac{8 D G^\phi \sqrt{1 + \ln T} \left(1 + \ln(1 + \ln T)\right) \ln(5T) + W_\gamma \bar{G}_\phi / 4}{\sqrt{T}}.
\end{align*}
The regret is measured against $\Kcal_\safe^v$. For every such $\gamma$, the OCE bound is $\tilde{O}(T^{-1/2})$. 
If $T$ is known and $S_{\bar\gamma/\sqrt{T}} \neq \emptyset$, choosing $\gamma = \bar\gamma/\sqrt{T}$ gives
\[
    \Regret_T^v \leq 2 D G^\phi (\sqrt{T} + 1) + D G_f \sqrt{T} + \frac{5}{2} B_g^\phi \sqrt{T} v(T)
    = O(\sqrt{T}(1 + v(T))),
\]
with constants independent of $T$ and $v$.
\end{corollary}
\begin{proof}
We verify \Cref{as:oce-base} for the surrogate safety losses.
\AnyCOCO{} is deterministic once $x_1$ is fixed and uses neither $T$ nor $B_g$. Its scaling denominator is positive by $G^\phi > 0$.
On the surrogate losses, \Cref{alg:oce-anytime-coco} runs \Cref{alg:anytime-coco} with $c = D/\sqrt{2}$ and the schedule \eqref{eq:anytime-coco-parameters}, which satisfy the conditions of \Cref{thm:anytime-coco-oco} (\Cref{sec:convex-with-violation}).
Applying \Cref{thm:anytime-coco-oco} with $G_g^\phi = G_\phi G_g$ and $B_g^\phi$ in place of $G_g$ and $B_g$, and using $\sqrt{2}\kappa_c = 2D$ and $3 + \sqrt{2}\kappa_c/D = 5$, gives
\begin{align*}
    A_T^v
    &= 2 D G^\phi (\sqrt{T} + 1) + \frac{5}{2} B_g^\phi \sqrt{T} v(T), \\
    B_T^v
    &= \frac{2 D G^\phi}{\mu_T} \ln(5T)
    = 8 D G^\phi \sqrt{T} \sqrt{1 + \ln T} \left(1 + \ln(1 + \ln T)\right) \ln(5T).
\end{align*}
Thus, \Cref{thm:oce-meta} yields the stated OCE bound and the regret bound with transfer term $E_T^v(\gamma)$.
By \Cref{lemma:oce-transfer-convex}, this term is at most $(DG_f/\bar\gamma)\gamma T$, which proves the first regret bound.
For $\gamma = \bar\gamma/\sqrt{T}$, the transfer term is at most $DG_f\sqrt{T}$, giving the final bound.
\end{proof}

\begin{proof}[Proof of \Cref{thm:main-oce-convex}]
The theorem restates \Cref{cor:oce-anytime-coco} in the notation of \Cref{tab:notation-correspondence}, with $\lambda_t = x_t$, $g_t = L_t - \alpha$, and $\sigma_t = s_t + \alpha$.
Under this correspondence, $\Kcal_\safe^v = \Lambda_\safe^v$, so the regret bound carries over unchanged, and \eqref{eq:oce-translation} adds $\alpha$ to the OCE bound.
It remains to verify the assumptions of \Cref{cor:oce-anytime-coco}.

First, \Cref{as:general,as:convex-safety} give \Cref{as:general-oco,as:convex-safety-oco} with $G_f = G_\ell$ and $G_g = G_L$.
The bound $\abs{L_t(\lambda)} \leq B_L$ in \Cref{as:general} also gives \Cref{as:oce-disutility-oco}(1) with $C_{\min} = -B_L - \alpha$ and $C_{\max} = B_L - \alpha$.
With these choices, $S_\gamma$ is the translate by $-\alpha$ of the set $S_\gamma$ in \Cref{sec:main-results:oce} (\Cref{sec:oce-setup}), so one is nonempty if and only if the other is.
Next, \Cref{def:oce-informal} and \Cref{as:oce-disutility} give \Cref{as:oce-disutility-oco}(2) and \Cref{as:oce-strict-feasibility}, with $z = \bar\lambda$.
Finally, $1 \in \partial\phi(0)$ and \Cref{as:oce-disutility} give $G_\phi \geq 1$, so $G^\phi = \max\{G_\ell,G_\phi G_L\} \geq \max\{G_\ell,G_L\} > 0$.
Thus, all assumptions of \Cref{cor:oce-anytime-coco} hold.
Since $D$, $G^\phi$, $B_g^\phi$, and $G_f = G_\ell$ do not depend on $T$, $v$, or $\gamma$, the first regret bound of \Cref{cor:oce-anytime-coco} is $O(\sqrt{T}(1 + v(T)) + \gamma T/\bar\gamma)$. Because $W_\gamma \leq D_S$ by \Cref{lemma:oce-restricted-thresholds}, its OCE bound is $\tilde{O}(T^{-1/2})$.
\end{proof}

\paragraph{OCE \BufOGD{}.}
\Cref{alg:oce-buffered-monotone} applies \BufOGD{} to the surrogate losses. Its boundary counts violations of the past surrogate functions: each $g_\tau^\phi$ retains the threshold $s_\tau$ used on round $\tau$. The full-function feedback required by the base algorithm therefore suffices to compute the boundary.

\begin{algorithm}[t]
\caption{OCE \BufOGD{}}
\label{alg:oce-buffered-monotone}
\begin{algorithmic}[1]
\State \textbf{Input:} decision set $\Kcal = [0,D]$, step sizes $(\eta_t > 0)_{t \in \N}$, buffers $(\varepsilon_t > 0)_{t \in \N}$, nondecreasing budget $w: \N \to \Z_+$, disutility $\phi$, constants $C_{\min},C_{\max},G_\phi$ of \Cref{as:oce-disutility-oco}, margin $\gamma > 0$ with $S_\gamma \neq \emptyset$
\State \textbf{Initialize:} $b_1 = D$, $a_1 = [D - \varepsilon_1]_+$, $x_1 \in [0,a_1]$, $s_0 =$ midpoint of $S_\gamma$, $s_1 = s_0$, $G_0 = \bar{G}_\phi$
\State \textbf{Convention:} if $W_\gamma = 0$, keep $s_t = s_0$ and omit the threshold minimization
\For{$t = 1,2,\dotsc$}
    \State Play $x_t$
    \State Observe $\zeta_t \in \partial f_t(x_t)$ and $g_t: \Kcal \to \R$; set $r_t = g_t(x_t)$ and $g_t^\phi(x) = s_t + \phi(g_t(x) - s_t)$ for $x \in \Kcal$
    \State Set $b_{t+1} = \sup\Set{x \in \Kcal | \sum_{\tau=1}^t \one[g_\tau^\phi(x) > 0] \leq w(t)}$ and $a_{t+1} = [b_{t+1} - \varepsilon_{t+1}]_+$
    \State Update $x_{t+1} = \Pi_{[0,a_{t+1}]}(x_t - \eta_t \zeta_t)$
    \State Choose $\delta_t \in \partial\phi(r_t - s_t)$ and set $G_t = \sqrt{G_{t-1}^2 + (1 - \delta_t)^2}$
    \State Update $s_{t+1} \in \argmin_{s \in S_\gamma} \left\{\sum_{u=1}^t \omega_\phi(r_u,s) + \frac{G_t}{W_\gamma}(s - s_0)^2\right\}$
\EndFor
\end{algorithmic}
\end{algorithm}

The regret bound of \Cref{cor:oce-buffered-monotone} depends on the margin gap $\Delta_T(\gamma)$ of \Cref{sec:oce-transfer}. This gap measures how far the right endpoints of the safe sets $\set{x \in \Kcal | g_t(x) \leq 0}$ move when the safety threshold decreases from $0$ to $-\gamma$.

\begin{corollary}[OCE \BufOGD{}]
\label{cor:oce-buffered-monotone}
Suppose \Cref{as:monotone-scalar-oco,as:oce-disutility-oco,as:oce-strict-feasibility} hold with $G_f > 0$. Let $v: \N \to \Z_+$ be nondecreasing, and let $\gamma \in (0,\bar\gamma]$ with $S_\gamma \neq \emptyset$. Write $\Delta_T(\gamma)$ for the margin gap of \Cref{lemma:oce-transfer-monotone}. Suppose $T$ and $v(T)$ are known in advance, and run \Cref{alg:oce-buffered-monotone} with $w(t) = v(T)$, $\eta_t = D/(G_f\sqrt{T})$, and $\varepsilon_t = D\sqrt{(v(T)+1)/T}$ for every $t \in [T]$. Then, against $\Kcal_\safe^v$,
\begin{align*}
    \Regret_T^v
    &\leq D G_f \sqrt{T} + D G_f \sqrt{T(v(T)+1)} + G_f T \Delta_T(\gamma), \\
    \OCE_\phi\left(g_1(x_1),\dotsc,g_T(x_T)\right)
    &\leq B_g^\phi \left(\sqrt{\frac{v(T)+1}{T}} + \frac{v(T)}{T}\right) + \frac{W_\gamma \bar{G}_\phi}{4\sqrt{T}}.
\end{align*}
In particular, for $v \equiv 0$ and indicator safety losses with $\gamma \leq \alpha$, $\Delta_T(\gamma) = 0$ gives $\Regret_T \leq 2 D G_f \sqrt{T}$ and $\OCE_\phi(g_1(x_1),\dotsc,g_T(x_T)) \leq (B_g^\phi + W_\gamma \bar{G}_\phi/4)/\sqrt{T}$.
\end{corollary}
\begin{proof}
\BufOGD{} is deterministic once $x_1$ is fixed and does not use $B_g$. Its uniform regret and safety bounds in \eqref{eq:scalar-known-horizon-bounds}, with $B_g^\phi$ in place of $B_g$ and the constant buffer $\varepsilon_t$ in place of $\gamma$, therefore verify \Cref{as:oce-base}.

Apply \Cref{thm:oce-meta} with these regret and safety bounds as $A_T^v$ and $B_T^v$, respectively, and use $E_T^v(\gamma) \leq G_f T \Delta_T(\gamma)$ from \Cref{lemma:oce-transfer-monotone}. Substituting $\varepsilon_t = D\sqrt{(v(T)+1)/T}$ gives the stated bounds. For indicator safety losses with $\gamma \leq \alpha$, \Cref{lemma:oce-transfer-monotone} gives $\Delta_T(\gamma) = 0$.
\end{proof}

\subsection{Proof of the OCE meta-theorem}

The next lemma shows that a minimizing threshold can always be chosen between the smallest and largest observed losses.
The proof of \Cref{thm:oce-meta} uses its last claim to compare the OCE with thresholds chosen in $S$.

\begin{lemma}[Threshold domain]
\label{lemma:oce-threshold-domain}
Suppose $\phi$ satisfies \Cref{as:oce-disutility-oco}(2). For any $r_1,\dotsc,r_T \in \R$, let $\underline{r} := \min_{t \in [T]} r_t$ and $\bar{r} := \max_{t \in [T]} r_t$. Then
\[
    \inf_{s \in \R} \sum_{t=1}^T \omega_\phi(r_t,s)
    = \min_{s \in [\underline{r},\bar{r}]} \sum_{t=1}^T \omega_\phi(r_t,s).
\]
In particular, the minimum defining $\OCE_\phi$ is attained, and if $r_t \in S$ for every $t \in [T]$, it can be taken over $S$.
\end{lemma}

\begin{proof}

Let $h(u):=\phi(u)-u$, so that $\omega_\phi(r,s)=r+h(r-s)$.
By \eqref{eq:phi-above-identity} and $\phi(0)=0$, the convex function
$h$ is minimized at zero. It is therefore nonincreasing on
$(-\infty,0]$ and nondecreasing on $[0,\infty)$.

If $s<\underline{r}$, raising $s$ to $\underline{r}$ moves every
residual $r_t-s$ toward zero while keeping it nonnegative. If
$s>\bar{r}$, lowering $s$ to $\bar{r}$ moves every residual toward
zero while keeping it nonpositive. In either case, the change cannot
increase any term $h(r_t-s)$. Thus restricting $s$ to
$[\underline{r},\bar{r}]$ leaves the infimum unchanged. The objective
is continuous because $\phi$ is finite and convex on $\R$, so it
attains its minimum on this compact interval. 
If every $r_t \in S$, then $[\underline{r},\bar{r}] \subseteq S$, which proves the last claim in the lemma.
\end{proof}

To apply the algorithms of \Cref{app:convex-safety,app:monotone-scalar}, we need bounds on the surrogate losses and their Lipschitz constants, while preserving the convexity or monotonicity. 
We first observe that $\phi$ is $G_\phi$-Lipschitz on $I$. For $u < v$ in $I$, take
$\delta_u \in \partial\phi(u)$ and $\delta_v \in \partial\phi(v)$. Monotonicity and the subgradient inequalities give
$$
0 \leq \delta_u (v - u) \leq \phi(v) - \phi(u) \leq \delta_v (v - u) \leq G_\phi (v - u).
$$
Since $\phi(0) = 0$, it follows that $\abs{\phi(u)} \leq G_\phi \abs{u}$ for every $u \in I$.

\begin{lemma}[Structure of the surrogate safety losses]
\label{lemma:oce-surrogate}
Suppose \Cref{as:oce-disutility-oco} holds. Fix $t \in [T]$ and $s_t \in S$, let $g_t^\phi$ be the surrogate in \Cref{def:oce-oco}, and set
\[
    \bar{C} := \max\{\abs{C_{\min}},\abs{C_{\max}}\},
    \qquad
    B_g^\phi := \bar{C} + G_\phi D_S.
\]
Then:
\begin{enumerate}[nosep, label=(\roman*)]
\item $g_t(x) \leq g_t^\phi(x)$ and $\abs{g_t^\phi(x)} \leq B_g^\phi$ for every $x \in \Kcal$;
\item if $g_t$ is $G_g$-Lipschitz on $\Kcal$, then $g_t^\phi$ is $G_g^\phi$-Lipschitz on $\Kcal$, where $G_g^\phi := G_\phi G_g$;
\item if $\Kcal \subseteq \R$ and $g_t$ is nondecreasing (resp.\ nonincreasing), then $g_t^\phi$ is nondecreasing (resp.\ nonincreasing);
\item if $g_t$ is convex, then $g_t^\phi$ is convex, and for every $x \in \Kcal$, $q \in \partial g_t(x)$, and $\delta \in \partial\phi(g_t(x) - s_t)$, we have $\delta q \in \partial g_t^\phi(x)$ and $\norm{\delta q} \leq G_\phi \norm{q}$.
\end{enumerate}
\end{lemma}

\begin{proof}
Fix any $x,y\in\Kcal$ and write $u=g_t(x)-s_t$ and $v=g_t(y)-s_t$.
Both residuals $u, v$ lie in $I$ because $g_t(x),g_t(y),s_t\in S$ by \Cref{as:oce-disutility-oco}(1).

\textup{(i)} By \eqref{eq:phi-above-identity},
$g_t^\phi(x)=s_t+\phi(u)\geq s_t+u=g_t(x)$. Also,
\[
    \abs{g_t^\phi(x)}
    \leq \abs{s_t}+\abs{\phi(u)}
    \leq \bar{C}+G_\phi D_S
    = B_g^\phi.
\]

\textup{(ii)} The Lipschitz bounds for $\phi$ and $g_t$ give
\[
    \abs{g_t^\phi(x)-g_t^\phi(y)}
    =\abs{\phi(u)-\phi(v)}
    \leq G_\phi\abs{g_t(x)-g_t(y)}
    \leq G_\phi G_g\norm{x-y}.
\]

\textup{(iii)} For fixed $s_t$, the map
$r\mapsto s_t+\phi(r-s_t)$ is nondecreasing, so composing it with
$g_t$ preserves the direction of monotonicity.

\textup{(iv)} For $w\in[0,1]$, convexity of $g_t$ gives
$g_t(wx+(1-w)y)-s_t\leq wu+(1-w)v$. By monotonicity and then
convexity of $\phi$,
\[
    \phi\bigl(g_t(wx+(1-w)y)-s_t\bigr)
    \leq \phi\bigl(wu+(1-w)v\bigr)
    \leq w\phi(u)+(1-w)\phi(v).
\]
Adding $s_t$ gives the convexity inequality for $g_t^\phi$.

Now take $q\in\partial g_t(x)$ and $\delta\in\partial\phi(u)$.
The subgradient inequality for $g_t$ gives
$v-u\geq\inner{q}{y-x}$. Since $\delta\geq 0$, multiplying by
$\delta$ preserves this inequality. Together with the subgradient
inequality for $\phi$, this gives
\[
    g_t^\phi(y)-g_t^\phi(x)
    = \phi(v)-\phi(u)
    \geq \delta(v-u)
    \geq \inner{\delta q}{y-x}.
\]
Since $y$ was arbitrary, $\delta q\in\partial g_t^\phi(x)$.
Finally, $u\in I$ gives $0\leq\delta\leq G_\phi$, so
$\norm{\delta q}\leq G_\phi\norm{q}$.
\end{proof}

The next lemma proves the margin implication \eqref{eq:oce-margin-safe}, which the proof of \Cref{thm:oce-meta} uses to show that $z$ is safe for every surrogate and that $\Kcal_{\safe,\gamma}^v$ is contained in the surrogate comparator class.
It also shows that a nonempty $S_\gamma$ is a compact interval, so the minima in the threshold update and in the proof of \Cref{lemma:oce-threshold} are attained.

\begin{lemma}[Restricted threshold domain]
\label{lemma:oce-restricted-thresholds}
Suppose \Cref{as:oce-disutility-oco} holds, and let $\gamma > 0$. Then
$$
    S_\gamma = \set{s \in S | \omega_\phi(r,s) \leq 0 \ \forall r \leq -\gamma},
$$
and if $S_\gamma \neq \emptyset$, then $S_\gamma$ is a compact interval of width $W_\gamma \leq D_S$. In particular, for every $t \in [T]$, $x \in \Kcal$, and threshold $s_t \in S_\gamma$,
\begin{equation}
\label{eq:oce-margin-safe}
    g_t(x) \leq -\gamma
    \implies
    g_t^\phi(x) \leq 0.
\end{equation}
\end{lemma}

\begin{proof}
Since $\phi$ is nondecreasing, $r \mapsto \omega_\phi(r,s)$ is nondecreasing for every $s \in \R$. Thus $\omega_\phi(-\gamma,s) \leq 0$ if and only if $\omega_\phi(r,s) \leq 0$ for every $r \leq -\gamma$. Taking $r = g_t(x)$ and $s = s_t$ proves \eqref{eq:oce-margin-safe}.

The function $s \mapsto \omega_\phi(-\gamma,s)$ is finite and convex, hence continuous. Its sublevel set at level $0$ is closed and convex. Intersecting with the compact interval $S$ gives a compact interval when $S_\gamma$ is nonempty. Its width is at most the width $D_S$ of $S$.
\end{proof}

Restricting the threshold to $S_\gamma$ may exclude all OCE minimizers. 
Since $S_\gamma\subseteq S$, the minimum total threshold loss over $S_\gamma$ is still an upper bound for the OCE.

The next lemma compares the realized surrogate sum with the best fixed threshold in $S_\gamma$. 
The proof follows the lower-regret argument of \citet[Theorem~2.4]{chen_adversarially_2026} by tracking
how the minimum of the FTRL objective changes from round to round.

\begin{lemma}[Threshold comparison]
\label{lemma:oce-threshold}
Suppose \Cref{as:oce-disutility-oco} holds, let $\gamma > 0$ with $S_\gamma \neq \emptyset$, and let $r_1,r_2,\dotsc \in S$ be arbitrary, possibly chosen adaptively. For every $T \in \N$, the thresholds $s_t$ and the accumulators $G_t$ produced by the threshold update of \Cref{alg:oce-meta} from $r_1,r_2,\dotsc$ satisfy
\begin{align*}
    \min_{s \in S_\gamma} \sum_{t=1}^T \omega_\phi(r_t,s)
    &\leq \sum_{t=1}^T \omega_\phi(r_t,s_t) + \frac{W_\gamma}{4} (G_T - G_0) \\
    &\leq \sum_{t=1}^T \omega_\phi(r_t,s_t) + \frac{W_\gamma \bar{G}_\phi}{4} \sqrt{T}.
\end{align*}
\end{lemma}

\begin{proof}
If $W_\gamma = 0$, every threshold equals $s_0$, so both inequalities hold with equality. Now suppose $W_\gamma > 0$. For $t \in \{0,1,\dotsc,T\}$, define
\begin{align*}
    F_t(s) &:= \sum_{u=1}^t \omega_\phi(r_u,s),
    \qquad \psi_t(s) := \frac{G_t}{W_\gamma}(s - s_0)^2, \\
    M_t &:= \min_{s \in S_\gamma} \left\{F_t(s) + \psi_t(s)\right\},
\end{align*}
with $F_0 \equiv 0$. Each minimum is attained because the objective is continuous and $S_{\gamma}$ is compact. In particular, $M_0 = 0$ is attained at $s_0$.

For every $t \in [T]$, the threshold $s_t$ minimizes the previous objective $F_{t-1} + \psi_{t-1}$ over $S_\gamma$, so $F_{t-1}(s_t) + \psi_{t-1}(s_t) = M_{t-1}$.
We bound the change in the minimum by evaluating the new objective $F_t + \psi_t$ at $s_t$:
\begin{equation}
\label{eq:oce-ftrl-increment}
\begin{aligned}
    M_t
    &\leq F_t(s_t) + \psi_t(s_t) \\
    &= F_{t-1}(s_t) + \psi_{t-1}(s_t) + \omega_\phi(r_t,s_t) + \frac{G_t - G_{t-1}}{W_\gamma}(s_t - s_0)^2 \\
    &\leq M_{t-1} + \omega_\phi(r_t,s_t) + \frac{W_\gamma}{4}(G_t - G_{t-1}).
\end{aligned}
\end{equation}
The last step uses $G_t\geq G_{t-1}$ and $\abs{s_t-s_0}\leq W_\gamma/2$, since $s_0$ is the midpoint of $S_\gamma$.

Summing \eqref{eq:oce-ftrl-increment} and using $M_0=0$ bounds
$M_T$. Since $\psi_T$ is nonnegative, we obtain
$$
    \min_{s\in S_\gamma}F_T(s)
    \leq M_T
    \leq \sum_{t=1}^T\omega_\phi(r_t,s_t)
         +\frac{W_\gamma}{4}(G_T-G_0).
$$

For the second inequality, $r_t,s_t\in S$ implies $r_t-s_t\in I$. Thus $\delta_t\in[0,G_\phi]$ and $\abs{1-\delta_t}\leq\bar G_\phi$. 
Each round therefore adds at most $\bar G_\phi^2$ to the squared accumulator. 
Using initialization $G_0=\bar G_\phi$, we obtain
$$
    G_T^2
    =G_0^2+\sum_{t=1}^T(1-\delta_t)^2
    \leq\bar G_\phi^2+T\bar G_\phi^2
    =\bar G_\phi^2(T+1).
$$
Taking square roots and subtracting $G_0=\bar G_\phi$ gives
$$
    G_T-G_0
    \leq\bar G_\phi\bigl(\sqrt{T+1}-1\bigr)
    \leq\bar G_\phi\sqrt T.
$$
Substituting this bound into the first inequality proves the second.
\end{proof}

\begin{proof}[Proof of \Cref{thm:oce-meta}]
We first verify the base assumptions for the surrogate problem. And then we compare the surrogate and original comparator classes and derive the OCE bound.

Since $s_t \in S_\gamma \subseteq S$ on every round, \Cref{lemma:oce-surrogate} applies to each surrogate loss $g_t^{\phi}$. 
In the convex setting, parts (iv), (ii), and (i) give convexity, the Lipschitz bound $G_g^\phi$, and the absolute bound $B_g^\phi$.
The subgradient passed to $\Acal$ satisfies $\norm{\delta_t q_t} \leq G_\phi \norm{q_t} \leq G_g^\phi$. 
In the monotone setting, parts (iii) and (i) give monotonicity and the upper bound $B_g^\phi$.
The assumptions on $\Kcal$ and the objective losses $f_t$ are unchanged in both cases.

It remains to check feasibility. The surrogate problem also has a decision that is always safe. 
The point $z$ of \Cref{as:oce-strict-feasibility} satisfies $g_t(z) \leq -\bar\gamma \leq -\gamma$ for every $t \in [T]$.
Hence \eqref{eq:oce-margin-safe} gives $g_t^\phi(z) \leq 0$ on every round. 

Although the surrogate losses depend on the run, the uniform
base guarantee still applies.
To see this, we can fix the loss sequence $(f_t,g_t^\phi)_{t=1}^T$ realized by \Cref{alg:oce-meta}, and run $\Acal$ on this sequence with the same initialization and feedback, including the same observed subgradients. 
At each round it has the same past feedback as in the original run. Since $\Acal$ is deterministic, by induction we know it reproduces the same decisions $x_1,\dotsc,x_T$.

The comparator class for this surrogate problem is
\[
    \Kcal_\safe^{\phi,v} := \Set{x \in \Kcal | \sum_{t=1}^T \one[g_t^\phi(x) > 0] \leq v(T)},
\]
so \Cref{as:oce-base} gives
\begin{equation}
\label{eq:oce-meta-base}
    \sum_{t=1}^T f_t(x_t) - \inf_{y \in \Kcal_\safe^{\phi,v}} \sum_{t=1}^T f_t(y) \leq A_T^v,
    \qquad
    \sum_{t=1}^T g_t^\phi(x_t) \leq B_T^v.
\end{equation}

By \eqref{eq:oce-margin-safe}, every $y \in \Kcal$ satisfies $\one[g_t^\phi(y) > 0] \leq \one[g_t(y) > -\gamma]$ for every $t \in [T]$, so $\Kcal_{\safe,\gamma}^v \subseteq \Kcal_\safe^{\phi,v}$. 
Combining this inclusion with \eqref{eq:oce-meta-base} gives the first claim:
\[
    \sum_{t=1}^T f_t(x_t)
    -
    \inf_{y\in\Kcal_{\safe,\gamma}^v}
        \sum_{t=1}^T f_t(y)
    \leq A_T^v.
\]

For the second, we decompose regret as 
\begin{align*}
    \Regret_T^v
    &=
    \left[
        \sum_{t=1}^T f_t(x_t)
        -
        \inf_{y\in\Kcal_{\safe,\gamma}^v}
            \sum_{t=1}^T f_t(y)
    \right] \\
    &\quad+
    \left[
        \inf_{y\in\Kcal_{\safe,\gamma}^v}
            \sum_{t=1}^T f_t(y)
        -
        \inf_{y\in\Kcal_\safe^v}
            \sum_{t=1}^T f_t(y)
    \right].
\end{align*}
The first term is at most $A_T^v$, and the second is
$E_T^v(\gamma)$ by definition.

Combining both claims, we proved the regret bound 
$$
    \Regret_T^v \leq A_T^v + E_T^v(\gamma).
$$

By \Cref{lemma:oce-threshold-domain}, the OCE minimum can be restricted to $S$. 
Since $S_\gamma\subseteq S$, \Cref{lemma:oce-threshold} gives
\begin{align*}
    T \cdot \OCE_\phi(r_{1:T})
    &= \min_{s \in S} \sum_{t=1}^T \omega_\phi(r_t,s) \\
    &\leq \min_{s \in S_\gamma} \sum_{t=1}^T \omega_\phi(r_t,s) \\
    &\leq \sum_{t=1}^T g_t^\phi(x_t) + \frac{W_\gamma \bar{G}_\phi}{4} \sqrt{T} \\
    &\leq B_T^v + \frac{W_\gamma \bar{G}_\phi}{4} \sqrt{T}.
\end{align*}
where the last inequality follows from
\eqref{eq:oce-meta-base}.
Dividing by $T$ proves the OCE bound. 

The conformal form follows from \eqref{eq:oce-translation}:
$$
    \OCE_\phi\left(L_1(x_1),\dotsc,L_T(x_T)\right)
    =
    \alpha+\OCE_\phi\left(g_1(x_1),\dotsc,g_T(x_T)\right)
    \leq
    \alpha+\frac{B_T^v}{T}
    +\frac{W_\gamma\bar G_\phi}{4\sqrt{T}}.
$$
Setting $\lambda_t=x_t$ yields the stated conformal bound.
\end{proof}

\subsection{Comparator transfer}
\label{sec:oce-transfer}

We now bound $E_T^v(\gamma)$ in \Cref{def:oce-cost-diff}, the increase in the optimal comparator cost caused by imposing the margin $\gamma$.
This increase is the comparator cost in the regret bound of \Cref{thm:oce-meta}; \Cref{cor:oce-anytime-coco,cor:oce-buffered-monotone} bound it by \Cref{lemma:oce-transfer-convex,lemma:oce-transfer-monotone}, respectively.
In both settings, we associate each $x \in \Kcal_\safe^v$ with a decision $y \in \Kcal_{\safe,\gamma}^v$ that satisfies the margin on every round on which $x$ is safe.
Lipschitz continuity bounds the resulting increase in cumulative cost by $G_fT\norm{y-x}$, reducing the analysis to controlling the displacement needed to obtain the margin.

\paragraph{Convex safety losses.}
For convex safety losses, we obtain the required margin by moving the comparator $x$ toward the strictly feasible point $z$ from \Cref{as:oce-strict-feasibility}.

\begin{lemma}[Comparator transfer for convex safety losses]
\label{lemma:oce-transfer-convex}
Suppose \Cref{as:general-oco,as:convex-safety-oco,as:oce-strict-feasibility} hold. Then for every $\gamma \in (0,\bar\gamma]$,
\[
    E_T^v(\gamma) \leq \frac{D G_f}{\bar\gamma} \gamma T.
\]
\end{lemma}
\begin{proof}
Recall from \Cref{def:oce-cost-diff} that
\[
    E_T^v(\gamma)
    = \inf_{y \in \Kcal_{\safe,\gamma}^v} \sum_{t=1}^T f_t(y)
    - \inf_{x \in \Kcal_\safe^v} \sum_{t=1}^T f_t(x).
\]
To bound this difference, we fix $x \in \Kcal_\safe^v$ and define
\[
    y := \left(1 - \frac{\gamma}{\bar\gamma}\right) x + \frac{\gamma}{\bar\gamma} z.
\]
Because $\gamma/\bar\gamma \in (0,1]$ and $\Kcal$ is convex, $y \in \Kcal$. On every round $t \in [T]$ with $g_t(x) \leq 0$, convexity of $g_t$ gives
\[
    g_t(y)
    \leq \left(1 - \frac{\gamma}{\bar\gamma}\right) g_t(x) + \frac{\gamma}{\bar\gamma} g_t(z)
    \leq -\gamma.
\]
Consequently, $g_t(y) > -\gamma$ implies $g_t(x) > 0$, and
\[
    \sum_{t=1}^T \one[g_t(y) > -\gamma]
    \leq \sum_{t=1}^T \one[g_t(x) > 0]
    \leq v(T),
\]
so $y \in \Kcal_{\safe,\gamma}^v$. 
Moreover, $x,z \in \Kcal$ and $\diam(\Kcal) \leq D$ imply $\norm{z-x} \leq D$, so
\[
    \norm{y-x}
    = \frac{\gamma}{\bar\gamma}\norm{z-x}
    \leq \frac{D\gamma}{\bar\gamma}.
\]
The $G_f$-Lipschitz continuity of each $f_t$ therefore yields
\[
    \inf_{u \in \Kcal_{\safe,\gamma}^v} \sum_{t=1}^T f_t(u)
    \leq \sum_{t=1}^T f_t(y)
    \leq \sum_{t=1}^T f_t(x)+\frac{DG_f}{\bar\gamma}\gamma T.
\]
Taking the infimum over $x \in \Kcal_\safe^v$ proves the claim.
\end{proof}

For a fixed margin $\gamma$, the bound of \Cref{lemma:oce-transfer-convex} is linear in $T$. 
For a known horizon $T$, the choice $\gamma = \bar\gamma/\sqrt{T}$ reduces it to $D G_f \sqrt{T}$.

\paragraph{Monotone safety losses.}
For nondecreasing safety losses on $\Kcal=[0,D]$, we obtain the margin by moving the comparator to the left.
The required displacement depends on how far the boundaries of the safe sets move when the safety threshold decreases from $0$ to $-\gamma$.

Suppose \Cref{as:oce-strict-feasibility} holds, and fix $\gamma \in (0,\bar\gamma]$. 
For each $t \in [T]$, define the safe and margin-safe sets
\[
    K_t^0 := \set{x \in \Kcal | g_t(x) \leq 0},
    \qquad
    K_t^\gamma := \set{x \in \Kcal | g_t(x) \leq -\gamma}.
\]
Monotonicity and strict feasibility imply $g_t(0)\leq g_t(z)\leq-\bar\gamma$, so both sets are intervals containing $0$.
Their right endpoints need not belong to the sets. 
Write 
\[
    a_t^0 := \sup K_t^0,
    \qquad
    a_t^\gamma := \sup K_t^\gamma,
\]
and define the largest displacement of these boundaries by
\[
    \Delta_T(\gamma) := \max_{t \in [T]}(a_t^0-a_t^\gamma).
\]
Since $K_t^\gamma \subseteq K_t^0 \subseteq [0,D]$, we have $0 \leq \Delta_T(\gamma) \leq D$.

\begin{lemma}[Comparator transfer for monotone safety losses]
\label{lemma:oce-transfer-monotone}
Suppose \Cref{as:monotone-scalar-oco,as:oce-strict-feasibility} hold. Then for any $\gamma \in (0,\bar\gamma]$,
\[
    E_T^v(\gamma) \leq G_f T \Delta_T(\gamma).
\]
Moreover, if no $g_t$, $t \in [T]$, takes a value in $(-\gamma,0]$, then $K_t^\gamma = K_t^0$ for every $t \in [T]$, and hence $\Delta_T(\gamma)=E_T^v(\gamma)=0$. 
In particular, for the indicator safety losses $g_t(x) = \one[x \geq c_t] - \alpha$ with $\alpha \in (0,1)$ and $c_t > 0$, \Cref{as:oce-strict-feasibility} holds with $z = 0$ and $\bar\gamma = \alpha$, and $\Delta_T(\gamma) = 0$ for every $\gamma \in (0,\alpha]$.
\end{lemma}
\begin{proof}
Fix $x \in \Kcal_\safe^v$ and $\theta>0$, and let $\Tcal := \set{t \in [T] | g_t(x) \leq 0}$ denote the rounds on which $x$ is safe.
Define $m := \min_{t \in \Tcal} a_t^\gamma$, with $m := D$ if $\Tcal = \emptyset$, and set
\[
    y := \min\left\{x,[m - \theta]_+\right\} \in \Kcal.
\]
We first show that $y$ satisfies the margin $g_t(y) \leq -\gamma$ on every round $t \in \Tcal$.
If $y = 0$, this follows from $0 \in K_t^\gamma$. 
Otherwise, $y\leq m-\theta<a_t^\gamma$, so the definition of $a_t^\gamma=\sup K_t^\gamma$ guarantees an $x' \in K_t^\gamma$ with $x'>y$.
Monotonicity then gives $g_t(y)\leq g_t(x')\leq-\gamma$.
The positive offset $\theta$ ensures that this argument remains valid when $a_t^\gamma$ does not belong to $K_t^\gamma$.
Consequently, $g_t(y) > -\gamma$ implies $t \notin \Tcal$, that is, $g_t(x) > 0$, and
\[
    \sum_{t=1}^T \one[g_t(y) > -\gamma]
    \leq \sum_{t=1}^T \one[g_t(x) > 0]
    \leq v(T),
\]
so $y \in \Kcal_{\safe,\gamma}^v$.

It remains to bound $x - y$. If $\Tcal \neq \emptyset$, choose $t' \in \Tcal$ with $a_{t'}^\gamma = m$; since $x \in K_{t'}^0$, we have $x - m \leq a_{t'}^0 - a_{t'}^\gamma \leq \Delta_T(\gamma)$. If $\Tcal = \emptyset$, then $x - m \leq 0 \leq \Delta_T(\gamma)$. 
If $y=x$, the displacement is zero.
Otherwise, $y=[m-\theta]_+\geq m-\theta$, 
so $x-y\leq x-m+\theta\leq\Delta_T(\gamma)+\theta$.
Thus, $0\leq x-y\leq\Delta_T(\gamma)+\theta$ in either case.
The $G_f$-Lipschitzness of each $f_t$ gives
\[
    \inf_{y' \in \Kcal_{\safe,\gamma}^v} \sum_{t=1}^T f_t(y')
    \leq \sum_{t=1}^T f_t(y)
    \leq \sum_{t=1}^T f_t(x) + G_f T \left(\Delta_T(\gamma) + \theta\right).
\]
Taking the infimum over $x \in \Kcal_\safe^v$ and letting $\theta\downarrow 0$ gives $E_T^v(\gamma)\leq G_fT\Delta_T(\gamma)$.

If no $g_t$ takes a value in $(-\gamma,0]$, then $g_t(x) \leq 0$ implies $g_t(x) \leq -\gamma$, so $K_t^0 \subseteq K_t^\gamma \subseteq K_t^0$. For the indicator losses, $c_t > 0$ gives $g_t(0) = -\alpha$ for every $t \in [T]$, which is \Cref{as:oce-strict-feasibility} with $z = 0$ and $\bar\gamma = \alpha$. Their only values are $-\alpha \leq -\gamma$ and $1 - \alpha > 0$, so none lies in $(-\gamma,0]$ when $\gamma \leq \alpha$.
\end{proof}

For indicator safety losses with $\gamma \leq \alpha$, \Cref{lemma:oce-transfer-monotone} gives $E_T^v(\gamma) = 0$. 
The same conclusion holds whenever no $g_t$ takes a value in $(-\gamma,0]$.
For general monotone safety losses, however, a fixed margin need not yield a sublinear transfer bound.
Indeed, along a fixed sequence of safety losses, $\Delta_T(\gamma)$ is nondecreasing in $T$, so a positive boundary displacement persists at all subsequent horizons.
Thus, when $G_f>0$, the upper bound $G_fT\Delta_T(\gamma)$ is sublinear only if $\Delta_T(\gamma)=0$ at every horizon.

For a known horizon, we can instead choose a margin $\gamma_T \in (0,\bar\gamma]$ that decreases with $T$. 
One sufficient condition is a uniform lower slope bound: for some $\kappa > 0$ independent of $T$,
\[
    g_t(x') \leq g_t(x) - \kappa (x - x')
    \qquad \forall t \in [T],\quad 0 \leq x' \leq x \leq D.
\]
If $x \in K_t^0$ and $x\geq\gamma/\kappa$, this inequality gives
\[
    g_t(x-\gamma/\kappa)\leq g_t(x)-\gamma\leq-\gamma,
\]
so $x-\gamma/\kappa \in K_t^\gamma$.
When $a_t^0>\gamma/\kappa$, taking suprema over such points yields $a_t^\gamma\geq a_t^0-\gamma/\kappa$.
When $a_t^0\leq\gamma/\kappa$, the same bound follows from $a_t^\gamma\geq 0$.
Therefore,
\[
    \Delta_T(\gamma)\leq\frac{\gamma}{\kappa},
    \qquad
    E_T^v(\gamma)\leq\frac{G_f}{\kappa}\gamma T.
\]
Choosing $\gamma=\bar\gamma/\sqrt{T}$ then gives
\[
    E_T^v(\gamma)\leq\frac{G_f\bar\gamma}{\kappa}\sqrt{T}.
\]

\subsection{Special cases}

\paragraph{A fixed threshold.}
If $0\in S$, we can set $s_t=0$ on every round instead of running the threshold update. The surrogate is then
$g_t^\phi(x)=\phi(g_t(x))$. Evaluating the OCE objective at zero gives
\[
    \OCE_\phi\bigl(g_1(x_1),\dotsc,g_T(x_T)\bigr)
    \leq \frac{1}{T}\sum_{t=1}^T g_t^\phi(x_t).
\]
This choice also preserves the original safety constraint. If
$g_t(x)\leq 0$, monotonicity and $\phi(0)=0$ give $g_t^\phi(x)\leq 0$.
Conversely, $g_t(x)\leq g_t^\phi(x)$ by \eqref{eq:phi-above-identity}, so $g_t^\phi(x)\leq 0$ if and only if $g_t(x)\leq 0$. 
Applying a base algorithm to these surrogates therefore preserves the comparator class $\Kcal_\safe^v$, and its cumulative surrogate loss bound gives
an OCE bound.
In particular, a sublinear bound on the cumulative surrogate loss gives an OCE bound that vanishes as $T \to \infty$.

\paragraph{CVaR thresholds.}
For the CVaR disutility $\phi_\beta(u)=[u]_+/(1-\beta)$ with $\beta\in[0,1)$, the surrogate constraint and the restricted domain $S_\gamma$ have closed forms. For $\beta>0$, these yield the bound $W_\gamma\leq\gamma/\beta$ on the threshold width in \Cref{thm:oce-meta}. The surrogate takes the form
\[
    g_t^\phi(x)
    =
    s_t+\frac{[g_t(x)-s_t]_+}{1-\beta}.
\]
The subgradients of $\phi_\beta$ lie in $[0,1/(1-\beta)]$, and $\partial\phi_\beta(0) = [0,1/(1-\beta)]$ contains $1$, so $\phi_\beta$ satisfies \Cref{as:oce-disutility-oco}(2) with $G_\phi = 1/(1-\beta)$; the identity disutility $\phi(u) = u$ satisfies it with $G_\phi = 1$.
If $s_t>0$, then $g_t^\phi(x)\geq s_t>0$ for every $x$, so no decision satisfies the surrogate safety constraint.
For $s_t\leq0$, we have
\[
    g_t^\phi(x)
    =
    \begin{cases}
        s_t, & g_t(x)\leq s_t,\\[2pt]
        \displaystyle\frac{g_t(x)-\beta s_t}{1-\beta},
        & g_t(x)>s_t.
    \end{cases}
\]
Since $s_t\leq\beta s_t$, these two cases give
\[
    g_t^\phi(x)\leq0
    \quad\Longleftrightarrow\quad
    g_t(x)\leq\beta s_t,
    \qquad s_t\leq0.
\]

Recall from \Cref{def:surrogate-margin} that, for $\gamma>0$,
\[
    S_\gamma
    =
    \left\{s\in S:
        s+\frac{[-\gamma-s]_+}{1-\beta}\leq0
    \right\}.
\]
Positive thresholds $s>0$ cannot satisfy this condition.
For $s\leq0$, the equivalence above gives
\[
    s+\frac{[-\gamma-s]_+}{1-\beta}\leq0
    \quad\Longleftrightarrow\quad
    -\gamma\leq\beta s.
\]
When $\beta>0$, this inequality is equivalent to
$s\geq-\gamma/\beta$. Combining it with $s\leq0$ gives
$-\gamma/\beta\leq s\leq0$.
When $\beta=0$, the inequality reduces to $-\gamma\leq0$,
which holds for every nonpositive threshold because $\gamma>0$.
Therefore,
\[
    S_\gamma
    =
    \begin{cases}
        S\cap[-\gamma/\beta,0], & \beta\in(0,1),\\
        S\cap(-\infty,0], & \beta=0.
    \end{cases}
\]
In particular, for $\beta>0$, its width satisfies $W_\gamma\leq\gamma/\beta$.
For the identity disutility $\phi(u)=u$, the surrogate loss at $-\gamma$ is
\[
    s+\phi(-\gamma-s)=s+(-\gamma-s)=-\gamma<0
\]
for every $s\in S$. Hence every threshold in $S$ is admissible,
so $S_\gamma=S$.

For CVaR, the guarantees of the two base algorithms in \Cref{sec:oce-instances} also support the simpler fixed threshold $s_t = 0$, assuming $0 \in S$. This gives
\[
    g_t^\phi(x_t)=\frac{[g_t(x_t)]_+}{1-\beta},
    \qquad
    \sum_{t=1}^T g_t^\phi(x_t)
    =\frac{\CCV_T}{1-\beta}.
\]
Thus controlling the cumulative surrogate loss at this threshold amounts to controlling cumulative positive safety loss.
Both base algorithms bound this cumulative surrogate loss, so the fixed-threshold paragraph at the start of this subsection turns their guarantees into CVaR and regret bounds against $\Kcal_\safe^v$, without the threshold error and the margin cost $E_T^v(\gamma)$ of \Cref{thm:oce-meta}.
Learned thresholds remain part of the general reduction, but for these two base algorithms the theoretical bounds of \Cref{thm:oce-meta} do not improve on this choice.

\paragraph{Multiple safety losses.}
As in \Cref{app:proofs-intro}, we combine the safety losses by taking their pointwise maximum $g_t = \max_{i \in [m]} g_{i,t}$. The following lemma shows that an OCE bound
for this maximum also holds for each safety coordinate.

\begin{lemma}[OCE of the maximum safety loss]
\label{lemma:oce-scalar-target-dominates}
Suppose $\phi$ satisfies \Cref{as:oce-disutility-oco}(2), and let $g_t = \max_{i \in [m]} g_{i,t}$ as in \eqref{eq:scalar-safety-loss-oco}. Then:
\begin{enumerate}[nosep, label=(\roman*)]
\item for every $t \in [T]$, $x \in \Kcal$, and $s \in \R$, 
$\max_{i \in [m]} \omega_\phi(g_{i,t}(x),s) = \omega_\phi(g_t(x),s)$;
\item if $r_{1:T},r_{1:T}' \in \R^T$ satisfy $r_t \leq r_t'$ for every $t \in [T]$, then $\OCE_\phi(r_{1:T}) \leq \OCE_\phi(r_{1:T}')$; in particular, $\OCE_\phi(g_{i,1}(x_1),\dotsc,g_{i,T}(x_T)) \leq \OCE_\phi(g_1(x_1),\dotsc,g_T(x_T))$ for every $i \in [m]$ and $x_1,\dotsc,x_T \in \Kcal$.
\end{enumerate}
\end{lemma}
\begin{proof}

(i) For fixed $s$, the threshold loss
$\omega_\phi(r,s)=s+\phi(r-s)$ is nondecreasing in $r$ because $\phi$ is nondecreasing. 
Since $g_{i,t}(x)\leq g_t(x)$ for every
$i$, each coordinate threshold loss is at most
$\omega_\phi(g_t(x),s)$. Equality holds for any coordinate that reaches the maximum $g_t(x)$.

(ii) For $r_t\leq r'_t$, monotonicity gives
$\omega_\phi(r_t,s)\leq\omega_\phi(r'_t,s)$ for every $t$ and $s$.
Averaging over $t$ and minimizing over $s$ gives the OCE inequality.
The coordinatewise bound follows by taking $r_t=g_{i,t}(x_t)$ and
$r'_t=g_t(x_t)$.
\end{proof}

No lower bound on the individual $g_{i,t}$ is needed for this comparison. Applying \eqref{eq:oce-translation} to each coordinate also gives the corresponding bound in the original loss scale.

\end{document}